\documentclass[10pt]{article}
\usepackage[letterpaper,textwidth=6.75in,textheight=9in]{geometry}

\usepackage[round]{natbib}
\usepackage[T1]{fontenc}
\usepackage{lmodern}
\usepackage{amsmath,amssymb}
\usepackage{amsthm}
\usepackage{xcolor}
\usepackage{graphicx}
\usepackage{tikz}
\usetikzlibrary{arrows.meta,positioning}
\usepackage{algorithm}
\usepackage{algorithmic}
\usepackage{etoolbox}
\usepackage{placeins}
\AtBeginEnvironment{table}{\setlength{\abovecaptionskip}{0pt}\setlength{\belowcaptionskip}{6pt}}
\AtBeginEnvironment{table*}{\setlength{\abovecaptionskip}{0pt}\setlength{\belowcaptionskip}{6pt}}

\newtheorem{theorem}{Theorem}
\newtheorem{proposition}[theorem]{Proposition}
\newtheorem{corollary}[theorem]{Corollary}
\newtheorem{lemma}[theorem]{Lemma}

\usepackage{xurl}
\usepackage[colorlinks=true,allcolors=blue]{hyperref}
\IfFileExists{anchored_macros.tex}{\providecommand{\TrpBSixAdaptiveMidConstantSlack}{\textsc{TBD}}
\renewcommand{\TrpBSixAdaptiveMidConstantSlack}{0.093\%}
\providecommand{\WDBCSubsetConstantSlackMin}{\textsc{TBD}}
\renewcommand{\WDBCSubsetConstantSlackMin}{0.094\%}
\providecommand{\WDBCSubsetConstantSlackMax}{\textsc{TBD}}
\renewcommand{\WDBCSubsetConstantSlackMax}{0.14\%}
\providecommand{\TsuboMeanRegretMin}{\textsc{TBD}}
\renewcommand{\TsuboMeanRegretMin}{0.7\%}
\providecommand{\TsuboMeanRegretMax}{\textsc{TBD}}
\renewcommand{\TsuboMeanRegretMax}{0.9\%}
\providecommand{\TsuboMaxRegret}{\textsc{TBD}}
\renewcommand{\TsuboMaxRegret}{2.1\%}
\providecommand{\LentiMeanRegretMin}{\textsc{TBD}}
\renewcommand{\LentiMeanRegretMin}{5.0\%}
\providecommand{\LentiMeanRegretMax}{\textsc{TBD}}
\renewcommand{\LentiMeanRegretMax}{5.5\%}
\providecommand{\LentiMaxRegret}{\textsc{TBD}}
\renewcommand{\LentiMaxRegret}{14\%}
\providecommand{\TsuboGainMin}{\textsc{TBD}}
\renewcommand{\TsuboGainMin}{2.6\%}
\providecommand{\TsuboGainMax}{\textsc{TBD}}
\renewcommand{\TsuboGainMax}{2.7\%}
\providecommand{\TsuboNoClosureSlackMax}{\textsc{TBD}}
\renewcommand{\TsuboNoClosureSlackMax}{0.019\%}
\providecommand{\TsuboClosedFour}{\textsc{TBD}}
\renewcommand{\TsuboClosedFour}{50.0\%}
\providecommand{\TsuboClosedFive}{\textsc{TBD}}
\renewcommand{\TsuboClosedFive}{10.0\%}
\providecommand{\TsuboClosedSix}{\textsc{TBD}}
\renewcommand{\TsuboClosedSix}{20.0\%}
\providecommand{\LentiClosedFour}{\textsc{TBD}}
\renewcommand{\LentiClosedFour}{75.0\%}
\providecommand{\LentiClosedFive}{\textsc{TBD}}
\renewcommand{\LentiClosedFive}{60.0\%}
\providecommand{\LentiClosedSix}{\textsc{TBD}}
\renewcommand{\LentiClosedSix}{57.5\%}
\providecommand{\LentiNoClosureSlackSix}{\textsc{TBD}}
\renewcommand{\LentiNoClosureSlackSix}{3.5\%}
\providecommand{\TsuboClosedFourVTwo}{\textsc{TBD}}
\renewcommand{\TsuboClosedFourVTwo}{50.0\%}
\providecommand{\TsuboClosedFiveVTwo}{\textsc{TBD}}
\renewcommand{\TsuboClosedFiveVTwo}{30.0\%}
\providecommand{\TsuboClosedSixVTwo}{\textsc{TBD}}
\renewcommand{\TsuboClosedSixVTwo}{21.7\%}
\providecommand{\LentiClosedFourVTwo}{\textsc{TBD}}
\renewcommand{\LentiClosedFourVTwo}{100.0\%}
\providecommand{\LentiClosedFiveVTwo}{\textsc{TBD}}
\renewcommand{\LentiClosedFiveVTwo}{100.0\%}
\providecommand{\LentiClosedSixVTwo}{\textsc{TBD}}
\renewcommand{\LentiClosedSixVTwo}{91.7\%}
\providecommand{\TsuboNoClosureSlackMaxVTwo}{\textsc{TBD}}
\renewcommand{\TsuboNoClosureSlackMaxVTwo}{0.140\%}
\providecommand{\WDBCSubsetSlackMax}{\textsc{TBD}}
\renewcommand{\WDBCSubsetSlackMax}{0.0011\%}
\providecommand{\TrpBMaxRefRegret}{\textsc{TBD}}
\renewcommand{\TrpBMaxRefRegret}{70.8\%}
\providecommand{\TrpBSixAdaptiveMidSlack}{\textsc{TBD}}
\renewcommand{\TrpBSixAdaptiveMidSlack}{0.040\%}
\providecommand{\TrpBSixAdaptiveMidIneq}{\textsc{TBD}}
\renewcommand{\TrpBSixAdaptiveMidIneq}{1{,}471}
\providecommand{\TrpBSixAdaptiveExactIneq}{\textsc{TBD}}
\renewcommand{\TrpBSixAdaptiveExactIneq}{1{,}880}
\providecommand{\TrpBSixFullHistoryIneq}{\textsc{TBD}}
\renewcommand{\TrpBSixFullHistoryIneq}{2{,}676}
\providecommand{\TrpBSixExactSlack}{\textsc{TBD}}
\renewcommand{\TrpBSixExactSlack}{0.0023\%}
\providecommand{\TrpBRCCertMin}{\textsc{TBD}}
\renewcommand{\TrpBRCCertMin}{7.7}
\providecommand{\TrpBRCCertMax}{\textsc{TBD}}
\renewcommand{\TrpBRCCertMax}{8.9}
\providecommand{\TrpBRandomRefMin}{\textsc{TBD}}
\renewcommand{\TrpBRandomRefMin}{19}
\providecommand{\TrpBRandomRefMax}{\textsc{TBD}}
\renewcommand{\TrpBRandomRefMax}{26}
\providecommand{\WDBCTenSubsetSlack}{\textsc{TBD}}
\renewcommand{\WDBCTenSubsetSlack}{0.0021\%}
\providecommand{\WDBCTenSubsetShare}{\textsc{TBD}}
\renewcommand{\WDBCTenSubsetShare}{0.04\%}
\providecommand{\TsuboSevenEnumerated}{\textsc{TBD}}
\renewcommand{\TsuboSevenEnumerated}{14\%}
\providecommand{\TsuboEightEnumerated}{\textsc{TBD}}
\renewcommand{\TsuboEightEnumerated}{11\%}
\providecommand{\TsuboNineEnumerated}{\textsc{TBD}}
\renewcommand{\TsuboNineEnumerated}{7.8\%}
\providecommand{\TsuboTenSlack}{\textsc{TBD}}
\renewcommand{\TsuboTenSlack}{0.00057\%}
\providecommand{\TrpBSevenSlack}{\textsc{TBD}}
\renewcommand{\TrpBSevenSlack}{0.10\%}
\providecommand{\TrpBSevenShare}{\textsc{TBD}}
\renewcommand{\TrpBSevenShare}{69\%}
\providecommand{\TrpBEightSlack}{\textsc{TBD}}
\renewcommand{\TrpBEightSlack}{1.5\%}
\providecommand{\TrpBSevenFullSlack}{\textsc{TBD}}
\renewcommand{\TrpBSevenFullSlack}{0.0026\%}
\providecommand{\TrpBEightFullSlack}{\textsc{TBD}}
\renewcommand{\TrpBEightFullSlack}{0.0029\%}
\providecommand{\TrpBEightFullIneq}{\textsc{TBD}}
\renewcommand{\TrpBEightFullIneq}{149{,}920}
\providecommand{\TsuboEightMaxRegretOfOptimum}{\textsc{TBD}}
\renewcommand{\TsuboEightMaxRegretOfOptimum}{3.2\%}
\providecommand{\LentiEightMaxRegretOfOptimum}{\textsc{TBD}}
\renewcommand{\LentiEightMaxRegretOfOptimum}{32.8\%}
\providecommand{\WDBCEightSubsetSlack}{\textsc{TBD}}
\renewcommand{\WDBCEightSubsetSlack}{0.0017\%}
\providecommand{\TrpBEightMaxRegret}{\textsc{TBD}}
\renewcommand{\TrpBEightMaxRegret}{102\%}
\providecommand{\WDBCSevenSubsetSlack}{\textsc{TBD}}
\renewcommand{\WDBCSevenSubsetSlack}{0.0015\%}
\providecommand{\TrpBEightMeanRegret}{\textsc{TBD}}
\renewcommand{\TrpBEightMeanRegret}{37\%}
\providecommand{\TrpBSevenLooseSlack}{\textsc{TBD}}
\renewcommand{\TrpBSevenLooseSlack}{0.27\%}
\providecommand{\TrpBSevenLooseShare}{\textsc{TBD}}
\renewcommand{\TrpBSevenLooseShare}{54\%}
\providecommand{\LentiEightEnumerated}{\textsc{TBD}}
\renewcommand{\LentiEightEnumerated}{1.8\%}
\providecommand{\LentiSevenEnumerated}{\textsc{TBD}}
\renewcommand{\LentiSevenEnumerated}{9\%}
\providecommand{\CoarsenedCertificates}{\textsc{TBD}}
\renewcommand{\CoarsenedCertificates}{113}
\providecommand{\TrpBSixAdaptiveMidFittedIneq}{\textsc{TBD}}
\renewcommand{\TrpBSixAdaptiveMidFittedIneq}{1{,}725}
\providecommand{\WDBCTenSelectorRegret}{\textsc{TBD}}
\renewcommand{\WDBCTenSelectorRegret}{0.012\%}
\providecommand{\TrpBSevenSelectorRegret}{\textsc{TBD}}
\renewcommand{\TrpBSevenSelectorRegret}{19.4\%}
\providecommand{\TrpBSevenCanonicalRegret}{\textsc{TBD}}
\renewcommand{\TrpBSevenCanonicalRegret}{2.6\%}
\providecommand{\TsuboTenCanonicalRegret}{\textsc{TBD}}
\renewcommand{\TsuboTenCanonicalRegret}{0.60\%}
\providecommand{\AblTerminalFourWithout}{\textsc{TBD}}
\renewcommand{\AblTerminalFourWithout}{5.01\%}
\providecommand{\AblTerminalFourWith}{\textsc{TBD}}
\renewcommand{\AblTerminalFourWith}{2.74\%}
\providecommand{\AblTerminalSixWithout}{\textsc{TBD}}
\renewcommand{\AblTerminalSixWithout}{1.86\%}
\providecommand{\AblTerminalSixWith}{\textsc{TBD}}
\renewcommand{\AblTerminalSixWith}{1.19\%}
\providecommand{\AblTerminalSixIneqWithout}{\textsc{TBD}}
\renewcommand{\AblTerminalSixIneqWithout}{3{,}508}
\providecommand{\AblTerminalSixIneqWith}{\textsc{TBD}}
\renewcommand{\AblTerminalSixIneqWith}{1{,}804}
\providecommand{\CoarsenedIneqSaved}{\textsc{TBD}}
\renewcommand{\CoarsenedIneqSaved}{27\%}
\providecommand{\CoarsenedIneqSavedMax}{\textsc{TBD}}
\renewcommand{\CoarsenedIneqSavedMax}{68\%}
\providecommand{\TrpBSevenLooseFittedShare}{\textsc{TBD}}
\renewcommand{\TrpBSevenLooseFittedShare}{171\%}
\providecommand{\WDBCFitGainMax}{\textsc{TBD}}
\renewcommand{\WDBCFitGainMax}{0.0085}
\providecommand{\AblScheduleSixWithout}{\textsc{TBD}}
\renewcommand{\AblScheduleSixWithout}{0.13\%}
\providecommand{\AblScheduleSixWith}{\textsc{TBD}}
\renewcommand{\AblScheduleSixWith}{0.0023\%}
\providecommand{\AblIneqRatioMin}{\textsc{TBD}}
\renewcommand{\AblIneqRatioMin}{0.69}
\providecommand{\AblIneqRatioMax}{\textsc{TBD}}
\renewcommand{\AblIneqRatioMax}{1.94}
\providecommand{\RCvsRandomPctMinTrpB}{\textsc{TBD}}
\renewcommand{\RCvsRandomPctMinTrpB}{8}
\providecommand{\RCvsRandomPctMaxTrpB}{\textsc{TBD}}
\renewcommand{\RCvsRandomPctMaxTrpB}{45}
\providecommand{\RCvsRandomPctMinWDBC}{\textsc{TBD}}
\renewcommand{\RCvsRandomPctMinWDBC}{56}
\providecommand{\RCvsRandomPctMaxWDBC}{\textsc{TBD}}
\renewcommand{\RCvsRandomPctMaxWDBC}{66}
\providecommand{\RCvsSearchPctMinWDBC}{\textsc{TBD}}
\renewcommand{\RCvsSearchPctMinWDBC}{18}
\providecommand{\RCvsSearchPctMaxWDBC}{\textsc{TBD}}
\renewcommand{\RCvsSearchPctMaxWDBC}{42}
\providecommand{\ClassLevelMaxTwelve}{\textsc{TBD}}
\renewcommand{\ClassLevelMaxTwelve}{0.32\%}
\providecommand{\ClassLevelMaxSeven}{\textsc{TBD}}
\renewcommand{\ClassLevelMaxSeven}{0.25\%}
\providecommand{\ClassLevelCertificates}{\textsc{TBD}}
\renewcommand{\ClassLevelCertificates}{400}
\providecommand{\ClassLevelConfidence}{\textsc{TBD}}
\renewcommand{\ClassLevelConfidence}{0.95}
\providecommand{\ClassLevelExceedance}{\textsc{TBD}}
\renewcommand{\ClassLevelExceedance}{1.5\%}
\providecommand{\ClassLevelMeanTwelve}{\textsc{TBD}}
\renewcommand{\ClassLevelMeanTwelve}{0.032\%}
\providecommand{\ClassLevelRandomTwelve}{\textsc{TBD}}
\renewcommand{\ClassLevelRandomTwelve}{0.068\%}
\providecommand{\StartBallSixSlack}{\textsc{TBD}}
\renewcommand{\StartBallSixSlack}{0.045\%}
\providecommand{\StartBallTwelveSmallGap}{\textsc{TBD}}
\renewcommand{\StartBallTwelveSmallGap}{0.036\%}
\providecommand{\StartBallTwelveLargeGap}{\textsc{TBD}}
\renewcommand{\StartBallTwelveLargeGap}{0.16\%}
\providecommand{\WDBCTwentyIneq}{\textsc{TBD}}
\renewcommand{\WDBCTwentyIneq}{10{,}485{,}761}
\providecommand{\WDBCTwentyOrders}{\textsc{TBD}}
\renewcommand{\WDBCTwentyOrders}{2.4\cdot10^{18}}
\providecommand{\WDBCTwentySelectorRegret}{\textsc{TBD}}
\renewcommand{\WDBCTwentySelectorRegret}{0.018\%}
\providecommand{\TrpBStopAboveFour}{\textsc{TBD}}
\renewcommand{\TrpBStopAboveFour}{2.6\%}
\providecommand{\TrpBStopAboveFive}{\textsc{TBD}}
\renewcommand{\TrpBStopAboveFive}{7.9\%}
\providecommand{\TrpBStopBelowSix}{\textsc{TBD}}
\renewcommand{\TrpBStopBelowSix}{0.79\%}
\providecommand{\TrpBEightMaxRegretOfOptimum}{\textsc{TBD}}
\renewcommand{\TrpBEightMaxRegretOfOptimum}{108\%}
\providecommand{\TrpBEightFullSlackOfOptimum}{\textsc{TBD}}
\renewcommand{\TrpBEightFullSlackOfOptimum}{0.0031\%}
\providecommand{\TsuboEightGapOneMinute}{\textsc{TBD}}
\renewcommand{\TsuboEightGapOneMinute}{0.042\%}
\providecommand{\TsuboEightGapTenMinutes}{\textsc{TBD}}
\renewcommand{\TsuboEightGapTenMinutes}{0.029\%}
\providecommand{\WDBCTwelveCertCPUHours}{\textsc{TBD}}
\renewcommand{\WDBCTwelveCertCPUHours}{0.18}
\providecommand{\WDBCTwentyCertCPUHours}{\textsc{TBD}}
\renewcommand{\WDBCTwentyCertCPUHours}{50}
\providecommand{\WDBCTwelveEnumHours}{\textsc{TBD}}
\renewcommand{\WDBCTwelveEnumHours}{1{,}211}
\providecommand{\WDBCTwentyEnumHours}{\textsc{TBD}}
\renewcommand{\WDBCTwentyEnumHours}{3.7\cdot10^{12}}
\providecommand{\WDBCLookaheadShareEight}{\textsc{TBD}}
\renewcommand{\WDBCLookaheadShareEight}{0.2\%}
}{}

\begin{document}

\title{Regret-Me-Not: Certifying Training Order \\ via Subset-Bellman Inequalities}
\author{Frederik Kelbel$^{1}$, Denali Archer$^{2}$, Alessandra Russo$^{1}$ \\[4pt]
$^{1}$Department of Computing, Imperial College London \\
$^{2}$Department of Genetics, University of Cambridge \\
\texttt{f.kelbel@ic.ac.uk}, \texttt{daa46@cam.ac.uk}, \texttt{a.russo@imperial.ac.uk}}
\date{}
\maketitle

\begin{abstract}
The order in which $n$ training updates are applied can substantially change the final loss of a model. We efficiently certify terminal training-order regret, the difference between the final loss of a chosen order and the best of all $n!$ orders. Using Bellman inequalities, our certificates provide a lower bound on the best terminal loss achievable from each training history. These histories are defined by the updates applied thus far, distinguishing their order only when different sequences of the same updates diverge. For affine updates, we prove that polynomial certificates are exact under strict first-order margins, but leave a gap under ties. Using affine updates on protein-stability and gene-regulatory sequence activity data, where regret reaches $3.2\%$ and $32.8\%$ of the final loss, respectively, we obtain certified optimality gaps below $0.0001\%$ after enumerating only $11\%$ and $1.8\%$ of the orders at $n=8$. For neural networks, bounds for each update certify the optimal loss to within $0.0017\%$ on a breast-cancer classification task and $0.0031\%$ on a protein-engineering task where order effects reach $108\%$ of the final loss. Finally, we order updates by the exact effect of swapping each pair on the training loss, recomputed after each update. Across new starting checkpoints of both networks, our proposed selector achieves lower mean regret than random, greedy, and Lie-bracket ordering at every $n$.
\end{abstract}

\section{Introduction}
\label{sec:intro}
Curriculum learning deliberately controls the order in which a model encounters training data. We study a specific aspect of this: how much final
prediction loss can be attributed to the ordering of a fixed set of training
updates? We fix a starting model checkpoint and a set of updates, then ask how much additional loss a selected ordering incurs relative to the best permutation of those same updates. We call this difference in final prediction loss
\emph{terminal training-order regret}. A certificate provides a verifiable upper bound on this regret without requiring the best order to be found.
Even for a linear model with convex quadratic loss, minimizing the loss over
model parameters does not determine the best order of a fixed, finite set of
updates. Their compositions can depend on order, and the global minimizer may
be unreachable within this training budget. Biological sequence datasets are particularly well suited to this problem: rather than i.i.d.\ samples, updates correspond to distinct biological domains or sequence clusters whose differing feature distributions produce strong non-commutativity and substantial order effects.

Prior work approaches training order in several ways: example ordering has been studied as a means of improving learning \citep{wu2021curricula}, random-reshuffling theory analyses convergence under permutations \citep{safran2020shuffling}, and gradient balancing constructs data permutations with improved convergence guarantees \citep{lu2022grab}. Backward-error analysis shows that the finite training updates used in stochastic gradient descent can interact differently depending on their order \citep{smith2021origin,dherin2023implicit}, an effect that can be exploited by data-ordering attacks \citep{shumailov2021manipulating}. Lie brackets of gradient fields predict which of two orderings better suits a target domain and, using per-step brackets that require the target gradient, can rank larger sets \citep{sweeney2026geometry}; they also explain path dependence in unlearning \citep{kumar2026pathdependence}. Bayesian optimization over permutations \citep{deshwal2022permutation} instead treats the objective as an expensive black box and evaluates orders proposed by a Gaussian process with Kendall or Mallows kernels. Our selector (Section~\ref{subsec:selection}) appends one update at a time, using the exact effect of swapping two updates on the training loss, and our certificates bound its regret against the best of all $n!$ orders.

Interval, polyhedral, and mixed-integer bounds propagated through gradient training certify poisoning robustness, unlearning and privacy for a fixed data order \citep{lorenz2024fullcert,sosnin2026abstract}. Static-network verifiers combine polyhedral and interval abstractions \citep{singh2019deeppoly} or bound differences between paired executions \citep{paulsen2020reludiff,banerjee2024relational}, and Taylor models and zonotopes are standard in reachability of neural control systems \citep{schilling2022verification}. Minimizing the terminal loss over a union of reachable sets also provides a lower bound on the best achievable loss, but the bound becomes loose wherever states from different orders are merged; value potentials, lower bounds on the best final loss reachable from each state, tighten this bound.

To certify all orders, we assign history-indexed scalar potentials to intermediate states; verified local inequalities yield a lower bound valid for every ordering. Additive potentials are exact under strict margins but can be weaker when two updates tie in their first-order effects. Thus, our certificates distinguish the order of past updates only where orderings diverge. Our Bellman structure draws on subset and approximate dynamic programming \citep{held1962dynamic,defarias2003linear,guestrin2003factored}, lower bounds from Bellman inequalities for switched and piecewise-affine systems \citep{rantzer2000piecewise,moehle2015perspective}, and memory-refined state-space relaxations \citep{roberti2014ngpath}. Relaxed decision diagrams merge and split the states of discrete sequencing problems \citep{cire2013multivalued}; we merge the continuous training states that different orders reach into sets that provably contain them, each with its own potential. The assignment-based argument in Appendix~\ref{app:structural-allpair} is related to linearization-based lower bounds for binary quadratic optimization \citep{hu2021linearization}.

Each certificate is for a given training program: one checkpoint, one data set and one split of the updates into blocks. We organize our contributions across affine and nonlinear training dynamics:
(1)~On $n$ affine updates of a $d$-dimensional state whose linear parts, perturbed by $\varepsilon$, commute to $\mathcal{O}(\varepsilon^2)$ but whose first-order scores tie, additive certificates with $\mathcal{O}(n^2 d)$ parameters on shared stage boxes can lose $\Omega(\varepsilon)$ against one potential per subset (Proposition~\ref{prop:additive-first-order-gap}). Under strict score margins, both kinds of certificate are exact for small perturbations (Theorem~\ref{thm:strict-margin-exactness}). In nonlinear dynamics, the third-order expansion $J_3$ of the final loss in the step size (Theorem~\ref{thm:nonlinear-hierarchy}) removes a cubic defect that pairwise order models can incur (Proposition~\ref{prop:nonlinear-pairwise-obstruction}).
(2)~We introduce \textbf{Prefix-BnB} (Algorithm~\ref{alg:prefix-bnb}) for affine sequences. Its subset-Bellman node bounds certify two biological affine programs at $n=8$ exactly up to outward rounding, Tsuboyama protein stability \citep{tsuboyama2023megascale} and lentiMPRA \citep{Agarwal2025-xm}, while enumerating only \TsuboEightEnumerated{} and \LentiEightEnumerated{} of the orders. For nonlinear programs we introduce \textbf{anchored subset-Bellman certificates} (Section~\ref{subsec:anchored}). They propagate verified Taylor models of whole training blocks over a history-refined state graph, fit their potentials by linear programming, and certify WDBC \citep{street1993nuclear} to within \WDBCEightSubsetSlack{} on the $2^n$ subset graph and TrpB \citep{Johnston2024-dv}, whose order effects reach \TrpBEightMaxRegret{} of the checkpoint's loss, to within \TrpBEightFullSlack{} on the permutation tree, both at $n=8$. On WDBC the subset certificate scales to $n=20$ ($\WDBCTwentyOrders{}$ orders), where it certifies the order of our selector to within \WDBCTwentySelectorRegret{} of the best order.
(3)~We introduce the \textbf{receding commutator selector} (Section~\ref{subsec:selection}), which orders blocks by recomputing the swap effects of the remaining pairs on the training loss after each update and lets validation-confirmed complete runs overrule it. Its regret bound separates the error of modelling order effects as a sum over pairs of blocks from the mismatch between the training and target losses (Proposition~\ref{prop:selector}). The selector has lower mean regret than random, greedy, and Lie-bracket ordering \citep{sweeney2026geometry} at every $n$ (Figure~\ref{fig:sequential-selection}).

\section{Preliminaries}
\label{sec:problem-formulation}
\label{subsec:problem-regret-dynamics}%
\label{subsec:problem-episodic-baselines}%
Let $x\in\mathcal{X}\subseteq\mathbb{R}^d$ denote the training state, recording model parameters and any auxiliary optimizer variables such as momentum. Set an initial state $x_0\in\mathcal{X}$,
$T_1,\ldots,T_n:\mathcal{X}\to\mathcal{X}$ update maps, and
$\ell:\mathcal{X}\to\mathbb{R}$ a terminal prediction loss.
Let $\mathfrak{S}_n$ denote the symmetric group of bijections $\pi:\{1,\ldots,n\}\to\{1,\ldots,n\}$.
For a permutation $\pi\in \mathfrak{S}_n$, define
\[
  x_0^\pi=x_0,\qquad x_t^\pi=T_{\pi(t)}(x_{t-1}^\pi),\qquad L(\pi)=\ell(x_n^\pi),
\]
for $t=1,\ldots,n$, where $x_t^\pi$ denotes the state after $t$ updates. The terminal training-order regret of a selected order $\widehat\pi\in \mathfrak{S}_n$ is
\[
  R(\widehat\pi)=L(\widehat\pi)-L^\star,\qquad L^\star:=\min_{\pi\in \mathfrak{S}_n}L(\pi).
\]
Because updates generally do not commute ($T_i \circ T_j \neq T_j \circ T_i$), trajectory endpoints depend on the order, and the $n!$ orders cannot be enumerated for large $n$. We therefore seek a verifiable certificate: a sound $\underline L \le L^\star$, which bounds the regret of every order by $R(\widehat\pi) \le \overline R(\widehat\pi) := L(\widehat\pi) - \underline L$. We call $L^\star-\underline L$ its \emph{slack}.
For gradient descent without auxiliary optimizer variables, $x=\theta$ and $T_i(\theta)=\theta-\eta_i\nabla f_i(\theta)$, where $f_i:\mathbb{R}^d\to\mathbb{R}$ is the differentiable training loss of block $i$, and $\eta_i>0$ is its fixed step size. We evaluate the final model using a terminal loss $\ell$ on held-out target data, the target loss, and write $\ell_{\mathrm{tr}}$ for the aggregate training loss (the mean loss over the rows of all blocks, so each block is weighted by its number of rows). We consider this case within the more general setting of affine updates and a convex quadratic terminal loss:
\[
  T_i(x)=A_i x+b_i,
  \qquad
  \ell(x)=\tfrac12 x^\top Qx+r^\top x+c,
\]
where $A_i,Q\in\mathbb{R}^{d\times d}$, $b_i,r\in\mathbb{R}^d$,
$c\in\mathbb{R}$, with $Q=Q^\top\succeq0$. For quadratic training losses $f_i$ with $x=\theta$, $A_i=I_d-\eta_i\nabla^2 f_i$ and $b_i=-\eta_i\nabla f_i(0)$.

For nonlinear predictors $h_\theta$ trained with squared or logistic loss on $n$ data blocks $B_i$, selectors never observe the target and evaluate only $\ell_{\mathrm{tr}}$ and possibly a validation loss $\ell_{\mathrm{val}}$ disjoint from it.
The resulting training updates $T_i(\theta)$ are generally non-affine. Factoring an overall scale $\alpha > 0$ out of the step sizes, we write $T_i^\alpha$ for the resulting update maps and represent each by its exact scaled displacement field $\bar v_i^\alpha(x) := \frac{x - T_i^\alpha(x)}{\alpha}$, so that identically
\begin{equation}
  T_i^\alpha(x) \;=\; x - \alpha \bar v_i^\alpha(x).
  \label{eq:nonlinear-update-form}
\end{equation}
For a single gradient step $T_i(\theta) = \theta - \eta_i \nabla f_i(\theta)$, $\bar v_i^\alpha(\theta) = \frac{\eta_i}{\alpha} \nabla f_i(\theta)$ recovers the ordinary scaled gradient field. When each permuted unit is a \emph{macro-block}, a composition of several elementary updates (or a continuous flow map), $\bar v_i^\alpha$ is the displacement field of the composite map. The checkpoint, data blocks, step sizes, and evaluation set are fixed across permutations. Each update is applied exactly once.

The stopping action STOP keeps the checkpoint, with loss $L^{\mathrm{stop}}:=\ell(x_0)$, so an order helps if and only if $L(\pi)<L^{\mathrm{stop}}$. Selectors are evaluated over episodes with different checkpoints by regret in percent of $L^{\mathrm{stop}}$, and compared with the mean regret of a random order, $(n!)^{-1}\sum_{\pi\in\mathfrak{S}_n}R(\pi)$. Percentages are of $L^{\mathrm{stop}}$ for the selector episodes and the TrpB certificates, of the optimum $L^\star$ for certificate slack on the other programs, and of the order's own loss $L(\widehat\pi)$ for certified regret on them.

\section{Methodology and Theoretical Guarantees}
\label{sec:methodology}

To certify terminal regret without enumerating all orders, we construct lower-bounding potential functions over domains of reachable intermediate training states, indexed by training histories, and verify local one-step Bellman inequalities between them. The affine and nonlinear certificates share this structure. Both initialize their potentials by propagating the terminal-loss gradient backward through the remaining updates (a gradient pullback), and then optimize the resulting potentials; they differ in their state domains and in how much training history they retain.

\subsection{Affine Dynamics and Bellman Certification}
\label{subsec:method-bellman}
Write $[n]=\{1,\ldots,n\}$. We adapt the Bellman verification principle to sequential permutations. Let an ordered prefix $p = (i_1, \ldots, i_t)$ denote the sequence of updates applied so far, with applied set $S(p) = \{i_1, \ldots, i_t\}$, empty sequence $p=\varnothing$ before training begins, and $p\cdot i$ the sequence extended by update $i\notin S(p)$ (likewise, $p\cdot\sigma$ appends a sequence $\sigma$). A \emph{vertex map} assigns each prefix $p$ a vertex $v(p)$ of a directed graph, with applied set $S(v(p))=S(p)$ and root $v_0 := v(\varnothing)$. We call the vertex map \emph{consistent} if taking an unused update $i\notin S(v)$ from vertex $v$ uniquely determines the next vertex, denoted $v\oplus i := v(p\cdot i)$, for any prefix with $v(p)=v$. Since updates need not commute, different prefixes mapped to the same vertex can reach different states. Each vertex $v$ therefore carries a state domain $D_v\subseteq\mathcal{X}$ (such as an interval box or ball) that encloses all states reached by its prefixes, and a potential $\underline L_v:\mathcal{X}\to\mathbb{R}$ meant to bound from below the terminal loss still achievable with the remaining updates $[n]\setminus S(v)$. One-step transition inequalities between successors then bound all $n!$ trajectories at once:

\begin{theorem}
\label{thm:bellman-soundness}
For a consistent vertex map, if $x_0\in D_{v_0}$, $T_i(D_v)\subseteq D_{v\oplus i}$ and $\underline L_v\le\underline L_{v\oplus i}\circ T_i$ on $D_v$ for every vertex $v$ and unused $i$, and $\underline L_v\le\ell$ on $D_v$ for vertices of complete orders, then $\underline L_{v_0}(x_0)\le\min_{\pi\in\mathfrak S_n}L(\pi)$.
\end{theorem}
Every order follows a unique path of vertices, along which the proof telescopes these inequalities (Appendix~\ref{app:bellman-proof}), and $\underline L=\underline L_{v_0}(x_0)\le L^\star$ gives the regret bound $\overline R$ of every order. The simplest vertex map ignores the order of past updates: all prefixes that applied the same set $S\subseteq[n]$ of updates share one vertex, with one domain $D_S$ and one potential $\underline L_S$, giving $2^n$ vertices. To keep more history, a vertex $(S,s)$ also records the last $k$ applied updates $s$ in order; taking update $i$ leads to the set $S\cup\{i\}$ with the last $k$ entries of $s\cdot i$. Both maps are consistent, and they range from the $2^n$ subsets ($k=0$) to the full permutation tree ($k=n-1$); suffixes of varying length give the adaptive graphs of Section~\ref{subsec:anchored}. Compact certificates are not guaranteed in general: already for single gradient steps on convex quadratics with commuting curvatures, deciding whether some order reaches a given loss is NP-complete, so certificates of polynomial size, checked in polynomial time, for every program would imply $\mathrm{NP}=\mathrm{coNP}$ (Proposition~\ref{prop:hardness}, Appendix~\ref{app:hardness}).

\label{subsec:method-domains}%
To bound all orders without maintaining $2^n$ separate subset domains $\{D_S\}$, when a polynomial number of domains is desired we instantiate the theorem with the shared stage boxes $D_S := D_{|S|}$. We enclose all states reachable after $t$ updates in an axis-aligned box $D_t = [\underline x_t,\overline x_t] \subseteq \mathcal{X}$ with $\underline x_t,\overline x_t\in\mathbb R^d$. Starting from $D_0=\{x_0\}$, boxes are constructed inductively by taking the envelope over all candidate updates, coordinatewise:
\[
  \underline x_{t+1} = \min_{i\in[n]}\ \inf_{x\in D_t} T_i(x),\qquad
  \overline x_{t+1} = \max_{i\in[n]}\ \sup_{x\in D_t} T_i(x),
\]
which guarantees successor closure $T_i(D_t)\subseteq D_{t+1}$ for all $i\in[n]$ and $t<n$, which implies $T_i(D_S)\subseteq D_{S\cup\{i\}}$ for all $i\notin S$. For affine updates $T_i(x)=A_i x+b_i$, these bounds evaluate in closed form via standard interval products and are verified with outward-rounded interval arithmetic. Since $D_t$ does not track history, it also encloses trajectories that repeat updates.

\label{subsec:method-additive}%
Drawing on basis-function dynamic programming \citep{defarias2003linear,guestrin2003factored,moehle2015perspective}, we consider affine potentials $\underline L_S$ with slopes $a_S$. At the terminal stage $S=[n]$, we take the tangent $\underline L_{[n]}(x)=\ell(z)+\nabla\ell(z)^\top(x-z)$ at a reference state $z\in\mathcal{X}$, with slope $a_{[n]}=\nabla\ell(z)$; convexity of the terminal loss guarantees $\underline L_{[n]}\le\ell$.
For $t=|S|<n$, we restrict them to the normalized additive form $\underline L_S=\phi_{t,0}+\sum_{j\in S}\phi_{t,j}$, with affine functions $\phi_{t,0},\ldots,\phi_{t,n}$ shared across all subsets of size $t$, which needs only $\mathcal O(n^2 d)$ parameters instead of $\mathcal O(2^n d)$.

Let $L^\star_{\mathrm{conv}} := \min_{y\in\operatorname{conv}\{x_n^\pi:\pi\in\mathfrak S_n\}}\ell(y)$. Let $\underline L_{\mathrm{sub}}$ be the supremum of $\underline L_\varnothing(x_0)$ over all reference states $z$ and all affine potentials $\underline L_S$, one for each subset $S$, that satisfy the inequalities of Theorem~\ref{thm:bellman-soundness} on the stage boxes $D_{|S|}$, and let $\underline L_{\mathrm{add}}\le\underline L_{\mathrm{sub}}$ be the supremum over additive potentials. The certificate gap splits into three non-negative terms ($\underline L_{\mathrm{sub}}\le L^\star_{\mathrm{conv}}$ because the inequalities give $\underline L_\varnothing(x_0)\le\underline L_{[n]}(x_n^\pi)$ along every order $\pi$, and averaging over orders, with the tangent $\underline L_{[n]}$ affine and below $\ell$, gives $\underline L_\varnothing(x_0)\le\ell(y)$ for every $y$ in the hull):
$L^\star - \underline L_{\mathrm{add}} = (L^\star - L^\star_{\mathrm{conv}}) + (L^\star_{\mathrm{conv}} - \underline L_{\mathrm{sub}}) + (\underline L_{\mathrm{sub}} - \underline L_{\mathrm{add}})$,
the discrete-to-convex, stage-domain relaxation and additive representation gaps. Our structural results concern the representation gap, for near-scalar affine updates
\begin{equation}
\label{eq:perturbed-affine-setup}
  T_i(x) = A_i x + b_i, \qquad A_i = qI + \varepsilon H_i, \qquad x_0 = 0,
\end{equation}
where nominal shrinkage is $q\in(0,1)$, $H_i \in \mathbb{R}^{d\times d}$ are linear perturbations, $\varepsilon$ controls their scale, and $x_n^\pi(\varepsilon)$ denotes the terminal state under order $\pi$, with the isotropic loss $\ell(x)=\tfrac12\|x-x^\star\|_2^2$. At $\varepsilon=0$, nominal shrinkage $q<1$ discounts earlier updates more heavily. Let $K_0 = \operatorname{conv}\{x_n^\pi(0)\}$ be the convex hull of the unperturbed endpoints. Its point closest to $x^\star$, $\operatorname{proj}_{K_0}(x^\star)$, minimizes $\ell$ over $K_0$, and we let $g_0$ be the loss gradient $\nabla\ell(x)=x-x^\star$ evaluated at $x=\operatorname{proj}_{K_0}(x^\star)$, that is, $g_0=\operatorname{proj}_{K_0}(x^\star)-x^\star$. To first order, the loss is minimized by placing updates with larger $g_0^\top b_i$ earlier so they are shrunk most; we call $g_0^\top b_i$ the \emph{score} of update $i$.

\begin{proposition}
\label{prop:additive-first-order-gap}
In setup~\eqref{eq:perturbed-affine-setup} with $n=4$, $d=2$ and $q=1/2$, there exist $x^\star$, $H_i$ and $b_i$ such that $\underline L_{\mathrm{sub}}-\underline L_{\mathrm{add}}\ge\frac{45}{299}\varepsilon$ for all $0<\varepsilon\le1/128$.
\end{proposition}
The witness matrices $H_i$, biases $b_i$, and dual certificates appear in Appendix~\ref{app:structural-limitation}. The linear parts commute to $\mathcal{O}(\varepsilon^2)$, and the translations do not commute even at $\varepsilon=0$: $T_i(T_j(x)) - T_j(T_i(x)) = (1-q)(b_i - b_j) + \mathcal{O}(\varepsilon)$. The gap arises because all scores of the witness tie, so the $\mathcal{O}(\varepsilon)$ coupling $\varepsilon(H_ib_j-H_jb_i)$ decides the order, and additive certificates on the shared boxes $D_t$ can then lose $\Omega(\varepsilon)$ even though the linear dynamics nearly commute.
Conversely, the gap is $\mathcal O(\varepsilon)$ throughout setup~\eqref{eq:perturbed-affine-setup}, so the loss on the witness is of exact order $\varepsilon$, and its first-order part vanishes when the updates decouple (Theorem~\ref{thm:all-pair-allowance}, Appendix~\ref{app:structural-allpair}).
Under strict score margins, this representation gap disappears entirely: the additive certificate is as tight as the richer subset certificate.
\begin{theorem}
\label{thm:strict-margin-exactness}
In setup~\eqref{eq:perturbed-affine-setup} with any initial state $x_0$ in place of $0$, suppose the scores are distinct and let $\pi^\star$ sort them in decreasing order. Then there is an explicitly checkable $\bar\varepsilon>0$ such that $\underline L_{\mathrm{add}}=L(\pi^\star)$ for all $|\varepsilon|\le\bar\varepsilon$.
\end{theorem}
Since $\underline L_{\mathrm{add}}\le\underline L_{\mathrm{sub}} \le L^\star_{\mathrm{conv}}\le L^\star\le L(\pi^\star)$ always holds, the order $\pi^\star$ is then optimal and all three gaps vanish, without requiring the perturbed matrices $A_i(\varepsilon)$ to commute. For $x_0\ne0$ the hull $K_0$ is shifted by $q^nx_0$, and the scores use the corresponding $g_0$. Distinct scores force $g_0\ne0$, and $\pi^\star$ is verified by one sort (Appendix~\ref{app:structural-margin}).
Additive potentials have $\mathcal{O}(n^2d)$ coefficients, but their constraints range over all subset transitions on the boxes $D_t$ (polynomially many only for fixed $d$; residuals are checked and repaired stagewise, Appendix~\ref{app:bias-repair}). Since additive potentials can leave a first-order gap when orders tie, both certificates below keep one potential per subset of applied updates and add history only where the bound needs it. The certificate that is exact in Theorem~\ref{thm:strict-margin-exactness} pulls the terminal gradient back along the optimal order (Appendix~\ref{app:structural-margin}), which is why both certificates start from pulled-back slopes.
To achieve tight certificates on concrete update sequences, \textbf{Prefix-BnB} (Algorithm~\ref{alg:prefix-bnb}) searches over ordered prefixes $p=(i_1,\ldots,i_t)$ with exact intermediate states $x_p = T_{i_t}\circ\cdots\circ T_{i_1}(x_0)$ and unapplied updates $U(p)=[n]\setminus\{i_1,\ldots,i_t\}$. Its node bound $\underline L(p)$ lower-bounds all completions $\sigma$ of $p$ using the subset-Bellman certificate of Theorem~\ref{thm:bellman-soundness}. The node bound treats the remaining updates as a problem of its own that starts at $x_p$: for each subset $S\subseteq U(p)$ of them, a box $D_p(S)$ encloses the states reached from $x_p$ by applying the updates of $S$ in any order (interval hulls, Algorithm~\ref{alg:prefix-bnb}), and we choose affine slopes $a_S$ terminating at $a_{U(p)}=\nabla\ell(z)$ for a reference point $z$. Expanding $S$ by an unapplied update $j\in U(p)\setminus S$ incurs the transition cost $a_{S\cup\{j\}}^\top T_j(x)-a_S^\top x$, which is at least the verified edge cost $c_p(S,j)=\inf_{x\in D_p(S)}\bigl(a_{S\cup\{j\}}^\top T_j(x)-a_S^\top x\bigr)$. Backwards dynamic programming over the subset lattice then computes the minimal cost-to-go $V_p(S)$ across all completions:
\begin{gather*}
  \underline L(p)=\ell(z)-\nabla\ell(z)^\top z+a_\varnothing^\top x_p+V_p(\varnothing),\\
  V_p(S)=\min_{j\in U(p)\setminus S}\bigl[c_p(S,j)+V_p(S\cup\{j\})\bigr],
\end{gather*}
with $V_p(U(p))=0$. By convexity and telescoping, $\underline L(p)$ bounds every completion of $p$, evaluating $|U(p)|\,2^{|U(p)|-1}$ edges. Slopes and $z$ affect only tightness and are stored in the certificate. We start from mean adjoints $a_S=\operatorname{mean}_{j\in U(p)\setminus S}A_j^\top a_{S\cup\{j\}}$, whose edge residuals vanish when the linear parts commute, with $z$ at the end of the minimizing path, and improve both by gradient ascent on the bound. A frontier $\mathcal{F}$ is a \emph{complete prefix cover} of $\mathfrak{S}_n$ when it is an antichain under prefix inclusion with $\sum_{p\in\mathcal{F}} (n - |p|)! = n!$, and then $\underline L=\min_{p\in\mathcal{F}} \underline L(p)$ is a certificate. Best-first search expands the node with the least bound, children inherit their parent's bound, and a selected node with at most three remaining updates is closed by evaluating its completions (for the fixed-point lentiMPRA programs exactly, in their integer arithmetic); the search is exact once a closed node is selected, and every recorded frontier is replayed (Appendix~\ref{app:prefix-algorithm}).
Prefix-BnB and the certificates of Section~\ref{subsec:anchored} are two regimes of Theorem~\ref{thm:bellman-soundness}: Prefix-BnB adds history at the start of the order, where the bound is weakest, and the anchored certificates add recent history, where orderings diverge.

\begin{figure*}[t]
  \centering
  \IfFileExists{figures/anchored_frontier_figure.pdf}{%
    \includegraphics[width=\textwidth]{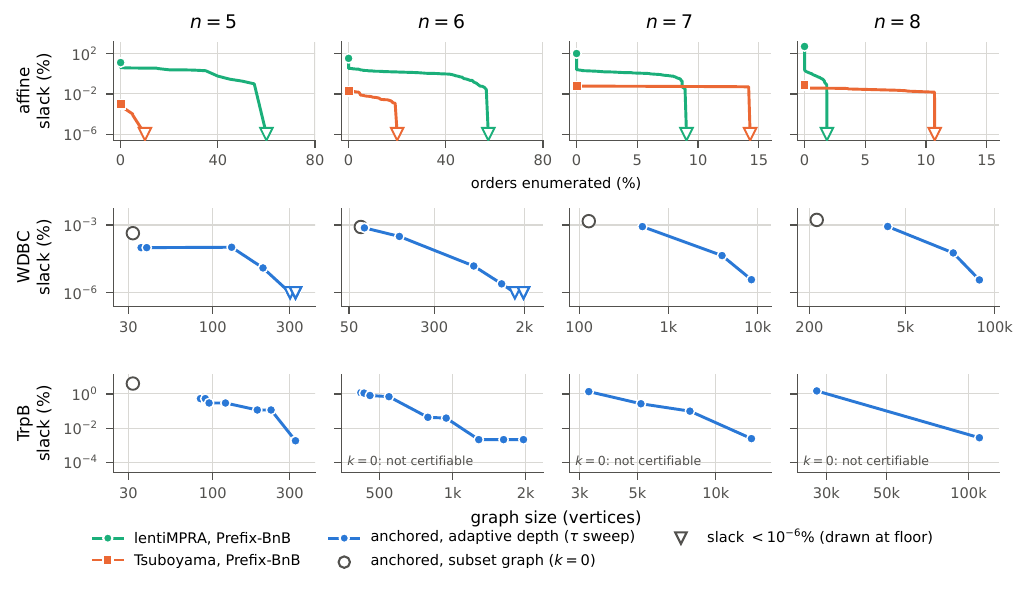}%
  }{%
    \fbox{\parbox[c][0.18\textheight][c]{0.94\linewidth}{\centering
      Certificate slack versus certificate size.}}%
  }%
  \caption{Certificate slack $100\,(L^\star-\underline L)/N$ in percent (log scale) for $n=5$ to $8$ blocks, where $L^\star$ is the exact optimum, $\underline L$ the certified lower bound, and $N=L^{\mathrm{stop}}$ for TrpB and $N=L^\star$ otherwise. No selected order enters: the regret bound $L(\pi)-\underline L$ of every order $\pi$ exceeds its regret $L(\pi)-L^\star$ by exactly $L^\star-\underline L$. Affine row: Prefix-BnB on lentiMPRA and Tsuboyama against the share of orders enumerated, one point per recorded frontier. WDBC and TrpB: anchored certificates against graph size (number of vertices), with adaptive history depth (line, one point per tolerance $\tau$; on TrpB and at $n\le6$ it ends at the full history $k=n-1$) and the subset graph $k=0$ (hollow markers). At $n=7$ and $8$ the certificates are those of Table~\ref{tab:scaling}, where the optimum of WDBC and TrpB is found in floating point. TrpB $k=0$ is not certifiable for $n\ge6$. All certificates are replay-checked.}
  \label{fig:certificate-tightness}
\end{figure*}

\subsection{Nonlinear Order Structure}
\label{subsec:nonlinear-tightness}%
\label{subsec:nonlinear-order-structure}%
For the smooth nonlinear updates $T_i^\alpha(x) = x - \alpha \bar v_i^\alpha(x)$ from~\eqref{eq:nonlinear-update-form} initialized at $x_0$, the terminal loss of each permutation $\pi\in\mathfrak{S}_n$ is approximated locally around the nominal complete-displacement centre $z_\alpha = x_0 - \alpha\sum_{i=1}^n \bar v_i^\alpha(x_0)$.
To leading order in step size $\alpha$, loss variations across permutations depend on pairwise precedence relations $i \prec_\pi j$ (indicating update $i$ was applied before $j$). We define the explicit pairwise order functional
\begin{equation}
  J(\pi) \;=\; \alpha^2 \sum_{i \prec_\pi j} \nabla\ell(x_0)^\top \mathrm{D}\bar v_j^\alpha(x_0)\,\bar v_i^\alpha(x_0),
  \label{eq:pairwise-order-functional}
\end{equation}
where $\mathrm{D}\bar v_j^\alpha(x_0) \in \mathbb{R}^{d\times d}$ denotes the Jacobian matrix of the complete displacement field evaluated at $x_0$ (which reduces to the scaled Hessian $\frac{\eta_j}{\alpha}\nabla^2 f_j(x_0)$ for single gradient steps). Around the nominal endpoint loss $\ell(z_\alpha)$, whenever a uniform envelope
\begin{equation}
  |L(\pi) - \ell(z_\alpha) - J(\pi)| \;\le\; \varepsilon_{\mathrm{nl}}
  \qquad (\forall \pi\in\mathfrak{S}_n)
  \label{eq:nonlinear-envelope}
\end{equation}
holds, the triangle inequality gives $|R(\widehat\pi)-[J(\widehat\pi)-J^\star]|\le 2\varepsilon_{\mathrm{nl}}$ with $J^\star=\min_\pi J(\pi)$, so a surrogate margin exceeding $2\varepsilon_{\mathrm{nl}}$ identifies the optimal order (Appendix~\ref{app:nonlinear-differences}); this is the nonlinear counterpart of the strict-margin stability in Theorem~\ref{thm:strict-margin-exactness}.
We call $\Psi(\pi)=\beta_0+\sum_{i<j}\beta_{ij}\mathbf 1\{i\prec_\pi j\}$, with arbitrary coefficients, a \emph{pairwise order model}; $J$ is one. To capture third-order non-commutativity, we extend $J$ to the cubic order model $J_3$, which adds the terms of order $\alpha^3$: ordered-triple, diagonal second-order, and terminal-curvature pair terms~\eqref{eq:nonlinear-signatures}. These terms can resolve pairwise ties (Appendix~\ref{app:nonlinear-differences}).
The expansions evaluate derivatives of $\bar v_i^\alpha$ and $\ell$ along segments between $x_0$, prefix states, terminal states and $z_\alpha$, which for small $\alpha$ all lie in a ball around $x_0$ (Appendix~\ref{app:nonlinear-domains}).

\begin{theorem}
\label{thm:nonlinear-hierarchy}
Fix $n$ and $d$, and let $\bar v_i^\alpha$ and $\ell$ be $C^{1,1}$ on a ball of fixed radius around $x_0$, with constants independent of $\alpha$. Then for all sufficiently small $\alpha$ and all $\pi\in\mathfrak{S}_n$, $|L(\pi)-\ell(z_\alpha)-J(\pi)|=\mathcal{O}(\alpha^3)$. If they are also $C^{2,1}$ there, then $|L(\pi)-\ell(z_\alpha)-J_3(\pi)|=\mathcal{O}(\alpha^4)$.
\end{theorem}

Pairwise models can nevertheless miss a cubic term that $J_3$ captures, analogous to the additive limitation of Proposition~\ref{prop:additive-first-order-gap}:

\begin{proposition}
\label{prop:nonlinear-pairwise-obstruction}
There is a one-hidden-unit $\tanh$ network with three squared-error updates on which the best pairwise order model has error $\min_\Psi\max_{\pi}|L(\pi)-\Psi(\pi)|=\Theta(\alpha^3)$ as $\alpha\to0$.
\end{proposition}

The proof gives the sharp constant (Appendix~\ref{app:nonlinear-pairwise}). These results identify the cubic effect that pairwise descriptions can miss, an error that the selector bound of Section~\ref{subsec:selection} carries explicitly, but expansions are not our certification route: at practical step sizes we certify the value function directly, for training in exact real arithmetic (Section~\ref{subsec:anchored}).

\subsection{Anchored Subset-Bellman Certificates}
\label{subsec:anchored}%
\label{subsec:method-nonlinear-certification}%
\label{subsec:method-nonlinear-assurance}%
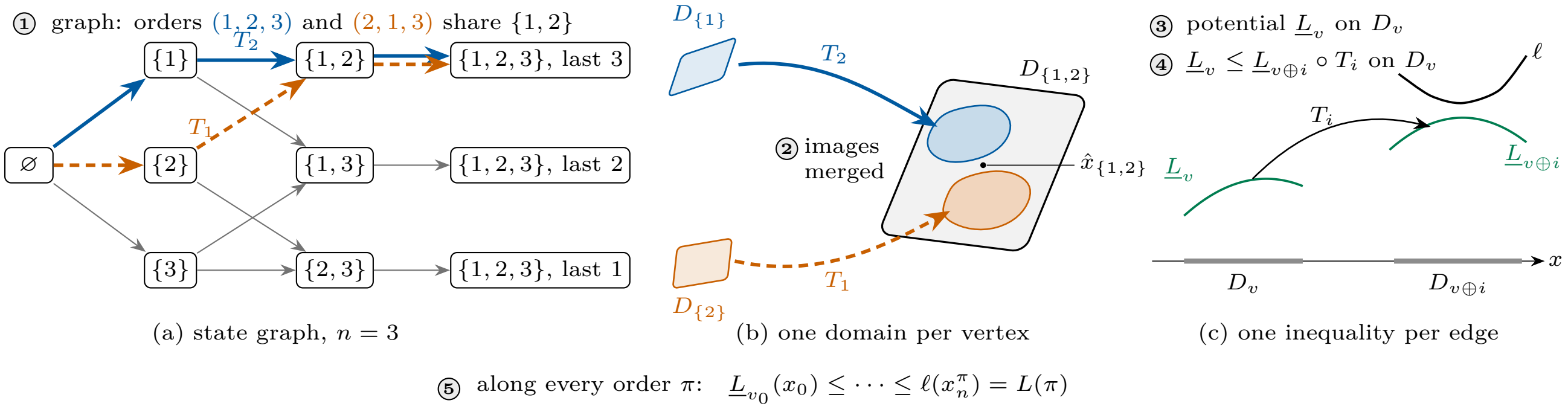
\begin{figure*}[t]
  \centering
  \definecolor{cA}{RGB}{0,90,160}%
\definecolor{cB}{RGB}{200,95,0}%
\definecolor{cC}{RGB}{0,125,80}%
\begin{tikzpicture}[x=1cm,y=1cm,>=Stealth,font=\scriptsize,
  vtx/.style={draw,rounded corners=2pt,inner sep=2pt,minimum height=11pt,minimum width=15pt,fill=white},
  edge/.style={->,line width=0.4pt,draw=black!55},
  pa/.style={->,line width=1.1pt,draw=cA},
  pb/.style={->,line width=1.1pt,draw=cB,densely dashed},
  badge/.style={circle,draw,inner sep=0.6pt,font=\tiny\bfseries,fill=black!8}]
\node[vtx] (r)  at (0,0)      {$\varnothing$};
\node[vtx] (a1) at (1.55,1.15) {$\{1\}$};
\node[vtx] (a2) at (1.55,0)    {$\{2\}$};
\node[vtx] (a3) at (1.55,-1.15){$\{3\}$};
\node[vtx] (b12) at (3.35,1.15) {$\{1,2\}$};
\node[vtx] (b13) at (3.35,0)    {$\{1,3\}$};
\node[vtx] (b23) at (3.35,-1.15){$\{2,3\}$};
\node[vtx] (t3) at (5.6,1.15) {$\{1,2,3\}$, last $3$};
\node[vtx] (t2) at (5.6,0)    {$\{1,2,3\}$, last $2$};
\node[vtx] (t1) at (5.6,-1.15){$\{1,2,3\}$, last $1$};
\draw[edge] (r) -- (a3);
\draw[edge] (a1) -- (b13);
\draw[edge] (a2) -- (b23);
\draw[edge] (a3) -- (b13);
\draw[edge] (a3) -- (b23);
\draw[edge] (b13) -- (t2);
\draw[edge] (b23) -- (t1);
\draw[pa] (r) -- (a1);
\draw[pa] (a1) -- node[above,text=cA,inner sep=2.5pt] {$T_2$} (b12);
\draw[pb] (r) -- (a2);
\draw[pb] (a2) -- node[pos=0.2,above left=-3pt and -1pt,text=cB,inner sep=1.5pt] {$T_1$} (b12);
\draw[pa] ([yshift=1.3pt]b12.east) -- ([yshift=1.3pt]t3.west);
\draw[pb] ([yshift=-1.3pt]b12.east) -- ([yshift=-1.3pt]t3.west);
\node[badge] at (-0.05,1.55) {1};
\node[anchor=west] at (0.12,1.55) {graph: orders \textcolor{cA}{$(1,2,3)$} and \textcolor{cB}{$(2,1,3)$} share $\{1,2\}$};
\node[anchor=north] at (2.7,-1.6) {(a) state graph, $n=3$};
\begin{scope}[shift={(7.35,0)}]
  \filldraw[fill=cA!12,draw=cA,line width=0.5pt,rounded corners=1.5pt] (-0.35,0.75) -- (0.25,0.95) -- (0.4,1.4) -- (-0.2,1.2) -- cycle;
  \node[text=cA] at (0.0,1.62) {$D_{\{1\}}$};
  \filldraw[fill=cB!14,draw=cB,line width=0.5pt,rounded corners=1.5pt] (-0.3,-1.35) -- (0.3,-1.25) -- (0.35,-0.8) -- (-0.25,-0.9) -- cycle;
  \node[text=cB] at (0.0,-1.58) {$D_{\{2\}}$};
  \filldraw[fill=black!5,draw=black,line width=0.6pt,rounded corners=4pt] (1.95,-0.75) -- (3.55,-0.95) -- (4.25,0.75) -- (2.65,0.95) -- cycle;
  \node at (3.9,1.02) {$D_{\{1,2\}}$};
  \filldraw[fill=cA!22,draw=cA,line width=0.5pt] plot[smooth cycle,tension=0.8] coordinates {(2.55,0.12) (2.95,0.05) (3.35,0.28) (3.3,0.6) (2.85,0.62) (2.55,0.42)};
  \filldraw[fill=cB!26,draw=cB,line width=0.5pt] plot[smooth cycle,tension=0.8] coordinates {(2.75,-0.62) (3.25,-0.68) (3.6,-0.38) (3.45,-0.1) (2.95,-0.12) (2.7,-0.35)};
  \fill (3.1,0.0) circle (0.9pt);
  \node[anchor=west,inner sep=1pt] at (4.12,0.0) {$\hat x_{\{1,2\}}$};
  \draw[line width=0.3pt] (4.1,0.0) -- (3.14,0.0);
  \draw[pa] (0.42,1.1) .. controls (1.3,1.2) and (1.9,0.8) .. node[above,text=cA,pos=0.45] {$T_2$} (2.6,0.42);
  \draw[pb] (0.38,-1.05) .. controls (1.3,-1.25) and (2.0,-0.9) .. node[below,text=cB,pos=0.45] {$T_1$} (2.74,-0.5);
  \node[badge] at (0.95,0.18) {2};
  \node[anchor=west,align=left,inner sep=1.5pt] at (1.08,0.05) {images\\ merged};
  \node[anchor=north] at (2.0,-1.6) {(b) one domain per vertex};
\end{scope}
\begin{scope}[shift={(12.4,0)}]
  \draw[line width=0.3pt,->] (-0.1,-1.05) -- (4.2,-1.05) node[right,inner sep=1pt] {$x$};
  \draw[line width=1.6pt,black!45] (0.25,-1.05) -- (1.55,-1.05);
  \draw[line width=1.6pt,black!45] (2.55,-1.05) -- (3.95,-1.05);
  \node[below] at (0.9,-1.07) {$D_v$};
  \node[below] at (3.25,-1.07) {$D_{v\oplus i}$};
  \draw[line width=0.7pt] plot[smooth] coordinates {(2.6,1.0) (2.95,0.76) (3.3,0.68) (3.7,0.82) (4.0,1.2)};
  \node[anchor=west,inner sep=1pt] at (4.02,1.25) {$\ell$};
  \draw[line width=0.7pt,cC] plot[smooth,domain=2.5:4.0,samples=20] (\x,{0.52-0.55*(\x-3.3)*(\x-3.3)});
  \node[text=cC,anchor=west,inner sep=1pt] at (3.72,0.08) {$\underline L_{v\oplus i}$};
  \draw[line width=0.7pt,cC] plot[smooth,domain=0.25:1.55,samples=20] (\x,{-0.18+0.25*(\x-0.9)-0.5*(\x-0.9)*(\x-0.9)});
  \node[text=cC,anchor=east,inner sep=1pt] at (0.42,-0.05) {$\underline L_v$};
  \draw[->,line width=0.5pt] (1.0,-0.15) .. controls (1.6,0.45) and (2.2,0.6) .. node[above,pos=0.42,inner sep=1.5pt] {$T_i$} (2.95,0.42);
  \node[badge] at (0.0,1.52) {3};
  \node[anchor=west] at (0.15,1.52) {potential $\underline L_v$ on $D_v$};
  \node[badge] at (0.0,1.1) {4};
  \node[anchor=west] at (0.15,1.1) {$\underline L_v\le\underline L_{v\oplus i}\circ T_i$ on $D_v$};
  \node[anchor=north] at (2.05,-1.6) {(c) one inequality per edge};
\end{scope}
\node[badge] at (4.6,-2.45) {5};
\node[anchor=west] at (4.78,-2.45) {along every order $\pi$:\quad $\underline L_{v_0}(x_0)\le\cdots\le\ell(x_n^\pi)=L(\pi)$};
\end{tikzpicture}
  \vspace{-12pt}%
  \caption{An anchored subset-Bellman certificate for $n=3$ blocks. (a)~A vertex stands for a set of applied blocks, so orders that differ only in their past share vertices; complete orders are kept apart by their last block. (b)~Each vertex has a domain that contains every state its orders reach: the verified images of the incoming edges are merged around an anchor $\hat x_v$. (c)~Each vertex has a quadratic potential, and one inequality per edge is verified on the whole parent domain; at complete orders the potential lies below the loss. The numbers are the steps of Section~\ref{subsec:anchored}.}
  \label{fig:certificate-schematic}
\end{figure*}

As in Prefix-BnB, we certify the value function on a directed state graph (Theorem~\ref{thm:bellman-soundness}), now for nonlinear block maps. A certificate is built in five steps (Figure~\ref{fig:certificate-schematic}). (1)~Choose a graph in which a vertex stands for all prefixes with the same applied set and the same last few updates, so that many orders share each vertex. (2)~Going forward from $x_0$, give every vertex a domain $D_v$: enclose the image of each parent domain under its block, and merge the images that arrive at a vertex into one set. (3)~Give every vertex a potential $\underline L_v$, a quadratic function meant to lie below the best final loss still reachable from the states of $D_v$. (4)~Verify one inequality per edge, $\underline L_v\le\underline L_{v\oplus i}\circ T_i$ on all of $D_v$, and $\underline L_v\le\ell$ on the domains of complete orders. (5)~Along the path of any order these inequalities chain from $\underline L_{v_0}(x_0)$ to its final loss, so $\underline L_{v_0}(x_0)$ bounds the optimum from below. The graph and the potentials affect only how tight this bound is and may be chosen freely: a separate program checks that the stored graph is consistent and replays steps 2 and 4. The potential of a vertex $v$ is the anchored quadratic
\begin{equation}
  \underline L_v(x) \;=\; c_v + g_v^\top(x-\hat x_v) - \tfrac{\mu_v}{2}\|x-\hat x_v\|_2^2,
  \label{eq:anchored-potential}
\end{equation}
with anchor $\hat x_v$, slope $g_v$, curvature $\mu_v\ge0$, and offset $c_v$. Initial slopes pull the terminal gradient back through the blocks by vector--Jacobian products, the nonlinear form of the adjoint slopes of Prefix-BnB; a linear program then fits slopes (nonnegative combinations of fixed directions) and curvatures that maximize $c_{v_0}$ subject to the inequalities at sampled domain points, with constant potentials among the candidates (Appendix~\ref{app:potentials}). Offsets follow from an exact backward recursion: $c_v$ is $\min_{i}\,(c_{v\oplus i}+\lambda_{v,i})$ minus a small replay margin, where $\lambda_{v,i}$ is a verified lower bound on $[\underline L_{v\oplus i}(T_i(x))-c_{v\oplus i}]-[\underline L_v(x)-c_v]$ over $x\in D_v$, so every transition inequality holds by construction.

Each reachable-state domain is represented as a zonotope plus a residual Euclidean ball, $D_v=\{\hat x_v+U_v\xi+\rho : \|\xi\|_\infty\le1,\ \|\rho\|_2\le r_v\}$ \citep{girard2005zonotopes}: the generators $U_v$ span the directions in which the merged orderings differ, and the ball collects rounding, truncation, and merge residuals (balls with interval Jacobians suffice for WDBC). The image of a domain under a whole block (or of each sub-box, when this cube is split) is enclosed by a second-order Taylor model \citep{makino2003taylor} $c'+U'\xi+Q'(\xi)+B(0,r')$ whose linear and quadratic coefficients are propagated through every gradient step (in outward enclosures). Norm bounds enter only through third-order and ball terms (Lemmas~\ref{lem:tm-step} and~\ref{lem:mlp-derivs}), which preserves cancellations that composing per-step bounds loses; on TrpB, per-step composition diverges (Appendix~\ref{app:anchored}). Incoming images to a vertex are merged into its domain with a verified residual radius (condition~\eqref{eq:merge-cover}). Each transition inequality then becomes a degree-four polynomial inequality in $\xi$ minus explicit ball terms (Proposition~\ref{prop:edge-tm}), bounded by branch-and-bound with a centred form and an $\alpha$BB underestimator (bound~\eqref{eq:poly-min}; \citealp{adjiman1998alphabb}), with exact rational bookkeeping and directed MPFR enclosures \citep{fousse2007mpfr}.

Vertices are chosen during the forward pass (Algorithm~\ref{alg:anchored}). The incoming images of each subset at level $t$ are grouped by their last few updates, as few as possible, such that each group fits in a ball of radius $\tau/\max\{1,n-t\}$ and merges with a small residual. A group that fails is split by one more update; if its histories are too short, the construction backtracks and splits the nearest earlier vertices that merge several edges. The vertex map is consistent under extension, and the program that verifies a certificate reconstructs it from the vertex list alone. A certificate needs one verified image and polynomial bound per edge (and sub-box), with $\mathcal O(n^{k+1}2^n)$ edges at fixed depth $k$ against $n!$ orders; we report this size (verified inequalities). How much history a program needs is governed by how far its blocks are from commuting. A merged vertex needs a domain that covers every state its orders reach, and for ball certificates without curvature terms the slack is at most twice the largest sum, along the path of an order, of slope mismatch times domain radius (Proposition~\ref{prop:order-spread}, Appendix~\ref{app:order-spread}). For gradient steps of size $\eta$ both factors are $\mathcal O(\eta^2)$, the scale of the Lie bracket, so the slack is $\mathcal O(\eta^4)$ against order effects of $\mathcal O(\eta^2)$: compact graphs are tight when blocks nearly commute, as on WDBC, and need history when they do not, as on TrpB.

\begin{figure*}[t]
  \centering
  \IfFileExists{figures/selector_commutator_figure.pdf}{%
    \includegraphics[width=0.86\textwidth]{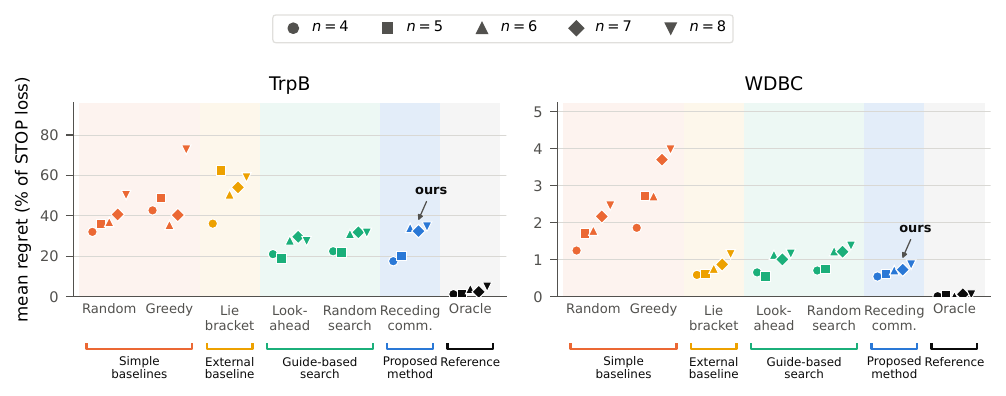}%
  }{%
    \fbox{\parbox[c][0.15\textheight][c]{0.94\linewidth}{\centering
      Order selection on fresh episodes.}}%
  }%
  \caption{Mean regret (\% of the target STOP loss) on test episodes with new checkpoints (marker shape; TrpB 48 per $n$, WDBC 192 per $n$, 96 at $n=8$), every rule with the guide $\hat\ell$ of Section~\ref{subsec:selection}. Random search: the best of as many random orders as the receding commutator's block executions allow; Lie bracket: \citet{sweeney2026geometry} with the guide's gradient; lookahead: best guide order over the permutation tree; the oracle is the receding commutator run with the target loss as its training and validation loss, and is not a selector. Only the networks are shown: on the affine programs, Prefix-BnB returns an optimal order (Figure~\ref{fig:certificate-tightness}).}
  \label{fig:sequential-selection}
\end{figure*}

\subsection{Target-Free Order Selection from Block Commutators}
\label{subsec:selection}%
The certificates bound the regret of any specified training-block ordering but do not determine which ordering should be selected. A selector may not observe the target loss, but it can execute blocks and evaluate the training loss $\ell_{\mathrm{tr}}$ on the blocks' own rows. For a prefix $p$ and remaining blocks $i\ne j$, the \emph{block swap effect} is
\begin{equation}
  W_p(i,j) \;:=\; \ell_{\mathrm{tr}}\bigl(x_{p\cdot(i,j)}\bigr)-\ell_{\mathrm{tr}}\bigl(x_{p\cdot(j,i)}\bigr).
  \label{eq:swap-effect}
\end{equation}
Unlike a local Lie-bracket approximation, $W_p(i,j)$ is the exact training-loss swap effect of the two complete block maps at the current state (their loss-projected commutator) and does not require the target gradient; to leading order, it reduces to the Lie-bracket term of~\eqref{eq:pairwise-order-functional}, which backward-error analysis gives for consecutive steps on different tasks \citep{smith2021origin,dherin2023implicit}. The \emph{receding commutator} selector minimizes the pairwise surrogate $\frac12\sum_{i\prec_\sigma j}W_p(i,j)$ exactly over the orders $\sigma$ of the remaining blocks, a linear ordering problem solved by enumeration or an $O(2^m m^2)$ subset recursion over $m$ remaining blocks. It appends the first block of the minimizer and repeats from the new state (Algorithm~\ref{alg:selector}). When the protocol provides a validation split disjoint from the target, complete training runs may overrule the leader: a runner-up replaces it only if its run ends with lower training and validation losses than the leader's run, and the leader for the guide $\hat\ell=\frac12(\ell_{\mathrm{tr}}+\ell_{\mathrm{val}})$ only if its run ends with lower $\hat\ell$. The selector uses $O(n^3)$ block executions (about 145 at $n=7$, against 13{,}699 for exhaustive lookahead) and never observes the target. To bound the regret, fix a prefix $p$ with $m_p\ge2$ remaining blocks and any matrix $W^\star_p$, for instance the target swap effects at $x_p$. Let $\varepsilon_p$ bound the error of the pairwise model $C_p+\frac12\sum_{i\prec_\sigma j}W^\star_p(i,j)$ of the losses $L(p\cdot\sigma)$ over the orders $\sigma$ of the remaining blocks, for some constant $C_p$, and let $\delta_p\ge\max_{i\ne j}|W^\star_p(i,j)-W_p(i,j)|$ bound the proxy mismatch. With a validation loss, $\hat\delta_p$ bounds this mismatch for the swap effects of $\hat\ell$ and $2\omega$ bounds $|L(\pi)-L(\pi')-\hat\ell(x_n^\pi)+\hat\ell(x_n^{\pi'})|$ over all orders $\pi,\pi'$; otherwise $\hat\delta_p=\delta_p$, $\omega=0$. These errors bound the regret:

\begin{proposition}
\label{prop:selector}
The receding commutator has regret $R\le\sum_p\bigl(2\varepsilon_p+\binom{m_p}2\hat\delta_p+2\omega\bigr)$ over the prefixes it visits with $m_p\ge2$.
\end{proposition}
By Theorem~\ref{thm:nonlinear-hierarchy}, the pairwise model $\ell(z_\alpha)+J$ has $\varepsilon_\varnothing=\mathcal O(\alpha^3)$, one order in $\alpha$ below the order effects that $J$ describes, and by Proposition~\ref{prop:nonlinear-pairwise-obstruction} no choice of $W^\star_p$ makes $\varepsilon_p$ vanish in general once three or more blocks remain. With two blocks left, $\varepsilon_p=0$ for the target swap effects, so the receding commutator needs the pairwise model only locally (proofs in Appendix~\ref{app:selector}).

\section{Experiments}
\label{sec:experiments}

We certify training programs with $n=4$ to $20$ training-update blocks (WDBC up to $20$, Tsuboyama up to $12$, TrpB and lentiMPRA up to $8$; $n\ge7$ in Appendix~\ref{app:scaling}): two affine programs certified by Prefix-BnB, lentiMPRA \citep{Agarwal2025-xm} and L2-SP fine-tuning on Tsuboyama protein stability \citep{tsuboyama2023megascale}, a four-unit $\tanh$ WDBC classifier \citep{street1993nuclear}, and a 32-unit $\tanh$ TrpB regressor \citep{Johnston2024-dv} (Appendix~\ref{app:programs}). For the networks, the 24 (WDBC) or 96 (TrpB) gradient steps are split into $n$ blocks of consecutive steps, whose internal order is fixed. Slack (Figure~\ref{fig:certificate-tightness}) is measured against the optimum found by evaluating all $n!$ orders, which is possible up to $n=10$.

The four programs span a wide range of order sensitivity (Figure~\ref{fig:certificate-tightness}). On lentiMPRA at $n=4,5,6$, the regret averaged over all orders is \LentiMeanRegretMin--\LentiMeanRegretMax, and the worst order reaches \LentiMaxRegret. On Tsuboyama at the same $n$, order matters less: the best order improves on STOP by \TsuboGainMin--\TsuboGainMax, with regret of \TsuboMeanRegretMin--\TsuboMeanRegretMax{} on average, and the worst order reaches \TsuboMaxRegret. Order effects are likewise small on WDBC but much larger on TrpB, where they reach \TrpBMaxRefRegret{} of the STOP loss at $n=6$. On lentiMPRA, Prefix-BnB is exact up to outward rounding at every $n$, at $n=7$ and $8$ after enumerating only \LentiSevenEnumerated{} and \LentiEightEnumerated{} of the orders, and at $n=6$ its bound is within \LentiNoClosureSlackSix{} before any enumeration. On Tsuboyama, it is exact after \TsuboEightEnumerated{} of the orders at $n=8$, \TsuboSevenEnumerated{} at $n=7$ and \TsuboClosedSix{} at $n=6$, and within \TsuboNoClosureSlackMax{} at $n\le6$ before enumeration. On WDBC, the certified lower bound is already within \WDBCSevenSubsetSlack{} of the optimum on the $2^n$ subset graph at $n=7$ (\WDBCSubsetSlackMax{} at $n\le6$), with additional history closing the remaining gap. On TrpB, the more challenging nonlinear case, the full permutation tree certifies all orders to within \TrpBSevenFullSlack{} at $n=7$ and \TrpBEightFullSlack{} at $n=8$. At $n=6$, adaptive depth matches the full tree's \TrpBSixExactSlack{} (the replay margins) with \TrpBSixAdaptiveExactIneq{} instead of \TrpBSixFullHistoryIneq{} verified inequalities, and trades slack for size beyond that: \TrpBSixAdaptiveMidSlack{} with \TrpBSixAdaptiveMidIneq{} at $n=6$ and \TrpBSevenSlack{} at $n=7$. Adaptive depth also requires fewer verified inequalities than fixed depth at comparable slack (Tables~\ref{tab:anchored-cells} and~\ref{tab:anchored-adaptive}). Constant potentials do worse: the same graphs give \WDBCSubsetConstantSlackMin--\WDBCSubsetConstantSlackMax{} on WDBC and \TrpBSixAdaptiveMidConstantSlack{} on TrpB, and Prefix-BnB enumerates every lentiMPRA order (Appendix~\ref{app:potentials}).

We fixed the selector, the baselines and the evaluation before running test episodes not used for development; they use new checkpoints and the target rows of the development episodes, and on WDBC the step size $0.1$ against $0.01$ in the certified programs (Appendix~\ref{app:selector}). The receding commutator has lower mean regret than random ordering, greedy selection, and the adapted Lie-bracket baseline at every tested $n$ (Figure~\ref{fig:sequential-selection}, Table~\ref{tab:selector-search}). Its regret is \RCvsRandomPctMinTrpB--\RCvsRandomPctMaxTrpB\% below random on TrpB and \RCvsRandomPctMinWDBC--\RCvsRandomPctMaxWDBC\% below random on WDBC, and it is below gradient balancing \citep{lu2022grab} adapted to blocks in 9 of 10 cells (Table~\ref{tab:selector-ablation}). It is significantly better than compute-matched random search at every $n$ on WDBC, reducing regret by \RCvsSearchPctMinWDBC--\RCvsSearchPctMaxWDBC\%, and at $n=4$ on TrpB; averaged over $n=4$ to $8$ the two tie on TrpB, with random search ahead by 3 points at $n=6$ and $8$, where pairwise-model error (Proposition~\ref{prop:nonlinear-pairwise-obstruction}) may contribute. On WDBC, the receding commutator also outperforms exhaustive lookahead at $n=4,6,7,8$, using only $\WDBCLookaheadShareEight{}$ of its block executions at $n=8$. The exact whole-block swap effects carry most of this gain, and on $7{,}706$ held-out TrpB variants the selector's orders stay 7 to 10 points below a random order, on par with random search and the Lie bracket (Appendix~\ref{app:selector}). Finally, on the certified TrpB programs at $n\le6$, which have no validation split, the selector's orders, chosen from the training loss and fixed by hash before certification, have certified regret of \TrpBRCCertMin--\TrpBRCCertMax\%, compared with \TrpBRandomRefMin--\TrpBRandomRefMax\% for a random order (Table~\ref{tab:anchored-regret}, Appendix~\ref{app:selector}).

\section{Discussion and Limitations}
\label{sec:discussion}
A separate verifier checks each certificate. A certificate is valid however it was found: slopes, anchors, tolerances and graphs only change how tight its bound is. WDBC remains close to the optimum on the $2^n$ subset graph; TrpB is the harder nonlinear regime, with large order effects and multi-step blocks for which per-step bound composition becomes loose. Its blocks are far from commuting, so merged vertices cost slack (Proposition~\ref{prop:order-spread}), and its tightest certificates keep the full history: \TrpBSevenFullSlack{} at $n=7$ and \TrpBEightFullSlack{} at $n=8$; adaptive refinement uses $31\%$ fewer verified inequalities at $n=7$ for \TrpBSevenSlack{}.
WDBC reaches \WDBCTenSubsetSlack{} at $n=10$ using \WDBCTenSubsetShare{} of the permutation tree and proves the selector's order within \WDBCTenSelectorRegret{} of the best of $10!$ orders. At $n=20$ its subset certificate, with $\WDBCTwentyIneq{}$ verified inequalities for $\WDBCTwentyOrders{}$ orders, proves the selector's order within $\WDBCTwentySelectorRegret{}$ of the best; Tsuboyama is exact at $n=9$ and lentiMPRA at $n=8$ (Appendix~\ref{app:scaling}).
On WDBC, the terminal term carries most of the slack bound of Proposition~\ref{prop:order-spread}; bounding it over the terminal ball rather than its bounding box made the certificates about elevenfold tighter at $n\le10$ (Appendix~\ref{app:order-spread}). The nonlinear certificates treat training as exact arithmetic; modelling floating-point rounding is outside our scope. Since each certificate holds for one program, sampling programs or target rows turns certified regret into statements about classes (Corollaries~\ref{cor:class-level} and~\ref{cor:population}). Random sampling during training is covered only when it is fixed in advance. The selector, by contrast, was tested on new starting models. 

\section{Conclusion}
\label{sec:conclusion}
Our central contribution is to make training-order quality certifiable relative to the globally best permutation, rather than evaluating an ordering only against random or heuristic alternatives. We show that additive certificates are as strong as subset representations under strict margins and can be weaker under ties, and extend this framework to nonlinear training using history-refined Bellman potentials and verified whole-block Taylor models. Prefix-BnB with subset-Bellman node bounds certifies affine programs exactly up to outward rounding for $n\le8$. For nonlinear networks, anchored subset-Bellman certificates bound the optimum to within \WDBCEightSubsetSlack{} on WDBC and \TrpBEightFullSlackOfOptimum{} on TrpB at $n=8$.

Without observing the target loss, the receding commutator achieves lower mean regret than random, greedy, and the adapted Lie-bracket baseline at every tested $n$, while the certificates quantify how far the selected ordering can still lie from the global optimum. Toward larger $n$, polynomial indicator potentials could interpolate between additive and full subset representations.

\subsection*{Acknowledgements}
Frederik Kelbel was supported by the UK Engineering and Physical Sciences Research Council (EPSRC), grant number 2757464.

\subsection*{AI Use Statement}
In this work, we used generative AI tools for writing assistance, code editing, and \LaTeX{} support. 

\bibliographystyle{plainnat}
\bibliography{refs}

\appendix
\raggedbottom

\section{Proofs of the Structural Results}
\subsection{Proof of Proposition~\ref{prop:additive-first-order-gap}}
\label{app:structural-limitation}
The witness has $n=4$ updates $T_i(x)=A_ix+b_i$ on $\mathbb R^2$ with $A_i=\frac12I+\varepsilon H_i$ and $b_i=(0,\omega_i)$, where $(\omega_1,\omega_2,\omega_3,\omega_4)=(-1,-\frac12,\frac12,1)$, started at the origin, with target $x^\star=(2,0)$, terminal loss $\ell(x)=\frac12\|x-x^\star\|_2^2$, and
\[
 H_1=\begin{bmatrix}1&1\\1&0\end{bmatrix},\qquad
 H_2=\begin{bmatrix}0&-1\\-1&1\end{bmatrix},\qquad
 H_3=\begin{bmatrix}-1&0\\0&0\end{bmatrix},\qquad
 H_4=\begin{bmatrix}0&1\\1&-1\end{bmatrix}.
\]
For $0<\varepsilon\le\frac1{128}$, each $A_i$ is symmetric with eigenvalues in $[\frac{15}{32},\frac{17}{32}]$, so $T_i$ is a gradient descent step on a strongly convex quadratic.
\begin{proof}[Proof of Proposition~\ref{prop:additive-first-order-gap}]
We bound $\underline L_{\mathrm{add}}$ from above by an averaging argument that holds for every additive certificate, and $\underline L_{\mathrm{sub}}$ from below by explicit subset potentials. Write $x=(x_1,x_2)$ for the coordinates of a state, $(H_i)_{ab}$ for the entries of $H_i$, $0$ for the initial state, and $t=|S|$ for the number of updates in a set $S\subseteq\{1,2,3,4\}$. As in Section~\ref{subsec:method-additive}, all potentials are affine, satisfy the Bellman inequalities $\underline L_S(x)\le\underline L_{S\cup\{i\}}(T_i(x))$ for $x$ in the shared box $D_t$ and $i\notin S$, and end in a tangent of $\ell$. For $\varepsilon\le\frac18$, every update maps $|x_1|$ to at most $\frac58|x_1|+\varepsilon|x_2|$ and $|x_2|$ to at most $\varepsilon|x_1|+\frac58|x_2|+1$, so by induction $|x_1|/\varepsilon\le0,0,1,\frac94$ and $|x_2|\le0,1,\frac{13}8,\frac{65}{32}$ on $D_0,D_1,D_2,D_3$, respectively; moreover $D_2$ contains $[-\varepsilon,\varepsilon]\times[-\frac32,1]$.

To bound $\underline L_{\mathrm{add}}$ from above, place probability mass $\frac4{13}$, $\frac1{13}$ and $\frac8{13}$ on the two-update prefixes $(4,1)$, $(1,2)$ and $(2,3)$, respectively. They reach the states $(\varepsilon,-\frac12)$, $(\varepsilon,-1-\varepsilon)$ and $(0,\frac14)$ with applied sets $\{1,4\}$, $\{1,2\}$ and $\{2,3\}$. Replace this mass by $\frac4{13}$, $\frac5{13}$ and $\frac4{13}$ at the states $(\varepsilon,-\frac12)$, $(\varepsilon,-\frac{3+\varepsilon}5)$ and $(-\varepsilon,1)$ of $D_2$ with applied sets $\{3,4\}$, $\{1,2\}$ and $\{2,3\}$, and continue from these with update $1$ then $2$, update $3$ then $4$, and update $4$ then $1$, respectively. The replacement preserves the total mass and the total moment (the sum of mass times state), both overall and restricted to the sets containing $j$, for each $j\in\{1,2,3,4\}$; the mass-weighted average of additive potentials depends on nothing else. Write $(m_k,S_k,y_k)$ and $(m'_k,S'_k,y'_k)$, $k=1,2,3$, for the masses, applied sets and states before and after the replacement, and $x^{(k)}$ for the terminal state of the $k$-th continued path. For any additive potentials, the Bellman inequalities along the original prefixes, the replacement, the Bellman inequalities along the continued paths and the affine terminal potential $\underline L_{[4]}\le\ell$ give
\[
 \underline L_\varnothing(0)\le\sum_km_k\underline L_{S_k}(y_k)=\sum_km'_k\underline L_{S'_k}(y'_k)\le\sum_km'_k\underline L_{[4]}(x^{(k)})=\underline L_{[4]}(\bar x)\le\ell(\bar x),
\]
where $\bar x=\sum_km'_kx^{(k)}$ is the mass-weighted mean of the three terminal states:
\[
 \bar x=\left(\frac{57}{52}\varepsilon-\frac3{13}\varepsilon^2-\frac8{13}\varepsilon^3,\
 -\frac{33}{52}\varepsilon+\frac5{13}\varepsilon^2-\frac5{13}\varepsilon^3\right),
 \qquad\text{so}\qquad
 \underline L_{\mathrm{add}}\le\ell(\bar x)\le2-\frac{57}{26}\varepsilon+\frac{11}{8}\varepsilon^2
\]
by expanding $\ell(\bar x)$ for $\varepsilon\le\frac18$. The replaced states need not be reachable by their sets; the argument uses the shared boxes.

To bound $\underline L_{\mathrm{sub}}$ from below, recall $q=\frac12$, let $\nu=\frac{16}{23}$, and define for every set $S$
\[
 w_S=q^{3-t}\sum_{j\notin S}(H_j)_{12}+\nu q^{4-t},
 \qquad
 c_S=\max_{i\notin S}\bigl\{w_{S\cup\{i\}}\omega_i+c_{S\cup\{i\}}\bigr\},
 \qquad c_{\{1,2,3,4\}}=0 .
\]
Writing sets by their concatenated elements in the table only (e.g.\ $12$ for $\{1,2\}$), the recursion gives
\[
\setlength{\arraycolsep}{3.2pt}
\begin{array}{c|cccccccccccccccc}
S&\varnothing&1&2&3&4&12&13&14&23&24&34&123&124&134&234&1234\\ \hline
c_S&\frac{87}{92}&\frac{95}{92}&\frac{57}{46}&\frac{11}{23}&\frac12&\frac{63}{46}&\frac1{46}&\frac4{23}&\frac{15}{23}&0&\frac7{23}&\frac{16}{23}&\frac8{23}&-\frac8{23}&-\frac{16}{23}&0
\end{array}
\]
With $(\gamma_0,\gamma_1,\gamma_2,\gamma_3)=(0,\frac{27}{23},\frac{263}{92},\frac{355}{92})$, the subset potentials
\[
 \underline L_S(x)=2-2\nu^2\varepsilon^2-2q^{4-t}x_1-2\varepsilon\,(w_Sx_2+c_S)-2\varepsilon^2\textstyle\sum_{r=t}^{3}\gamma_r
\]
end in the tangent of $\ell$ at $(0,-2\nu\varepsilon)$. For an update $i\notin S$, the identity $w_S-qw_{S\cup\{i\}}=q^{3-t}(H_i)_{12}$ cancels the terms of order $\varepsilon$ in $x_2$, leaving
\begin{multline*}
 \underline L_{S\cup\{i\}}(T_i(x))-\underline L_S(x)
 =2\varepsilon\bigl[c_S-c_{S\cup\{i\}}-w_{S\cup\{i\}}\omega_i\bigr]\\
 -2\varepsilon q^{3-t}(H_i)_{11}x_1
 -2\varepsilon^2w_{S\cup\{i\}}\bigl[(H_i)_{21}x_1+(H_i)_{22}x_2\bigr]
 +2\varepsilon^2\gamma_t .
\end{multline*}
The first bracket is nonnegative by the definition of $c_S$. On $D_t$, the second and third terms are together at least $-2\varepsilon^2\gamma_t$, which is how $\gamma_t$ is chosen: by the bounds on $D_t$, $|(H_i)_{ab}|\le1$, and $|w_{S\cup\{i\}}|\le(3-t)q^{2-t}+\nu q^{3-t}$. Hence all Bellman inequalities hold, and $\underline L_{\mathrm{sub}}\ge\underline L_\varnothing(0)=2-2\varepsilon c_\varnothing-2\varepsilon^2(\nu^2+\gamma_0+\gamma_1+\gamma_2+\gamma_3)=2-\frac{87}{46}\varepsilon-\frac{8861}{529}\varepsilon^2$.
Subtracting the two bounds, with $\frac{57}{26}-\frac{87}{46}=\frac{90}{299}$, $\frac{8861}{529}+\frac{11}8<19$ and $\frac{19}{128}<\frac{45}{299}$,
\[
 \underline L_{\mathrm{sub}}-\underline L_{\mathrm{add}}
 \ge\frac{90}{299}\varepsilon-19\varepsilon^2
 \ge\frac{45}{299}\varepsilon
 \qquad(0<\varepsilon\le1/128).\qedhere
\]
\end{proof}
\subsection{Proof of Theorem~\ref{thm:all-pair-allowance}}
\label{app:structural-allpair}
Proposition~\ref{prop:additive-first-order-gap} shows that additive certificates can lose a gap of order $\varepsilon$ against subset certificates. The theorem of this section bounds that gap from above in setup~\eqref{eq:perturbed-affine-setup} and shows where it comes from: the pairwise couplings between updates.

The idea is to compare both certificates with an assignment problem. If the endpoint of an order were a sum of contributions, one for each update and the stage at which it is applied, then choosing an order would mean assigning updates to stages, and for such problems additive potentials are as good as subset potentials. The bound therefore has two ingredients: how far the endpoints are from such a sum, and how good a chosen solution of the relaxed assignment problem is.

We first build the sum. An update $i$ applied at stage $t\in\{0,\ldots,n-1\}$, that is, after $t$ other updates, is followed by $n_t=n-t-1$ updates. At $\varepsilon=0$ its bias reaches the endpoint as $q^{n_t}b_i$. At first order in $\varepsilon$, every later update $j$ also acts on it through $H_jb_i$, a term that depends on the pair $(i,j)$ and hence on the order. We split this term, as far as possible, into a part that depends only on the later update and a part that depends only on the earlier one. For decoupling vectors $u_1,\ldots,u_n,\widetilde u_1,\ldots,\widetilde u_n\in\mathbb{R}^d$, the \emph{coupling defect}
\[
 \kappa=\max_{j\ne i}\|H_jb_i-u_j-\widetilde u_i\|_\infty
\]
is what the split misses. The contribution of update $i$ at stage $t$ is then the \emph{stage vector}
\[
 c_{it}=q^{n_t}b_i+\varepsilon\bigl(s_tu_i+n_tq^{n_t-1}\widetilde u_i\bigr),\qquad
 s_t=\sum_{r<t}q^{n-2-r},
\]
where $s_t$ adds the weights of the $t$ earlier updates on which update $i$ acts, and the term with $\widetilde u_i$ accounts for the $n_t$ later updates that act on it. With $h=\max_i\|H_i\|_{\infty\to\infty}$ and $\rho_t=\max_{x\in D_t}\|x\|_\infty$, the proof shows that the endpoint of every order $\pi$ lies within
\[
 E=\sum_{t=0}^{n-1}E_t,\qquad
 E_t=n_tq^{n_t-1}\bigl(|\varepsilon|\kappa+\varepsilon^2h^2\rho_t\bigr),
\]
of the sum $\sum_tc_{\pi(t+1),t}$ of its stage vectors, in the maximum norm. The first term of $E_t$ is the coupling that could not be split, the second collects the terms of second order in $\varepsilon$, and $E_t=0$ at the last stage, where $n_t=0$.

Next comes the relaxed assignment. Let $\mathcal{B}_n$ be the set of doubly stochastic matrices $P=(P_{it})$, which spread every update over the stages, and let $z=\sum_{i,t}P_{it}c_{it}$ be the corresponding mixture of stage vectors. The loss enters through an affine lower bound and a curvature bound at $z$: call $(g,\Lambda_\ell)$ \emph{admissible} if $\ell(z)+g^\top(x-z)\le\ell(x)$ on $D_n$ and $\ell(z+y)\le\ell(z)+g^\top y+\frac{\Lambda_\ell}{2}\|y\|_\infty^2$ for $\|y\|_\infty\le E$. For the loss of the setup, $g=\nabla\ell(z)=z-x^\star$ and $\Lambda_\ell=d$ are admissible, and for a convex quadratic loss, $g=\nabla\ell(z)$ and $\Lambda_\ell=\sum_{k,l}|Q_{kl}|$ (the same proof applies with this pair). Finally, the \emph{assignment defect}
\[
 \delta=g^\top z-\min_{\pi\in\mathfrak{S}_n}\sum_{t=0}^{n-1}g^\top c_{\pi(t+1),t}\;\ge\;0
\]
measures how much worse $z$ is than the best order for the linear objective $g$; it is nonnegative because $P$ is a convex combination of permutation matrices.
\begin{theorem}
\label{thm:all-pair-allowance}
In setup~\eqref{eq:perturbed-affine-setup}, for every $P\in\mathcal B_n$, $u$, $\widetilde u$ and admissible $(g,\Lambda_\ell)$,
\[
  0 \;\le\; \underline L_{\mathrm{sub}} - \underline L_{\mathrm{add}} \;\le\; \delta + 2\|g\|_1E + \frac{\Lambda_\ell}{2}E^2.
\]
\end{theorem}
The three terms are the assignment defect, the distance of the endpoints from their stage vectors, and the curvature of the loss over that distance. The defect $\delta$ vanishes when $P$ minimizes $\ell\bigl(\sum_{i,t}P_{it}c_{it}\bigr)$ over $\mathcal{B}_n$ and $g$ is the loss gradient at the resulting $z$, by first-order optimality of this convex problem. With $\beta=\max_i\|b_i\|_\infty$ and $q+|\varepsilon|h<1$, induction over the boxes gives $\rho_t\le\beta/(1-q-|\varepsilon|h)$, and $\sum_{k\ge1}kq^{k-1}=(1-q)^{-2}$, so
\[
 E\le\frac{|\varepsilon|\kappa}{(1-q)^2}
 +\frac{\beta\varepsilon^2h^2}{(1-q)^2(1-q-|\varepsilon|h)}.
\]
The bound is then $\mathcal O(|\varepsilon|\kappa+\varepsilon^2)$, so the gap is $\mathcal O(\varepsilon)$ in general and $\mathcal O(\varepsilon^2)$ when the updates decouple ($\kappa=0$).

\begin{proof}[Proof of Theorem~\ref{thm:all-pair-allowance}]
We build additive potentials from the stage vectors and assignment prices to bound $\underline L_{\mathrm{add}}$ from below, and average endpoints with the weights of $P$ to bound $\underline L_{\mathrm{sub}}$ from above. The lower inequality holds because additive potentials are subset potentials. For the lower bound on $\underline L_{\mathrm{add}}$, let $\psi_{[n]}(x)=g^\top x$ and, for $t=|S|<n$,
\[
 \psi_S(x)=q^{n-t}g^\top x+
 \varepsilon q^{n_t}\sum_{j\notin S}g^\top H_jx
 -\varepsilon s_t\sum_{j\notin S}g^\top u_j .
\]
Expanding $T_i(x)=(qI+\varepsilon H_i)x+b_i$ and using $s_{t+1}-s_t=q^{n_t-1}$ gives, for $i\notin S$,
\[
 \psi_{S\cup\{i\}}(T_i(x))-\psi_S(x)=g^\top c_{it}+\xi_{S,i}(x),
 \qquad
 \xi_{S,i}(x)=\varepsilon q^{n_t-1}
   \sum_{j\notin S\cup\{i\}}g^\top\bigl(H_jb_i-u_j-\widetilde u_i+\varepsilon H_jH_ix\bigr),
\]
so $|\xi_{S,i}(x)|\le\|g\|_1E_t$ on $D_t$. By assignment duality there are prices $\lambda_i,\mu_t$ with $\lambda_i+\mu_t\le g^\top c_{it}$ and $\sum_i\lambda_i+\sum_t\mu_t=g^\top z-\delta$. The potentials
\[
 \underline L_S(x)=\psi_S(x)+\ell(z)-g^\top z+\sum_{i\notin S}\lambda_i
 +\sum_{r=t}^{n-1}\bigl(\mu_r-\|g\|_1E_r\bigr),\qquad t=|S|,
\]
have the additive form of Section~\ref{subsec:method-additive}, since sums over $j\notin S$ are totals minus sums over $S$. They satisfy
\[
 \underline L_{S\cup\{i\}}(T_i(x))-\underline L_S(x)
 =g^\top c_{it}-\lambda_i-\mu_t+\xi_{S,i}(x)+\|g\|_1E_t\ge0
 \qquad\text{on }D_t,
\]
and end in $\underline L_{[n]}(x)=\ell(z)+g^\top(x-z)\le\ell(x)$ on $D_n$. Since $\psi_\varnothing(x_0)=0$,
\[
 \underline L_{\mathrm{add}}\ge\underline L_\varnothing(x_0)=\ell(z)-\delta-\|g\|_1E.
\]

For the upper bound on $\underline L_{\mathrm{sub}}$, the transition identity holds for every direction $g$. Telescoping it along an order $\pi$ with the coordinate directions gives
$\|x_n^\pi-\sum_tc_{\pi(t+1),t}\|_\infty\le E$.
Write $P$ as a convex combination of permutation matrices and let $\bar x$ be the mean of the endpoints $x_n^\pi$ with the same weights, so that $\|\bar x-z\|_\infty\le E$. Since $\bar x\in\operatorname{conv}\{x_n^\pi\}$,
\[
 \underline L_{\mathrm{sub}}\le L^\star_{\mathrm{conv}}\le\ell(\bar x)
 \le\ell(z)+\|g\|_1E+\tfrac12\Lambda_\ell E^2 .
\]
Subtracting the two bounds proves the theorem.
\end{proof}
\subsection{Proof of Theorem~\ref{thm:strict-margin-exactness}}
\label{app:structural-margin}
\begin{proof}[Proof of Theorem~\ref{thm:strict-margin-exactness}]
We give additive potentials whose value at the root is $L(\pi^\star)$: at $\varepsilon=0$ every transition inequality off the order $\pi^\star$ holds with a positive slack, and we bound how much these slacks can shrink for small $|\varepsilon|$. Relabel the updates so that $\pi^\star$ is the identity, write $s_i=g_0^\top b_i$ for the scores, so $s_1>\cdots>s_n$, and let $w_t=q^{n-t}$. The states $x_t^{\pi^\star}$ along $\pi^\star$ are taken at the perturbation $\varepsilon$, and $x_n^{\pi^\star}(0)$ is the endpoint at $\varepsilon=0$.

At $\varepsilon=0$ the endpoints are $x_n^\pi(0)=q^nx_0+\sum_{t=1}^nw_tb_{\pi(t)}$ with strictly increasing weights $w_t$, so by the rearrangement inequality the identity is the unique order minimizing $g_0^\top x_n^\pi(0)$. The projection minimizes $g_0^\top x$ over $K_0$, since $g_0^\top(x-\operatorname{proj}_{K_0}(x^\star))\ge0$ on $K_0$. Hence $\operatorname{proj}_{K_0}(x^\star)=x_n^{\pi^\star}(0)$ and $g_0=x_n^{\pi^\star}(0)-x^\star$.

Choose prices $\lambda_n=0$ and, backwards, $\lambda_t-\lambda_{t+1}=\frac{w_t+w_{t+1}}2(s_t-s_{t+1})$, and define the slacks
\[
 m_{t,i}=w_t(s_i-s_t)-\lambda_i+\lambda_t,\qquad 1\le t,i\le n.
\]
Then $m_{t,t}=0$ and $m_{t,j+1}-m_{t,j}=\bigl(\frac{w_j+w_{j+1}}2-w_t\bigr)(s_j-s_{j+1})$, which is negative for $j<t$ and positive for $j\ge t$, so $m_{t,i}>0$ for all $i\ne t$.

Set $a_n=\nabla\ell(x_n^{\pi^\star})=x_n^{\pi^\star}-x^\star$ and $a_{t-1}=A_t^\top a_t$, and consider the additive potentials
\[
 \underline L_S(x)=\ell(x_n^{\pi^\star})+a_t^\top(x-x_t^{\pi^\star})+\sum_{r\le t}\lambda_r-\sum_{i\in S}\lambda_i,\qquad t=|S|.
\]
Then $\underline L_\varnothing(x_0)=\ell(x_n^{\pi^\star})=L(\pi^\star)$, and $\underline L_{[n]}$ is the tangent of $\ell$ at $x_n^{\pi^\star}$. For $|S|=t-1$ and $i\notin S$, using $a_{t-1}=A_t^\top a_t$ and $x_t^{\pi^\star}=A_tx_{t-1}^{\pi^\star}+b_t$,
\[
 \underline L_S(x)-\underline L_{S\cup\{i\}}(T_i(x))
 =a_t^\top\bigl[(A_t-A_i)x+b_t-b_i\bigr]+\lambda_i-\lambda_t .
\]
This residual is zero for $i=t$, and it equals $-m_{t,i}$ at $\varepsilon=0$, where $a_t=w_tg_0$. It remains to bound its change with $\varepsilon$ on $D_{t-1}$.

If all $H_i$ vanish, the residual does not depend on $\varepsilon$ and every $\bar\varepsilon$ works. Otherwise let $h=\max_i\|H_i\|_{\infty\to\infty}>0$, $\beta=\max_i\|b_i\|_\infty$, $G=\|g_0\|_1$, $\varepsilon_c=(1-q)/(2h)$, $\bar q=(1+q)/2$, and
\[
 \Delta=\beta h\sum_{j=1}^{n-1}j\bar q^{j-1}+hn\bar q^{n-1}\|x_0\|_\infty,\qquad
 \bar G=G+d\varepsilon_c\Delta,\qquad
 \bar\rho_t=\bar q^t\|x_0\|_\infty+\beta\sum_{j=0}^{t-1}\bar q^j .
\]
For $|\varepsilon|\le\varepsilon_c$, $\|A_i\|_{\infty\to\infty}\le\bar q$, and a product of $j$ of the matrices $A_i$ deviates from $q^jI$ by at most $|\varepsilon|hj\bar q^{j-1}$. Hence $\|x_n^{\pi^\star}-x_n^{\pi^\star}(0)\|_\infty\le|\varepsilon|\Delta$,
\[
 \|a_t-w_tg_0\|_1\le|\varepsilon|\bigl(Gh(n-t)\bar q^{n-t-1}+d\Delta\bar q^{n-t}\bigr),\qquad
 \|a_t\|_1\le\bar G\bar q^{n-t},
\]
and $\|x\|_\infty\le\bar\rho_t$ on $D_t$ by induction from $D_0=\{x_0\}$. On $D_{t-1}$, the residual therefore exceeds $-m_{t,i}$ by at most $|\varepsilon|M_{t,i}$, where
\[
 M_{t,i}=\bigl(Gh(n-t)\bar q^{n-t-1}+d\Delta\bar q^{n-t}\bigr)\|b_t-b_i\|_\infty
 +\bar G\bar q^{n-t}\bar\rho_{t-1}\|H_t-H_i\|_{\infty\to\infty}.
\]
Let
\[
 \bar\varepsilon=\min\Bigl\{\varepsilon_c,\ 
 \min_{i\ne t,\ M_{t,i}>0}\frac{m_{t,i}}{2M_{t,i}}\Bigr\}>0,
\]
ignoring an empty inner minimum. For $|\varepsilon|\le\bar\varepsilon$, every residual with $i\ne t$ is at most $-m_{t,i}/2<0$, so all Bellman inequalities hold on the shared boxes and $\underline L_{\mathrm{add}}\ge\underline L_\varnothing(x_0)=L(\pi^\star)$. With $\underline L_{\mathrm{add}}\le \underline L_{\mathrm{sub}}\le L^\star_{\mathrm{conv}}\le L^\star\le L(\pi^\star)$, this proves the claim, with equality throughout the chain.

Finally, $\pi^\star$ is found without computing the projection. If an order $\pi$ with unperturbed endpoint $z=x_n^\pi(0)$ sorts the updates by decreasing $(z-x^\star)^\top b_i$, with distinct values, then by the rearrangement inequality $z$ minimizes $(z-x^\star)^\top x$ over $K_0$, so $z=\operatorname{proj}_{K_0}(x^\star)$, $g_0=z-x^\star$ and $\pi=\pi^\star$; conversely, $\pi^\star$ has this property, since $g_0=x_n^{\pi^\star}(0)-x^\star$. The check costs $O(nd+n\log n)$ operations.
\end{proof}

\section{Proofs for the Nonlinear Extension}
\label{app:nonlinear-theory}

This appendix proves Theorem~\ref{thm:nonlinear-hierarchy} with explicit remainders, order recovery under a uniform envelope, and Proposition~\ref{prop:nonlinear-pairwise-obstruction}.

\subsection{Smoothness premises and domain test}
\label{app:nonlinear-domains}
Fix a norm $\|\cdot\|$ on $\mathbb R^d$, its dual norm $\|\cdot\|_*$, and the induced norms of linear and multilinear maps, and, for a radius $r_{\mathrm{dom}}>0$, let $\mathcal X_{\mathrm{loc}}=\{x:\|x-x_0\|\leq r_{\mathrm{dom}}\}$. For the pairwise model, the displacement fields $\bar v_i^\alpha$ and the terminal loss $\ell$ have Lipschitz first derivatives on $\mathcal X_{\mathrm{loc}}$ ($C^{1,1}$), with
\begin{equation}
  \|\bar v_i^\alpha(x)\|\le M_0,\quad \|\mathrm D\bar v_i^\alpha(x)\|\le M_1,\quad
  \operatorname{Lip}(\mathrm D\bar v_i^\alpha)\le M_2,\quad
  \operatorname{Lip}(\nabla\ell)\le F_2.
  \label{eq:nl-c11-bounds}
\end{equation}
For the cubic model, their second derivatives are also Lipschitz ($C^{2,1}$), with
\begin{equation}
  \operatorname{Lip}(\mathrm D^2\bar v_i^\alpha)\le M_3,\qquad
  \operatorname{Lip}(\mathrm D^2\ell)\le F_3,
  \label{eq:nl-derivative-bounds}
\end{equation}
so that $\|\mathrm D^2\bar v_i^\alpha\|\le M_2$ and $\|\mathrm D^2\ell\|\le F_2$ on $\mathcal X_{\mathrm{loc}}$. The constants are finite and do not depend on $\alpha$; no convexity is assumed. For single gradient steps $T_i(x)=x-\alpha\nabla f_i(x)$, the two cases ask for a Lipschitz Hessian and a Lipschitz third derivative of $f_i$. We also assume the domain test
\begin{equation}
 n\alpha M_0\leq r_{\mathrm{dom}}.
 \label{eq:nl-domain-test}
\end{equation}
Each update moves the state by at most $\alpha M_0$, so by induction every prefix state after $t$ updates lies within $t\alpha M_0$ of $x_0$, for every order, and so does $z_\alpha$ with $t=n$. All states, $z_\alpha$ and the segments between them therefore lie in the convex set $\mathcal X_{\mathrm{loc}}$.

\subsection{Proof of Theorem~\ref{thm:nonlinear-hierarchy}}
\label{app:nonlinear-remainder}
\label{app:nonlinear-hierarchy}
At the checkpoint let
$v_{i,0}^\alpha=\bar v_i^\alpha(x_0)$,
$H_i^\alpha=\mathrm D\bar v_i^\alpha(x_0)$,
$K_i^\alpha=\mathrm D^2\bar v_i^\alpha(x_0)$,
$g_\ell=\nabla\ell(x_0)$ and
$G_\ell=\nabla^2\ell(x_0)$. For a prefix $p$ with applied set $S$, write
$v_{S,0}^\alpha=\sum_{i\in S}v_{i,0}^\alpha$, so that $z_\alpha=x_0-\alpha v_{[n],0}^\alpha$, and define vectors $P_p$ and $Z_p$ by $P_\varnothing=Z_\varnothing=0$ and
\begin{equation}
 P_{p\cdot i}=P_p+H_i^\alpha v_{S,0}^\alpha,\qquad
 Z_{p\cdot i}=Z_p-H_i^\alpha P_p
   -\tfrac12K_i^\alpha[v_{S,0}^\alpha,v_{S,0}^\alpha].
 \label{eq:nonlinear-jets}
\end{equation}
We identify an order $\pi$ with the complete prefix $(\pi(1),\ldots,\pi(n))$, written as the word $\pi(1)\cdots\pi(n)$. The order coefficients are
\begin{equation}
 C_2(\pi)=g_\ell^\top P_\pi,\qquad
 C_3(\pi)=g_\ell^\top Z_\pi-(G_\ell v_{[n],0}^\alpha)^\top P_\pi,
 \label{eq:nonlinear-signatures}
\end{equation}
and we set $J_3(\pi)=J(\pi)+\alpha^3C_3(\pi)$, where $J(\pi)=\alpha^2C_2(\pi)$ by~\eqref{eq:nl-pair-coefficient} below. Expanding the recurrences, with $K_i^\alpha$ symmetric, gives
\begin{align}
 P_\pi
 &=\sum_{i\prec_\pi j}H_j^\alpha v_{i,0}^\alpha,\label{eq:nl-pair-coefficient}\\
 Z_\pi
 &=-\tfrac12\sum_{i\prec_\pi j}K_j^\alpha[v_{i,0}^\alpha,v_{i,0}^\alpha]
   -\sum_{i\prec_\pi j\prec_\pi k}
     \bigl(H_k^\alpha H_j^\alpha v_{i,0}^\alpha
                 +K_k^\alpha[v_{i,0}^\alpha,v_{j,0}^\alpha]\bigr),
 \label{eq:nl-triple-coefficient}
\end{align}
so $C_3$ consists of diagonal second-order terms, ordered-triple terms, and the terminal-curvature pair term $-(G_\ell v_{[n],0}^\alpha)^\top P_\pi$.

\begin{proof}[Proof of Theorem~\ref{thm:nonlinear-hierarchy}]
We expand each prefix state in powers of $\alpha$, bound the remainders by induction over the length of the prefix with the scalar recurrences below, and then expand $\ell$ at $z_\alpha$. Let $u_p=x_p-x_0+\alpha v_{S,0}^\alpha$ be the deviation of a prefix state from its first-order prediction, so that $x_n^\pi=z_\alpha+u_\pi$. Starting from $\bar P_0=\bar Z_0=E_{2,0}=E_{3,0}=0$, define the scalar sequences
\begin{align}
 \bar P_{t+1}&=\bar P_t+tM_0M_1,
 \qquad \bar Z_{t+1}=\bar Z_t+M_1\bar P_t+\tfrac12M_2(tM_0)^2,
 \label{eq:nl-coefficient-bounds}\\
 E_{2,t+1}&=(1+\alpha M_1)E_{2,t}
       +\alpha^3M_1\bar P_t+\tfrac12\alpha M_2(t\alpha M_0)^2,
 \label{eq:nl-second-remainder}\\
 E_{3,t+1}&=(1+\alpha M_1)E_{3,t}
       +\alpha^4M_1\bar Z_t
       +\alpha^2M_2\,tM_0\,\varrho_t
       +\tfrac12\alpha M_2\varrho_t^2
       +\tfrac16\alpha M_3(t\alpha M_0)^3,
 \label{eq:nl-third-remainder}
\end{align}
where $\varrho_t=\alpha^2\bar P_t+\alpha^3\bar Z_t+E_{3,t}$. We show by induction that every prefix $p$ of length $t$ satisfies $\|P_p\|\le\bar P_t$, $\|Z_p\|\le\bar Z_t$,
\begin{equation}
 \|u_p-\alpha^2P_p\|\leq E_{2,t}
 \qquad\text{and}\qquad
 \|u_p-\alpha^2P_p-\alpha^3Z_p\|\leq E_{3,t},
 \label{eq:nl-second-state}
\end{equation}
the last one under the $C^{2,1}$ premises. The bounds on $P_p$ and $Z_p$ follow from~\eqref{eq:nonlinear-jets} and $\|v_{S,0}^\alpha\|\le tM_0$. Appending $i$ gives $u_{p\cdot i}=u_p-\alpha\bigl(\bar v_i^\alpha(x_p)-v_{i,0}^\alpha\bigr)$, where $x_p-x_0=u_p-\alpha v_{S,0}^\alpha$ has norm at most $t\alpha M_0$. Expanding $\bar v_i^\alpha$ at $x_0$ to first order, with a remainder $e_2$ of norm at most $\frac12M_2(t\alpha M_0)^2$,
\[
 u_{p\cdot i}-\alpha^2P_{p\cdot i}
 =(I-\alpha H_i^\alpha)(u_p-\alpha^2P_p)-\alpha^3H_i^\alpha P_p-\alpha e_2,
\]
which gives~\eqref{eq:nl-second-remainder}. Expanding to second order, with a remainder $e_3$ of norm at most $\frac16M_3(t\alpha M_0)^3$,
\begin{multline*}
 u_{p\cdot i}-\alpha^2P_{p\cdot i}-\alpha^3Z_{p\cdot i}
 =(I-\alpha H_i^\alpha)(u_p-\alpha^2P_p-\alpha^3Z_p)-\alpha^4H_i^\alpha Z_p\\
 +\alpha^2K_i^\alpha[v_{S,0}^\alpha,u_p]-\tfrac12\alpha K_i^\alpha[u_p,u_p]-\alpha e_3,
\end{multline*}
which gives~\eqref{eq:nl-third-remainder}, since $\|u_p\|\le\varrho_t$ by the induction hypothesis.

For the loss, $L(\pi)=\ell(z_\alpha+u_\pi)$. In the pairwise case, $\|u_\pi\|\le\alpha^2\bar P_n+E_{2,n}$, the gradient satisfies $\|\nabla\ell(z_\alpha)-g_\ell\|_*\le F_2\,n\alpha M_0$, and the first-order expansion of $\ell$ at $z_\alpha$ has remainder at most $\frac12F_2\|u_\pi\|^2$. With $g_\ell^\top u_\pi=J(\pi)+g_\ell^\top(u_\pi-\alpha^2P_\pi)$, this gives $|L(\pi)-\ell(z_\alpha)-J(\pi)|\le\varepsilon_3$, where
\begin{equation}
 \varepsilon_3=\|g_\ell\|_*E_{2,n}
      +F_2\,n\alpha M_0\,(\alpha^2\bar P_n+E_{2,n})+\tfrac12 F_2(\alpha^2\bar P_n+E_{2,n})^2.
 \label{eq:nl-E3}
\end{equation}
In the cubic case, $\|u_\pi\|\le\varrho_n$, and $\nabla\ell(z_\alpha)$ differs from $g_\alpha:=g_\ell-\alpha G_\ell v_{[n],0}^\alpha$ by at most $\frac12F_3(n\alpha M_0)^2$ in the dual norm. Since
\[
 g_\alpha^\top u_\pi
 =J_3(\pi)-\alpha^4(G_\ell v_{[n],0}^\alpha)^\top Z_\pi+g_\alpha^\top(u_\pi-\alpha^2P_\pi-\alpha^3Z_\pi),
\]
we obtain $|L(\pi)-\ell(z_\alpha)-J_3(\pi)|\le\varepsilon_4$, where
\begin{equation}
 \varepsilon_4=\|g_\alpha\|_*E_{3,n}
      +\alpha^4\|G_\ell v_{[n],0}^\alpha\|_*\bar Z_n
      +\tfrac12 F_3(n\alpha M_0)^2\varrho_n
      +\tfrac12 F_2\varrho_n^2.
 \label{eq:nl-E4}
\end{equation}
For fixed $n$ and fixed constants, $\bar P_t$ and $\bar Z_t$ do not depend on $\alpha$, and the recurrences give $E_{2,t}=\mathcal O(\alpha^3)$, $E_{3,t}=\mathcal O(\alpha^4)$ and $\varrho_t=\mathcal O(\alpha^2)$. Hence $\varepsilon_3=\mathcal O(\alpha^3)$ and $\varepsilon_4=\mathcal O(\alpha^4)$ whenever~\eqref{eq:nl-domain-test} holds.
\end{proof}

\subsection{Regret approximation under a uniform envelope}
\label{app:nonlinear-differences}
Minimizing the two inequalities in~\eqref{eq:nonlinear-envelope} over $\pi$ gives $|L^\star-\ell(z_\alpha)-J^\star|\le\varepsilon_{\mathrm{nl}}$. Combining this with the envelope at $\widehat\pi$ by the triangle inequality yields $|R(\widehat\pi)-[J(\widehat\pi)-J^\star]|\le2\varepsilon_{\mathrm{nl}}$ for every order $\widehat\pi$. If $J(\pi)-J(\widehat\pi)>2\varepsilon_{\mathrm{nl}}$ for every $\pi\ne\widehat\pi$, then
\[
 L(\pi)-L(\widehat\pi)
 \geq J(\pi)-J(\widehat\pi)-2\varepsilon_{\mathrm{nl}}>0,
\]
so $\widehat\pi$ is the unique optimal order. The same holds for $J_3$ under its envelope. The constant $2$ is sharp: for two orders with $J=(0,3\varepsilon_{\mathrm{nl}})$ and errors $(\varepsilon_{\mathrm{nl}},-\varepsilon_{\mathrm{nl}})$, the second has regret $\varepsilon_{\mathrm{nl}}$ but surrogate regret $3\varepsilon_{\mathrm{nl}}$.

All coefficients are evaluated at the same step size $\alpha$ and may depend on it through the displacement fields $\bar v_i^\alpha$. At each $\alpha$, let $\widehat\pi$ uniquely minimize $C_2$, and define $\Delta_2(\alpha):=\min_{\pi\ne\widehat\pi}[C_2(\pi)-C_2(\widehat\pi)]$. Since $J=\alpha^2C_2$, the envelope with $\varepsilon_{\mathrm{nl}}=\varepsilon_3$ gives $L(\pi)-L(\widehat\pi)\ge\alpha^2\Delta_2(\alpha)-2\varepsilon_3$, so $\widehat\pi$ uniquely minimizes the terminal loss whenever $\alpha^2\Delta_2(\alpha)>2\varepsilon_3$. In particular, if $\varepsilon_3\le K_3\alpha^3$, it suffices that $\Delta_2(\alpha)>2K_3\alpha$. A uniformly positive coefficient gap implies recovery for small enough $\alpha$; uniqueness alone does not when the displacement fields depend on $\alpha$. For example, with $n=2$, $d=1$, $x_0=0$, $\ell(x)=\frac12(x+1)^2$, $T_1^\alpha(x)=x-\alpha$ and the two-step macro-block $T_2^\alpha(x)=x-\alpha[1+(x+\alpha/4)^2]$ (gradient steps on the fixed objectives $-x/4$ and $5x/4+x^3/3$), $C_2(12)=\alpha/2>0=C_2(21)$ for every $\alpha>0$, yet $L(12)-L(21)=-\frac{\alpha^3}{2}(1-2\alpha-\frac{5}{16}\alpha^3)<0$ for $0<\alpha\le1/8$.

The cubic terms can also resolve ties in $C_2$. At each $\alpha$, suppose $\widehat\pi$ uniquely minimizes $C_3$ among the minimizers of $C_2$. Let $\Delta_2(\alpha)>0$ be the smallest positive difference $C_2(\pi)-C_2(\widehat\pi)$, let $\Delta_3(\alpha)>0$ be the smallest difference $C_3(\pi)-C_3(\widehat\pi)$ over the other minimizers of $C_2$, dropping a condition whose comparison set is empty, and let $\bar C_3(\alpha)=\max_\pi|C_3(\pi)-C_3(\widehat\pi)|$. If $\varepsilon_4\leq K\alpha^4$, then
\[
 \alpha\bar C_3(\alpha)+2K\alpha^2<\Delta_2(\alpha)
 \qquad\text{and}\qquad 2K\alpha<\Delta_3(\alpha)
\]
imply $J_3(\pi)-J_3(\widehat\pi)>2\varepsilon_4$ for every $\pi\ne\widehat\pi$, so $\widehat\pi$ is the unique optimal order at that $\alpha$. Eventual recovery follows when both conditions hold for all small enough $\alpha$, for instance when the relevant gaps are bounded away from zero and $\bar C_3(\alpha)$ is bounded.

\subsection{Proof of Proposition~\ref{prop:nonlinear-pairwise-obstruction}}
\label{app:nonlinear-pairwise}
\begin{proof}[Proof of Proposition~\ref{prop:nonlinear-pairwise-obstruction}]
We prove the sharper statement
$\min_\Psi\max_\pi|L(\pi)-\Psi(\pi)|\in[127\alpha^3-\varepsilon_4,\,127\alpha^3+\varepsilon_4]$,
where $\varepsilon_4\ge\max_\pi|L(\pi)-\ell(z_\alpha)-J_3(\pi)|$ is the $\mathcal O(\alpha^4)$ bound of
Theorem~\ref{thm:nonlinear-hierarchy}.
The network is $h_\theta(s)=a\tanh(us+b)+c$ with state $x=\theta=(u,b,a,c)$ and $x_0=(0,0,1,0)$. The three training blocks hold one example each, with inputs $1,2,3$ and labels $(y_1,y_2,y_3)=(1,-1,2)$, so $f_i(\theta)=\frac12(h_\theta(i)-y_i)^2$; the updates are gradient steps of size $\alpha$, and the terminal loss is $\ell(\theta)=\frac12(h_\theta(1)+1)^2$.
At the checkpoint, differentiation gives
\[
 v_{[3],0}^\alpha=(-5,-2,0,-2)^\top,\quad
 g_\ell=(1,1,0,1)^\top,\quad
 G_\ell v_{[3],0}^\alpha=(-9,-9,-7,-9)^\top,
\]
and the recurrences~\eqref{eq:nonlinear-jets} give the integer coefficients
\begin{center}
\begin{tabular}{c|rrrrrr}
 $\pi$ & $123$ & $132$ & $213$ & $231$ & $312$ & $321$ \\\hline
 $C_2(\pi)$ & $-1$ & $-105$ & $27$ & $22$ & $-110$ & $-82$ \\
 $C_3(\pi)$ & $19$ & $-133$ & $-34$ & $-455$ & $-178$ & $-99$
\end{tabular}
\end{center}
Every pairwise order model $\Psi$ satisfies
\[
 \Psi(123)-\Psi(132)-\Psi(231)+\Psi(321)=0,
\]
because this contrast cancels the constant and each of the three precedence indicators $\mathbf 1\{1\prec_\pi 2\}$, $\mathbf 1\{1\prec_\pi 3\}$ and $\mathbf 1\{2\prec_\pi 3\}$. It cancels $C_2$ as well, whereas its value on $C_3$ is $508$. Since $|L(\pi)-\ell(z_\alpha)-J_3(\pi)|\leq \varepsilon_4$, the triangle inequality gives
\[
 4\max_\pi|L(\pi)-\Psi(\pi)|
 \geq508\alpha^3-4\varepsilon_4,
\]
even when the coefficients of $\Psi$ depend on $\alpha$. Conversely,
$\Psi^\star(\pi)=-226-79\,\mathbf 1\{1\prec_\pi 2\}+299\,\mathbf 1\{1\prec_\pi 3\}-102\,\mathbf 1\{2\prec_\pi 3\}$
satisfies $C_3(\pi)-\Psi^\star(\pi)=127,-127,-5,-127,127,127$ on the six orders of the table. Since $J$ is a pairwise order model, so is $\Psi=\ell(z_\alpha)+J+\alpha^3\Psi^\star$, and
$\max_\pi|L(\pi)-\Psi(\pi)|\le127\alpha^3+\varepsilon_4$. As $\varepsilon_4=\mathcal O(\alpha^4)$, the best pairwise error is $\Theta(\alpha^3)$.
\end{proof}

The lower bound is positive on an explicit range of step sizes. On the ball $\|\theta-x_0\|_\infty\leq1/4$, the premises of Appendix~\ref{app:nonlinear-domains} hold in the infinity norm with
\begin{equation}
 (M_0,M_1,M_2,M_3)=(14,142,1230,24000),
 \qquad (F_2,F_3)=(56,300).
 \label{eq:nl-witness-constants}
\end{equation}
These follow from $|\tanh|\leq1$, $|\tanh'|\leq1$, $|\tanh''|\leq2$,
$|\tanh'''|\leq2$ and $|\tanh''''|\leq16$.
For a training input $|s|\leq3$, the residual is at most $7/2$,
$\|\nabla h\|_\infty\leq15/4$, the derivatives $\mathrm D^kh$, $k=1,2,3$, have norms at most $7,48,256$ as $k$-linear forms on $(\mathbb R^4,\|\cdot\|_\infty)$, and the derivatives $\mathrm D^k\nabla h$ have norms at most
$33,168,4128$.
The product rule for $(h-y)\nabla h$ gives, successively,
\begin{gather*}
 \tfrac72\tfrac{15}4<14,\qquad
 7\tfrac{15}4+\tfrac72(33)<142,\qquad
 48\tfrac{15}4+2(7)(33)+\tfrac72(168)=1230,\\
 256\tfrac{15}4+3(48)(33)+3(7)(168)+\tfrac72(4128)
 =23688<24000.
\end{gather*}
For the input $s=1$ of the terminal loss, the residual is at most $5/2$ and the
norms of $\mathrm D^kh$, $k=1,2,3$, are at most $9/2,14,44$, so
$(9/2)^2+(5/2)14<56$ and $3(9/2)14+(5/2)44=299<300$.
Substituting~\eqref{eq:nl-witness-constants}
into~\eqref{eq:nl-third-remainder}--\eqref{eq:nl-E4}, with
$\|g_\alpha\|_*\leq3+34\alpha$, bounds $\varepsilon_4/\alpha^4$ by a polynomial in $\alpha$ with nonnegative coefficients, whose value at $\alpha=2^{-26}$ is below $3.2\cdot10^9$ in exact rational arithmetic.
Consequently, for $0<\alpha\leq2^{-26}$,
\[
 \varepsilon_4\leq3.2\cdot10^9\,\alpha^4
 <\tfrac{127}{2}\alpha^3
 \qquad\text{and}\qquad 3\alpha M_0<\tfrac14,
\]
so the domain test~\eqref{eq:nl-domain-test} holds and every pairwise order model has error at least $(127/2)\alpha^3$.

This separation concerns uniform approximation, not mistakes in the selected order: $C_2$ in the table does not depend on $\alpha$ (the updates are single gradient steps) and has a unique minimum at $312$ with gap $\Delta_2=5$, so by Appendix~\ref{app:nonlinear-differences} the pairwise model $J$ identifies the optimal order for small enough $\alpha$.

\section{Algorithms and Numerical Verification}
\label{app:algorithms}
Numerical optimization only proposes certificate coefficients; soundness is checked separately, and a candidate that fails any check is not a certificate. Every nonlinear certificate reported in this paper passed replay by the separate checker.

\subsection{Proof of Theorem~\ref{thm:bellman-soundness}}
\label{app:bellman-proof}
\begin{proof}[Proof of Theorem~\ref{thm:bellman-soundness}]
Fix $\pi\in\mathfrak{S}_n$ and let $v_t=v(\pi(1),\ldots,\pi(t))$. By consistency, $v_{t+1}=v_t\oplus\pi(t+1)$ and $S(v_t)=\{\pi(1),\ldots,\pi(t)\}$, so $\pi(t+1)$ is unused at $v_t$. By induction on $t$, $x_t^\pi\in D_{v_t}$: this holds for $t=0$ because $x_0\in D_{v_0}$, and successor closure gives $x_{t+1}^\pi=T_{\pi(t+1)}(x_t^\pi)\in D_{v_{t+1}}$. The transition inequalities at these states and the terminal inequality at $x_n^\pi$ give
\[
 \underline L_{v_0}(x_0)
 \le \underline L_{v_1}(x_1^\pi)
 \le\cdots\le\underline L_{v_n}(x_n^\pi)
 \le\ell(x_n^\pi) = L(\pi),
\]
and taking the minimum over $\pi$ proves the claim.
\end{proof}
For any verified upper bound $\overline L(\widehat\pi)\ge L(\widehat\pi)$, the theorem gives $R(\widehat\pi)\le\overline L(\widehat\pi)-\underline L_{v_0}(x_0)$. The subset map $v(p)=S(p)$ is consistent, because $S(p\cdot i)=S(p)\cup\{i\}$ depends on $p$ only through $S(p)$.

\subsection{Stagewise intercept repair}
\label{app:bias-repair}
For potentials with a valid terminal bound, suppose that verified finite numbers satisfy
\[
 \delta_t\geq\max_{\substack{|S|=t\\i\notin S}}
 \sup_{x\in D_t}
 \bigl[\underline L_S(x)-\underline L_{S\cup\{i\}}(T_i(x))\bigr],\qquad t=0,\ldots,n-1 .
\]
Subtracting the constant $\sum_{u=t}^{n-1}\delta_u$ from every stage-$t$ potential (for additive potentials, from $\phi_{t,0}$) reduces each transition defect by $\delta_t$ and leaves the terminal potential unchanged, so the repaired potentials satisfy all Bellman inequalities. For affine maps and affine potentials, the supremum over a box is attained at a vertex and is computed coordinatewise.

\subsection{Prefix-BnB with subset-Bellman node bounds}
\label{app:prefix-algorithm}

For a finite set $U$, let $\operatorname{Perm}(U)$ denote its permutations. Algorithm~\ref{alg:prefix-bnb} maintains a frontier $\mathcal{F}$ of prefixes with lower bounds $\underline L(p)$ and a closed flag.

\begin{algorithm}[H]
\caption{Prefix branch-and-bound with subset-Bellman node bounds (\textbf{Prefix-BnB})}
\label{alg:prefix-bnb}
\begin{algorithmic}[1]
\REQUIRE Initial state $x_0$; affine maps $T_j(x)=A_jx+b_j$ with outward interval enclosures; convex terminal loss $\ell$; closure threshold $k_{\mathrm{close}}=3$.
\ENSURE A sequence of complete prefix covers with non-decreasing lower bounds $\min_{p\in\mathcal F}\underline L(p)\le\min_{\pi\in\mathfrak S_n}L(\pi)$; the last one is exact up to outward rounding.
\STATE $\mathcal{F}\leftarrow\{\varnothing\}$, $\underline L(\varnothing)\leftarrow\textsc{NodeBound}(\varnothing)$, $\varnothing$ open.
\LOOP
  \STATE Record $\mathcal F$; select $p^\star\leftarrow\arg\min_{p\in\mathcal F}\underline L(p)$, closed nodes first on ties.
  \IF{$p^\star$ is closed}
    \RETURN $\underline L(p^\star)$ \COMMENT{equals $\min_\pi L(\pi)$ up to outward rounding}
  \ELSIF{$|U(p^\star)|\le k_{\mathrm{close}}$}
    \STATE $\underline L(p^\star)\leftarrow\max\{\underline L(p^\star),\min_{\sigma\in\operatorname{Perm}(U(p^\star))}\ell(x_{p^\star\cdot\sigma})\}$; mark $p^\star$ closed.
  \ELSE
    \STATE Replace $p^\star$ by its children $p^\star\cdot i$, $i\in U(p^\star)$, with $\underline L(p^\star\cdot i)\leftarrow\max\{\underline L(p^\star),\textsc{NodeBound}(p^\star\cdot i)\}$.
  \ENDIF
\ENDLOOP
\STATE \textbf{function} \textsc{NodeBound}$(p)$: boxes $D_p(\varnothing)=\{x_p\}$, $D_p(S)=\operatorname{hull}_{j\in S}T_j(D_p(S\setminus\{j\}))$ for $S\subseteq U(p)$; for two tangent points (the centre of $D_p(U(p))$, then the end of the previous minimizing path) compute mean-adjoint slopes, edge values $c_p(S,j)$ and the recursion $V_p$ for the bound $\ell(z)-\nabla\ell(z)^\top z+a_\varnothing^\top x_p+V_p(\varnothing)$; from the better one, run 3{,}000 Adam steps on $z$ and the slopes against a float version of the bound with an annealed softmin; return the larger certified bound and store its $z$ and slopes.
\end{algorithmic}
\end{algorithm}

For soundness of the node bound, let $\sigma=(\sigma_1,\ldots,\sigma_m)$ complete $p$, with states $y_0=x_p,y_1,\ldots,y_m=x_n$ ($m=|U(p)|$) and applied sets $S_t\subseteq U(p)$ after $t$ further updates. By construction $y_t\in D_p(S_t)$. The slopes $a_S$ for $S\ne U(p)$ are arbitrary vectors, and $a_{U(p)}=\nabla\ell(z)$. Telescoping gives
\[
  a_{U(p)}^\top x_n = a_\varnothing^\top x_p+\sum_{t=0}^{m-1}\bigl(a_{S_{t+1}}^\top T_{\sigma_{t+1}}(y_t)-a_{S_t}^\top y_t\bigr)\ \ge\ a_\varnothing^\top x_p+\sum_{t=0}^{m-1} c_p(S_t,\sigma_{t+1})\ \ge\ a_\varnothing^\top x_p+V_p(\varnothing),
\]
because the applied sets of $\sigma$ form one path of the subset lattice and $V_p$ is the minimum over all such paths. Convexity, $\ell(x_n)\ge\ell(z)+a_{U(p)}^\top(x_n-z)$, completes the bound. The ascent runs Adam with learning rate $3\cdot10^{-3}$ and default moments on $z$ and the slopes, each in units of its root-mean-square size at the start. It replaces every minimum of the recursion by a softmin whose temperature decays geometrically from $10^{-3}$ to $10^{-7}$ times the absolute value of the starting bound. The bound with exact minima is evaluated every 25 steps, and the best iterate replaces the start only if its certified bound is larger. For a set-valued enclosure $T_j(x)\in A_jx+b_j+B_j$ with an offset box $B_j$, as for the fixed-point programs below, $c_p(S,j)$ also takes the infimum over $B_j$, and the argument is unchanged. When all $A_j$ commute and $x_p$ and the maps are exact, $a_S=(\prod_{j\in U(p)\setminus S}A_j)^\top a_{U(p)}$ for every $S$, the edge residual $A_j^\top a_{S\cup\{j\}}-a_S$ is zero, and the node bound equals the minimum over completions of the linearized loss $\ell(z)+a_{U(p)}^\top(x_n-z)$.

Replacing a node by all its children preserves the antichain property and the identity $\sum_{p\in\mathcal F}(n-|p|)!=n!$, since $\sum_{i\in U(p)}(n-|p|-1)!=(n-|p|)!$. Every permutation therefore extends exactly one frontier prefix. A parent's bound is valid for all completions of each child, so inheritance is sound and $\min_{p\in\mathcal F}\underline L(p)$ never decreases. When a closed node is selected, its value is at most the bound of the node containing an optimal order and at least the minimum over its own completions, hence exact up to the width of the enclosures.

All quantities are enclosed in outward-rounded binary64 interval arithmetic. The exact gradient at $z$ is enclosed by an interval, and every edge value, loss and sum is rounded downward. The lentiMPRA programs execute one fixed-point step $s'=\operatorname{round}(b+As/2^{32})$ per block on an integer state; we enclose it rigorously as the set-valued map $x\mapsto (A/2^{32})x+b/2^{32}+[-2^{-33},2^{-33}]^d$ in real units $x=s/2^{32}$, which is valid because the executor rounds to the nearest integer and reports any overflow. The replay checker rebuilds the program from its sealed inputs and, for every recorded frontier, checks that block labels are valid and distinct within each prefix, that there are no duplicates, the antichain condition, and exact coverage $\sum_{p\in\mathcal F}(n-|p|)!=n!$. It recomputes every node value in interval arithmetic from the stored tangent point and slopes, taking the maximum over the node and its ancestors, with enumeration for closed nodes, and it accepts the stated lower bound only if it does not exceed the minimum of the recomputed values. Any stored values are sound, so the checker never repeats the optimization; missing or non-finite data invalidate the certificate.

\subsection{Anchored subset-Bellman certificates}
\label{app:anchored}

This appendix details the construction and replay verification of the certificates in Section~\ref{subsec:anchored}, together with TrpB diagnostics and the adaptive-rule ablation. Throughout, $\|\cdot\|$ is the Euclidean norm on vectors and the induced operator norm on matrices and symmetric multilinear forms, and $B(x,r)$ is the closed Euclidean ball.

We first define the vertex maps. For a prefix $p=(i_1,\ldots,i_t)$ with applied set $S(p)=\{i_1,\ldots,i_t\}$ and $j\ge0$, let $\operatorname{suf}_j(p)=(i_{t-r+1},\ldots,i_t)$ with $r=\min\{j,t\}$ be its last $r$ blocks, oldest first ($\operatorname{suf}_0(p)=\varnothing$). A \emph{vertex} is a pair $v=(S,s)$ of a subset $S\subseteq[n]$ and a sequence $s$ of distinct elements of $S$. A \emph{vertex map} assigns to every edge $(v,i)$, $i\notin S$, a child vertex $v\oplus i=(S\cup\{i\},s')$ whose suffix $s'$ is a suffix of $s\cdot i$; starting from the root $v_0=v(\varnothing)=(\varnothing,\varnothing)$, it defines $v(p\cdot i):=v(p)\oplus i$ for every prefix. This vertex map is consistent in the sense of Theorem~\ref{thm:bellman-soundness} by construction, because $v(p\cdot i)$ depends on $p$ only through $v(p)$.

The fixed-depth map $v\oplus i=(S\cup\{i\},\operatorname{suf}_k(s\cdot i))$ retains the last $k$ blocks. Level $t$ then has $\binom nt\,t!/(t-\min\{k,t\})!$ vertices, from the $2^n$ subsets ($k=0$) to the permutation tree ($k=n-1$), and at most $n$ out-edges per vertex, so there are $\mathcal O(n^{k+1}2^n)$ edges. For $k\ge n-2$ every vertex below level $n$ determines its prefix (the first block of a level-$(n-1)$ vertex is the one missing from its suffix).

The adaptive map is built level by level during the forward pass (Algorithm~\ref{alg:anchored}). For a subset $S'$ at level $t=|S'|$, collect the incoming edges $(v,i)$ with $S(v)\cup\{i\}=S'$ and their extended histories $e=s(v)\cdot i$. Starting from all incoming edges, a group $G$ with longest common suffix $\sigma$ of its histories is kept as one vertex $(S',\sigma)$ if it passes the width test below; otherwise, if every member history is longer than $\sigma$, $G$ is partitioned by the block preceding $\sigma$ and each part is treated recursively. The width test requires that the block images of the group fit into a ball of radius $\tau_t=\tau/\max\{1,n-t\}$ around their mean and, for TrpB below level $n$, that they merge by condition~\eqref{eq:merge-cover} with residual radius at most $10^{-3}$; for WDBC the radius is $\max_e(E_e+L_er_v)$ in the notation of Proposition~\ref{prop:edge-ball}. For TrpB the radius of a group with images $\{c_k+U_k\xi+Q_k(\xi)+\rho:\|\rho\|\le r_k\}$ and mean centre $\bar c$ is $\max_k\bigl(\|c_k-\bar c\|+u_k+q_k+r_k\bigr)$ with $u_k\ge\sup_\xi\|U_k\xi\|$ and $q_k=\sum_{a,b}\|Q_{k,ab}\|$; it is evaluated in floating point, since it only selects the graph. With the terminal split, vertices of complete orders are partitioned as far as history allows without a test, since they propagate no further block. A group that fails the test but cannot be partitioned has members whose histories are too short. Then, from each member, the construction walks up through vertices that hold a single incoming edge to the nearest vertex that merges several edges, forbids that grouping (at the deepest level reached first; shallower ones follow in later passes), regroups its level, and recomputes only the images of refined vertices (vertices whose domain is bit-identical keep their images). Backtracking terminates because each step forbids a new grouping of finitely many edges; a group that fails but can be neither split nor refined is kept and flagged, which affects only tightness.

\IfFileExists{tables/anchored_cells_table.tex}{%
  \begin{table}[h]
\centering
\scriptsize
\caption{Anchored certificates on fixed history-depth state graphs (Theorem~\ref{thm:bellman-soundness}); every row is replay-valid. Vertices/edges: graph size, the same for both datasets; inequalities: verified sub-box transition and terminal inequalities; $g_{\max}$: largest zonotope generator count (0 throughout on WDBC); slack in percent (Figure~\ref{fig:certificate-tightness}). $^u$union-last variant. TrpB $n=6$, $k=0$ is not certifiable.}
\label{tab:anchored-cells}
\begin{tabular}{rrrr@{\hspace{1.2em}}rrr@{\hspace{1.2em}}rr}
\hline
 & & & & \multicolumn{3}{c}{TrpB} & \multicolumn{2}{c}{WDBC} \\
\cline{5-7}\cline{8-9}
$n$ & $k$ & Vertices & Edges & Ineq. & $g_{\max}$ & Slack & Ineq. & Slack \\
\hline
4 & 0 & 16 & 32 & 232 & 8 & 5.0021 & 33 & 0.0011 \\
 & 1 & 33 & 52 & 84 & 1 & 0.0168 & 56 & 0.0002 \\
 & 2 & 53 & 64 & 88 & 0 & 0.0016 & 76 & $<$0.0001 \\
 & 3 & 65 & 64 & 88 & 0 & 0.0016 & 88 & $<$0.0001 \\
5 & 0 & 32 & 80 & 1{,}578$^u$ & 8 & 4.0059 & 81 & 0.0005 \\
 & 1 & 81 & 165 & 357 & 8 & 0.3614 & 170 & $<$0.0001 \\
 & 2 & 166 & 265 & 325 & 1 & 0.1166 & 285 & $<$0.0001 \\
 & 3 & 266 & 325 & 445 & 0 & 0.0019 & 385 & $<$0.0001 \\
 & 4 & 326 & 325 & 445 & 0 & 0.0019 & 445 & $<$0.0001 \\
6 & 0 & 64 & 192 & -- & -- & -- & 193 & 0.0009 \\
 & 1 & 193 & 486 & 3{,}287$^u$ & 8 & 1.8093 & 492 & 0.0005 \\
 & 2 & 487 & 996 & 1{,}902 & 8 & 0.3606 & 1{,}026 & 0.0002 \\
 & 3 & 997 & 1{,}596 & 2{,}000 & 1 & 0.0369 & 1{,}716 & $<$0.0001 \\
 & 4 & 1{,}597 & 1{,}956 & 2{,}676 & 0 & 0.0023 & 2{,}316 & $<$0.0001 \\
 & 5 & 1{,}957 & 1{,}956 & 2{,}676 & 0 & 0.0023 & 2{,}676 & $<$0.0001 \\
\hline
\end{tabular}
\end{table}
}{}
\IfFileExists{tables/anchored_adaptive_table.tex}{%
  \begin{table}[h]
\centering
\scriptsize
\caption{Anchored certificates with adaptive history depth (schedule $\tau/\max\{1,n-t\}$ and terminal split), one row per tolerance $\tau>0$; $\tau=0$ gives the full-history graph (row $k=n-1$ of Table~\ref{tab:anchored-cells}). Every row is replay-valid. $s_{\max}$: longest retained history; other columns as in Table~\ref{tab:anchored-cells}.}
\label{tab:anchored-adaptive}
\begin{tabular}{r@{\hspace{1.2em}}rrrrrr@{\hspace{1.2em}}rrrrr}
\hline
 & \multicolumn{6}{c}{TrpB} & \multicolumn{5}{c}{WDBC} \\
\cline{2-7}\cline{8-12}
$n$ & $\tau$ & Vertices & $s_{\max}$ & Ineq. & $g_{\max}$ & Slack & $\tau$ & Vertices & $s_{\max}$ & Ineq. & Slack \\
\hline
4 & 0.4 & 19 & 1 & 224 & 8 & 2.7307 & 1 & 19 & 1 & 36 & 0.0005 \\
 & 0.2 & 19 & 1 & 224 & 8 & 2.7306 & 0.003 & 19 & 1 & 36 & 0.0005 \\
 & 0.1 & 35 & 2 & 76 & 8 & 0.0168 & 0.001 & 19 & 1 & 36 & 0.0005 \\
 & 0.07 & 41 & 2 & 74 & 1 & 0.0168 & 0.0003 & 44 & 4 & 66 & $<$0.0001 \\
 & 0.05 & 41 & 2 & 74 & 1 & 0.0168 & 0.0001 & 61 & 4 & 84 & $<$0.0001 \\
 & 0.035 & 53 & 4 & 76 & 1 & 0.0016 & 0.00003 & 65 & 4 & 88 & $<$0.0001 \\
 & 0.02 & 61 & 4 & 84 & 1 & 0.0016 & 0.00001 & 65 & 4 & 88 & $<$0.0001 \\
5 & 0.4 & 84 & 2 & 406 & 8 & 0.5363 & 1 & 36 & 1 & 85 & $<$0.0001 \\
 & 0.2 & 84 & 2 & 406 & 8 & 0.5338 & 0.003 & 36 & 1 & 85 & $<$0.0001 \\
 & 0.1 & 90 & 2 & 322 & 8 & 0.5338 & 0.001 & 39 & 2 & 92 & $<$0.0001 \\
 & 0.07 & 95 & 2 & 322 & 8 & 0.2974 & 0.0003 & 131 & 5 & 206 & 0.0002 \\
 & 0.05 & 120 & 3 & 333 & 8 & 0.2968 & 0.0001 & 205 & 5 & 300 & $<$0.0001 \\
 & 0.035 & 189 & 3 & 299 & 5 & 0.1166 & 0.00003 & 302 & 5 & 421 & $<$0.0001 \\
 & 0.02 & 230 & 5 & 349 & 1 & 0.1166 & 0.00001 & 326 & 5 & 445 & $<$0.0001 \\
 & 0.01 & 326 & 5 & 445 & 0 & 0.0019 &  &  &  &  &  \\
6 & 0.4 & 432 & 3 & 1{,}666 & 8 & 1.1167 & 1 & 69 & 1 & 198 & 0.0008 \\
 & 0.2 & 419 & 3 & 1{,}804 & 8 & 1.1809 & 0.003 & 69 & 1 & 198 & 0.0008 \\
 & 0.1 & 457 & 4 & 1{,}561 & 8 & 0.8085 & 0.001 & 144 & 3 & 338 & 0.0004 \\
 & 0.07 & 547 & 4 & 1{,}337 & 8 & 0.6937 & 0.0003 & 688 & 6 & 1{,}104 & $<$0.0001 \\
 & 0.05 & 791 & 6 & 1{,}340 & 8 & 0.0437 & 0.0001 & 1{,}236 & 6 & 1{,}768 & $<$0.0001 \\
 & 0.035 & 941 & 6 & 1{,}471 & 5 & 0.0394 & 0.00003 & 1{,}633 & 6 & 2{,}328 & $<$0.0001 \\
 & 0.02 & 1{,}281 & 6 & 1{,}880 & 5 & 0.0023 & 0.00001 & 1{,}957 & 6 & 2{,}676 & $<$0.0001 \\
 & 0.01 & 1{,}621 & 6 & 2{,}328 & 1 & 0.0023 &  &  &  &  &  \\
\hline
\end{tabular}
\end{table}
}{}

\begin{lemma}
\label{lem:vertex-reconstruct}
For the vertex set produced by the adaptive construction (or by any fixed depth), every edge $(v,i)$ has exactly one vertex $w$ at subset $S(v)\cup\{i\}$ whose suffix is a suffix of $s(v)\cdot i$, namely $v\oplus i$.
\end{lemma}
\begin{proof}
Within one subset $S'$, the recursive partition forms a trie of suffixes: each part of a partitioned group $G$ with common suffix $\sigma$ has a common suffix $\sigma'$ that extends $\sigma$ by at least the block preceding $\sigma$, and different parts differ in that block. Two final vertices from different branches therefore differ at a position that both contain, so neither suffix is a suffix of the other; since both would be suffixes of the same history $e$ if both matched, at most one vertex matches $e$. The vertex $v\oplus i$ of the group containing $(v,i)$ matches. Partitioning only when every member history is longer than $\sigma$ is needed: otherwise a member whose history equals $\sigma$ would keep vertex $(S',\sigma)$, which would also match all other members. Fixed-depth vertices at a subset are all suffixes of the same length $\min\{k,|S'|\}$, so they match uniquely.
\end{proof}

The checker therefore reconstructs the vertex map from the serialized vertex list alone and rejects certificates in which some edge matches zero or several vertices, or some vertex is unreachable; a fixed-depth certificate must additionally coincide with the declared depth-$k$ map.

Every vertex $v$ below level $n$ carries a domain $D_v=\{\hat x_v+U_v\xi+\rho:\|\xi\|_\infty\le1,\ \|\rho\|\le r_v\}$ with binary64 anchor $\hat x_v$, generator matrix $U_v$ with $g\le g_{\max}=8$ columns ($g=0$ gives a ball), and radius $r_v$, and the potential~\eqref{eq:anchored-potential} with binary64 slope $g_v$, rational $\mu_v\ge0$, and rational offset $c_v$. For TrpB, the domain of a terminal vertex (representing a complete order), and in the union-last variant of a vertex at level $n-1$, is the union of its incoming block images (in the union-last variant with each image's quadratic part folded into its ball), so its containment holds by construction and its inequalities are verified on every piece; for WDBC, vertices of complete orders carry balls $B(\hat x_w,r_w)$ checked by Proposition~\ref{prop:edge-ball}. The root domain is a ball containing the (enclosed) initial state; then $\underline L_{v_0}(x_0)\ge c_{v_0}-\|g_{v_0}\|r_{v_0}-\frac{\mu_{v_0}}{2}r_{v_0}^2$. Define, for $b\ge0$,
\[
  q(b,a,\rho):=\min_{0\le s\le\rho}\bigl(-bs+\tfrac a2s^2\bigr)=
  \begin{cases}-b^2/(2a), & a>0,\ b<a\rho,\\ -b\rho+a\rho^2/2, & \text{otherwise.}\end{cases}
\]
For an edge $e=(v,i)$ between balls $D_v=B(\hat x_v,r_v)$ and $D_w=B(\hat x_w,r_w)$, $w=v\oplus i$, and a convex $\widetilde D_v\supseteq D_v$, let $E\ge\|T_i(\hat x_v)-\hat x_w\|$, $G\le g_w^\top(T_i(\hat x_v)-\hat x_w)$, $L\ge\sup_{\widetilde D_v}\|\mathrm DT_i\|$ and $B_0\ge\sup_{\widetilde D_v}\|\mathrm DT_i^\top g_w-g_v\|$; we write $E_e$, $L_e$ and $B_e$ for $E$, $L$ and $B_0$ when the edge matters. For a terminal vertex $w$ with $D_w=B(\hat x_w,r_w)$, let $b_w\ge\sup_{D_w}\|\nabla\ell-g_w\|$ and $\ell_{\mathrm{lo}}\le\ell(\hat x_w)$.

\begin{proposition}
\label{prop:edge-ball}
(i)~If $E+Lr_v\le r_w$ and $c_v\le c_w+G-\frac{\mu_w}{2}E^2+q(B_0+\mu_wLE,\ \mu_v-\mu_wL^2,\ r_v)$, then $T_i(D_v)\subseteq D_w$ and $\underline L_v\le\underline L_w\circ T_i$ on $D_v$. (ii)~If $c_w\le\ell_{\mathrm{lo}}+q(b_w,\mu_w,r_w)$, then $\underline L_w\le\ell$ on $D_w$.
\end{proposition}
\begin{proof}
Let $x\in D_v$ and $s=\|x-\hat x_v\|\le r_v$. By the mean-value inequality on the convex set $\widetilde D_v$, $\|T_i(x)-\hat x_w\|\le E+Ls\le r_w$, which gives containment. The scalar map $x\mapsto g_w^\top T_i(x)-g_v^\top x$ has gradient $\mathrm DT_i^\top g_w-g_v$, so $g_w^\top(T_i(x)-\hat x_w)-g_v^\top(x-\hat x_v)\ge G-B_0s$. Hence
\begin{align*}
  \underline L_w(T_i(x))-\underline L_v(x)-c_w+c_v
  &\ge G-B_0s-\tfrac{\mu_w}{2}(E+Ls)^2+\tfrac{\mu_v}{2}s^2\\
  &= G-\tfrac{\mu_w}{2}E^2-(B_0+\mu_wLE)s+\tfrac{\mu_v-\mu_wL^2}{2}s^2,
\end{align*}
whose minimum over $s\in[0,r_v]$ is at least $G-\frac{\mu_w}{2}E^2+q(\cdot)$. For the terminal statement, let $x\in D_w$ and $s=\|x-\hat x_w\|\le r_w$. Then $\ell(x)-\ell(\hat x_w)\ge g_w^\top(x-\hat x_w)-b_ws$ by the mean-value inequality, so $\ell(x)-\underline L_w(x)+c_w\ge\ell_{\mathrm{lo}}-b_ws+\frac{\mu_w}{2}s^2\ge\ell_{\mathrm{lo}}+q(b_w,\mu_w,r_w)$.
\end{proof}

For WDBC, $L$ and $B_0$ are evaluated with an interval Jacobian over the bounding box $\widetilde D_v$ of the ball, $b_w$ is the smaller of an interval-gradient bound over the bounding box $\widetilde D_w$ of $D_w$ and~\eqref{eq:terminal-ball-bound}, and $\|\cdot\|$ of an interval matrix is bounded by the norm of its midpoint plus the Frobenius norm of its radius. In high dimension the box is much larger than the ball (by $\sqrt d\approx45$ for TrpB at its corners), which is why TrpB uses the Taylor-model form.

For an edge $(v,i)$, $w=v\oplus i$, let $D=\{c+U\xi+\rho:\xi\in[-1,1]^g,\ \|\rho\|\le r\}$ be one of a family of sets covering $D_v$ (for instance the sub-boxes~\eqref{eq:subbox-cover}) whose image is enclosed as $T_i(c+U\xi+\rho)\in c'+U'\xi+Q'(\xi)+B(0,r')$ with $Q'(\xi)=\sum_{a,b}\xi_a\xi_bQ'_{ab}$, for the same $\xi$. With $Y(\xi)=c'-\hat x_w+U'\xi+Q'(\xi)$, $X(\xi)=c-\hat x_v+U\xi$, $\bar Y\ge\sup_\xi\|Y(\xi)\|$ and $\bar X\ge\sup_\xi\|X(\xi)\|$, let
\[
  \varphi(\xi)=g_w^\top Y-\tfrac{\mu_w}{2}\|Y\|^2-g_v^\top X+\tfrac{\mu_v}{2}\|X\|^2,\qquad
  \beta=\|g_w\|r'+\mu_w\bigl(\bar Yr'+\tfrac12r'^2\bigr)+\|g_v\|r+\mu_v\bar Xr.
\]
For a terminal vertex $w$ and a piece $\{c+P(\xi)+\rho:\|\rho\|\le r\}$ with $P(\xi)=U\xi+Q(\xi)$ and $Q(\xi)=\sum_{a,b}\xi_a\xi_bQ_{ab}$, let $\bar P\ge\sup_\xi\|P(\xi)\|$, $o=c-\hat x_w$, $\kappa_2\ge\|\nabla^2\ell(c)\|$, $\kappa_3\ge\sup_{B(c,\bar P+r)}\|\mathrm D^3\ell\|$, $\ell_{\mathrm{lo}}\le\ell(c)$, and
\begin{gather*}
  \psi(\xi)=(\nabla\ell(c)-g_w)^\top P-g_w^\top o+\tfrac12P^\top\nabla^2\ell(c)P+\tfrac{\mu_w}{2}\|o+P\|^2,\\
  \beta_T=\|\nabla\ell(c)-g_w\|r+\kappa_2\bigl(\bar Pr+\tfrac12r^2\bigr)+\tfrac{\kappa_3}{6}(\bar P+r)^3+\mu_w(\|o\|+\bar P)r.
\end{gather*}

\begin{proposition}
\label{prop:edge-tm}
(i)~If $c_v\le c_w+\min_\xi\varphi(\xi)-\beta$, then $\underline L_v\le\underline L_w\circ T_i$ on $D$. (ii)~If $c_w\le\ell_{\mathrm{lo}}+\min_\xi\psi(\xi)-\beta_T$, then $\underline L_w\le\ell$ on the piece.
\end{proposition}
\begin{proof}
Write $T_i(x)-\hat x_w=Y+\rho'$ and $x-\hat x_v=X+\rho$. Then $\underline L_w(T_i(x))-\underline L_v(x)-c_w+c_v=\varphi(\xi)+g_w^\top\rho'-\mu_w(Y^\top\rho'+\frac12\|\rho'\|^2)-g_v^\top\rho+\mu_v(X^\top\rho+\frac12\|\rho\|^2)$, and Cauchy--Schwarz bounds the terms in $\rho,\rho'$ below by $-\beta$. For the terminal inequality, Taylor's theorem gives $\ell(c+\delta)\ge\ell(c)+\nabla\ell(c)^\top\delta+\frac12\delta^\top\nabla^2\ell(c)\delta-\frac{\kappa_3}{6}\|\delta\|^3$ for $\delta=P+\rho$; expanding $\ell(x)-\underline L_w(x)+c_w$ with $x-\hat x_w=o+P+\rho$ and bounding the terms in $\rho$ by Cauchy--Schwarz gives the claim.
\end{proof}

The quantities $\varphi$ and $\psi$ are polynomials of degree four in $\xi$ with interval coefficients, computed exactly from the Taylor models; their minima are bounded by~\eqref{eq:poly-min}, and every scalar combination is carried out in exact rationals. Enclosure errors of the coefficients (e.g., of $\nabla\ell(c)$) are either kept as intervals or moved into the constant term with an explicit bound.

The image enclosures rest on two lemmas, and the merge and the polynomial bounds on two elementary conditions. A Taylor model \citep{makino2003taylor} in coordinates $\xi\in[-1,1]^g$ is a set $\{\theta_c+U\xi+Q(\xi)+\rho:\|\rho\|\le r\}$ with centre $\theta_c$, a generator matrix $U$, a quadratic part $Q(\xi)=\sum_{a,b}\xi_a\xi_bQ_{ab}$, and a ball radius $r$. Let $u\ge\sup_\xi\|U\xi\|$ and $q\ge\sup_\xi\|Q(\xi)\|$.

\begin{lemma}
\label{lem:tm-step}
Let $F$ be three times continuously differentiable on the ball $B(\theta_c,u+q+r)$, with $\kappa_2\ge\|\mathrm D^2F(\theta_c)\|$ and $\kappa_3\ge\sup_{B(\theta_c,u+q+r)}\|\mathrm D^3F\|$. Then for every $\xi\in[-1,1]^g$ and every $\rho$ with $\|\rho\|\le r$,
\[
  \bigl\|F(\theta_c+U\xi+Q(\xi)+\rho)-F(\theta_c)-U'\xi-Q'(\xi)\bigr\|\le r',
\]
where $Q'(\xi)=\sum_{a,b}\xi_a\xi_bQ'_{ab}$ and
\begin{gather*}
  U'=\mathrm DF(\theta_c)U,\qquad Q'_{ab}=\mathrm DF(\theta_c)Q_{ab}+\tfrac12\mathrm D^2F(\theta_c)[U_{:a},U_{:b}],\\
  r'=\|\mathrm DF(\theta_c)\|\,r+\kappa_2\bigl(u(q+r)+\tfrac12(q+r)^2\bigr)+\tfrac{\kappa_3}{6}(u+q+r)^3 .
\end{gather*}
\end{lemma}
\begin{proof}
With $\delta=U\xi+Q(\xi)+\rho$ and $\|\delta\|\le u+q+r$, Taylor's theorem gives $F(\theta_c+\delta)=F(\theta_c)+\mathrm DF\,\delta+\frac12\mathrm D^2F[\delta,\delta]+R$, with derivatives at $\theta_c$ and $\|R\|\le\frac{\kappa_3}6\|\delta\|^3$. The terms $\mathrm DF\,U\xi$, $\mathrm DF\,Q(\xi)$, and $\frac12\mathrm D^2F[U\xi,U\xi]$ are $U'\xi+Q'(\xi)$; the remaining terms $\mathrm DF\,\rho$, $\mathrm D^2F[U\xi,Q(\xi)+\rho]$, and $\frac12\mathrm D^2F[Q(\xi)+\rho,Q(\xi)+\rho]$ are bounded by $\|\mathrm DF\|r+\kappa_2(uq+ur)+\frac{\kappa_2}2(q+r)^2$.
\end{proof}
Thus $F$ maps the Taylor model into the Taylor model $\{F(\theta_c)+U'\xi+Q'(\xi)+\rho':\|\rho'\|\le r'\}$ in the same coordinates $\xi$.

\begin{figure}[h]
  \centering
  \IfFileExists{figures/anchored_ablation_figure.pdf}{%
    \includegraphics[width=\linewidth]{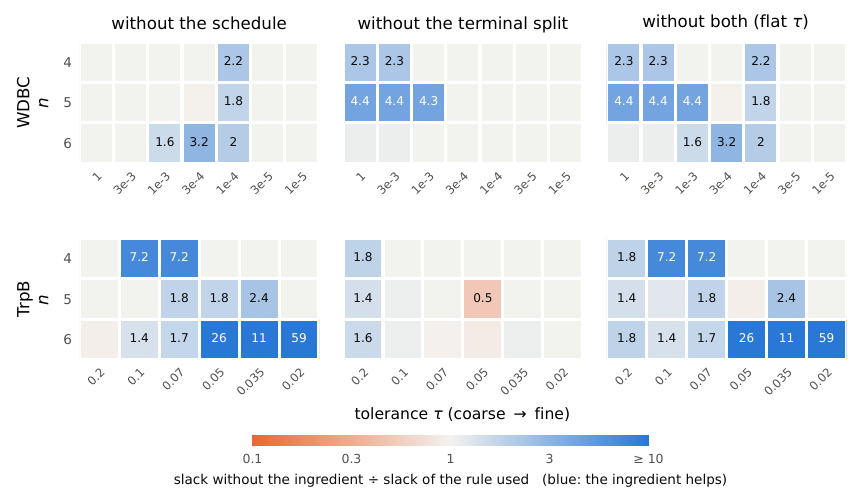}%
  }{%
    \fbox{\parbox[c][0.15\textheight][c]{0.94\linewidth}{\centering Adaptive-rule ablation.}}%
  }%
  \caption{Ablation of the two ingredients of the adaptive graph rule: the tolerance schedule $\tau/\max\{1,n-t\}$ (Section~\ref{subsec:anchored}) and the terminal split, which keeps the vertices of complete orders apart as far as history allows. Each tile compares, at the same tolerance $\tau$, the slack of a certificate without the schedule, without the terminal split, or without both (a flat tolerance) with the slack of the rule used in Figure~\ref{fig:certificate-tightness}, and prints the ratio when it is at least $1.25$ or at most $0.8$. Blue: the ingredient lowers the slack; orange: it raises it; grey: no difference. The tolerances shown are those run for every rule and block count; at $\tau=0$ (full history) all rules coincide. Over all tiles, the variants need \AblIneqRatioMin{} to \AblIneqRatioMax{} times the verified inequalities of the rule used, which is listed in Table~\ref{tab:anchored-adaptive}. Every certificate is replay-valid.}
  \label{fig:anchored-ablation}
\end{figure}

A block composes its gradient steps (Algorithm~\ref{alg:tm-block}). The centre and the coefficients of each step are enclosed with outward interval arithmetic at the exact expansion point and then re-centred at binary64 midpoints; the enclosure radii (for coefficients, summed over columns, which bounds $\sup_\xi\|(\cdot)\xi\|$) are added to $r'$. Only third-order terms, cross terms with the ball, and the ball itself use norm bounds; the linear and quadratic coefficients, whose contributions cancel along a block (see the diagnostics below), are propagated with sign. Sub-boxes~\eqref{eq:subbox-cover} keep $u$ small, so the cubic remainder stays small.

The TrpB network is $h_\theta(\phi)=\sum_{j=1}^{32}v_j\tanh(w_j^\top\bar\phi)+c$ with $\bar\phi=(\phi,1)$ and one-hot inputs $\phi$ with three active features, so $\|\bar\phi\|=2$. A step on block rows $r=1,\ldots,N$ is $F(\theta)=\theta-\frac\eta N\sum_re_r\nabla h_r(\theta)$ with $h_r=h_\theta(\phi_r)$ for the input $\phi_r$ and label $y_r$ of row $r$, $e_r=h_r-y_r$ and $\eta=0.05$, and $G$ is the matrix with rows $\nabla h_r^\top$. For a parameter $\theta$, let $t_k=\tanh^{(k)}(w_j^\top\bar\phi_r)$ be the $k$th derivative of $\tanh$ at the pre-activation of unit $j$ on row $r$, and let
\begin{gather*}
  \beta_r=\max_j\bigl(2|v_jt_2|+2\sqrt{v_j^2t_2^2+t_1^2}\bigr),\\
  \gamma_r=\max_j\bigl(8|v_jt_3|+\tfrac{8}{\sqrt3}|t_2|\bigr),\qquad
  \delta_r=\max_j\bigl(16|v_jt_4|+6\sqrt3|t_3|\bigr),
\end{gather*}
write $\beta,\gamma,\delta,e$ for the vectors over rows, $\nu=\frac1N\sum_r|e_r|\beta_r$ and $\Lambda=\nu+\frac1N\lambda_{\max}(GG^\top)$.

\begin{lemma}
\label{lem:mlp-derivs}
At every parameter $\theta$, with $\beta_r$, $\gamma_r$, $\delta_r$, $e$, $G$, $\nu$ and $\Lambda$ evaluated at $\theta$, the prediction on each row $r$ satisfies $\|\nabla^2h_r(\theta)\|\le\beta_r$, $\|\nabla^3h_r(\theta)\|\le\gamma_r$ and $\|\nabla^4h_r(\theta)\|\le\delta_r$, and the gradient step satisfies
\begin{gather*}
  \|\mathrm DF(\theta)\|\le\max\{1+\eta\nu,\ \eta\Lambda-1\},\qquad
  \|\mathrm D^2F(\theta)\|\le\tfrac\eta N\bigl(3\|G\|\,\|\beta\|+\|e\|\,\|\gamma\|\bigr),\\
  \|\mathrm D^3F(\theta)\|\le\tfrac\eta N\bigl(3\|\beta\|^2+4\|G\|\,\|\gamma\|+\|e\|\,\|\delta\|\bigr).
\end{gather*}
On a ball $B(\theta_c,R)$, the same bounds hold at every point when each of these quantities is replaced by its supremum over the ball.
\end{lemma}
\begin{proof}
We bound the derivatives of one hidden unit in a two-dimensional basis and combine the units, which act on orthogonal coordinates; Leibniz's rule then gives the step. Each hidden unit contributes to $h_r$ a function of the pair $(w_j^\top\bar\phi_r,v_j)$, i.e., of a two-dimensional projection of its own coordinates, and the units act on disjoint coordinates; $c$ enters linearly. For symmetric multilinear forms on a Euclidean space the operator norm equals the supremum of $|f(u,\ldots,u)|$ over unit vectors $u$ \citep{banach1938homogene}. For a sum $f=\sum_jf_j$ of $m$-linear forms on orthogonal subspaces, with orthogonal projections $P_j$ and $m\ge2$, $|f(u,\ldots,u)|\le\sum_j\|f_j\|\|P_ju\|^m\le\max_j\|f_j\|\sum_j\|P_ju\|^2\le\max_j\|f_j\|$ for unit $u$. In the orthonormal basis $(\bar\phi/2,e_{v_j})$ the second derivative of $v_j\tanh(w_j^\top\bar\phi)$ is $\bigl(\begin{smallmatrix}4v_jt_2&2t_1\\2t_1&0\end{smallmatrix}\bigr)$, whose spectral norm is $2|v_jt_2|+2\sqrt{v_j^2t_2^2+t_1^2}$. The third derivative is $8v_jt_3\,a^{\otimes3}+3\cdot4t_2\operatorname{sym}(a\otimes a\otimes e)$ with unit vectors $a\perp e$; on the diagonal $u=\cos\vartheta\,a+\sin\vartheta\,e$ the second term is at most $12|t_2|\max_\vartheta\cos^2\vartheta\sin\vartheta=\frac{8}{\sqrt3}|t_2|$. Likewise the fourth derivative gives $16|v_jt_4|+32\max_\vartheta\cos^3\vartheta\sin\vartheta\,|t_3|=16|v_jt_4|+6\sqrt3|t_3|$. For the step, $\mathrm DF=I-\frac\eta N(G^\top G+\sum_re_r\nabla^2h_r)$ is symmetric with eigenvalues in $[1-\eta\Lambda,\,1+\eta\nu]$, giving the stated operator-norm bound. Leibniz's rule gives $\mathrm D^2(e_r\nabla h_r)=e_r\nabla^3h_r+3\operatorname{sym}(\nabla h_r\otimes\nabla^2h_r)$ and $\mathrm D^3(e_r\nabla h_r)=e_r\nabla^4h_r+4\operatorname{sym}(\nabla h_r\otimes\nabla^3h_r)+3\operatorname{sym}(\nabla^2h_r\otimes\nabla^2h_r)$; summing over rows, $\sum_r|\nabla h_r^\top u|\beta_r\le\|Gu\|\|\beta\|$ by Cauchy--Schwarz.
\end{proof}

In the implementation $\lambda_{\max}(GG^\top)$ is bounded by Gershgorin's theorem on an interval enclosure, and over a ball of radius $R$ the pre-activations are widened by $2R$, $v$ by $R$, $e_r$ by $R\sup\|\nabla h_r\|$, and $\|G\|$ by $R\|\beta\|$. The terminal loss is a half mean squared error of the same network, so its derivatives obey the same bounds with $\eta=1$ and without the identity term.

Let $P_k=\{c_k+U_k\xi+Q_k(\xi)+\rho:\|\xi\|_\infty\le1,\ \|\rho\|\le r_k\}$ be pieces, $\hat x$ a point with offsets $o_k=c_k-\hat x$, and $M\in\mathbb R^{d\times g}$, $\Pi\in\mathbb R^{g\times d}$ any matrices. The union of the pieces lies in the domain $\{\hat x+M\zeta+\rho:\zeta\in[-1,1]^g,\ \|\rho\|\le r\}$ whenever, for every $k$,
\begin{equation}
\begin{gathered}
  |\Pi o_k|_a+\textstyle\sum_j|(\Pi U_k)_{aj}|\le1\quad(a=1,\ldots,g),\\
  \|(I-M\Pi)o_k\|+\textstyle\sum_j\|(I-M\Pi)U_{k,:j}\|+\sum_{a,b}\|Q_{k,ab}\|+r_k\le r.
\end{gathered}
\label{eq:merge-cover}
\end{equation}
Indeed, for $y\in P_k$, $y-\hat x=M\Pi(o_k+U_k\xi)+(I-M\Pi)(o_k+U_k\xi)+Q_k(\xi)+\rho$; the first term is $M\zeta$ with $\zeta=\Pi(o_k+U_k\xi)\in[-1,1]^g$ by the first condition, and the rest has norm at most $r$ by the second.

A domain $D=\{\hat x+Uz+\rho:z\in[-1,1]^g,\ \|\rho\|\le r\}$ is in turn covered by sub-boxes. If $[-1,1]^g$ is partitioned into dyadic boxes with centres $z_s$ and half-widths $h_s$, every $z$ lies in some box, $z=z_s+\operatorname{diag}(h_s)\xi$ with $\xi\in[-1,1]^g$, so for any points $c_s$
\begin{equation}
  D\subseteq\bigcup_s\bigl\{c_s+U\operatorname{diag}(h_s)\xi+\rho:\xi\in[-1,1]^g,\ \|\rho\|\le r+\|c_s-\hat x-Uz_s\|\bigr\}.
  \label{eq:subbox-cover}
\end{equation}

The merge takes $\hat x$ as the mean of the piece centres and $W$ as the leading left singular vectors of the offsets and generators (at most $g_{\max}=8$, relative singular value above $10^{-9}$), sets $M=W\operatorname{diag}(\sigma)$ and $\Pi=\operatorname{diag}(\sigma)^{-1}W^\top$ with the smallest admissible scales $\sigma_a$, folds directions with $\sigma_a<10^{-6}\max_b\sigma_b$ into the ball (which keeps $U_w$ well conditioned), and adds the rounding error of $\mathrm{fl}(W\operatorname{diag}(\sigma))$ to $r$. The checker verifies containment independently with $\Pi$ the pseudo-inverse of $U_w$. By default, sub-boxes halve the coordinate of largest extent $\|U_{:a}\|h_a$ until $\|U\operatorname{diag}(h)\|_F\le0.02$ or there are 32 sub-boxes; $U\operatorname{diag}(h_s)$ is exact because $h_s$ is a power of two, and $c_s=\mathrm{fl}(\hat x+Uz_s)$. Since every split rule yields a cover, the checker adopts the recorded rule.

Let $\varphi$ be a polynomial of degree at most four with interval coefficients, $B=\{\xi_0+s:|s_k|\le h_k\}$ a box, and $\varphi(\xi_0+s)=b_0+p^\top s+s^\top Ms+\sum_{|\beta|\ge3}b_\beta s^\beta$ its expansion at $\xi_0$ (coefficients enclosed by interval arithmetic). For $\alpha_B\ge\max\{0,-\lambda_{\min}(M')\}$ over all symmetric $M'$ in the interval $M$, let $q_\alpha(s)=b_0+p^\top s+s^\top Ms+\alpha_B(\|s\|^2-\|h\|^2)$, and let $m_\beta=-|b_\beta|h^\beta$ for monomials with an odd exponent and $m_\beta=\min\{0,b_\beta\}h^\beta$ otherwise. Then, for any $s^\star\in B-\xi_0$,
\begin{equation}
  \min_B\varphi\;\ge\;q_\alpha(s^\star)+\min_{|s_k|\le h_k}\nabla q_\alpha(s^\star)^\top(s-s^\star)+\sum_{|\beta|\ge3}m_\beta,
  \label{eq:poly-min}
\end{equation}
because $\|s\|^2\le\|h\|^2$ on the box, so $q_\alpha\le b_0+p^\top s+s^\top Ms$ there; $q_\alpha$ is convex because $M'+\alpha_BI\succeq0$, so it lies above its tangent at $s^\star$; and each higher monomial is bounded termwise.

We take $\alpha_B=\max\{0,\|\operatorname{rad}M\|_F-\lambda\}$ \citep{adjiman1998alphabb}, where $\operatorname{mid}M$ and $\operatorname{rad}M$ are the midpoint and radius of the interval matrix $M$ and $\lambda$ is a trial value for which interval Gershgorin bounds show that $Q^\top(\operatorname{mid}M-\lambda I)Q$ is positive definite, with $Q$ the computed eigenvectors of $\operatorname{mid}M$. Then $\operatorname{mid}M-\lambda I\succ0$ by Sylvester's law of inertia, and $\|M'-\operatorname{mid}M\|_2\le\|\operatorname{rad}M\|_F$ for every $M'$ in $M$, so $\lambda_{\min}(M')\ge\lambda-\|\operatorname{rad}M\|_F\ge-\alpha_B$. The trial $\lambda$ starts below the smallest eigenvalue of $\operatorname{mid}M$ by $10^{-9}$ times the largest absolute eigenvalue, and this distance is quadrupled until the check passes. The point $s^\star$ is an approximate minimizer of the convex quadratic from coordinate descent, and any $s^\star$ is sound. Branch-and-bound bisects the box of smallest lower bound along its widest coordinate until the gap to the best value found (at $s^\star$ and at box centres) is below $10^{-6}$ (absolute, the setting of our runs) or $20{,}000$ boxes have been created; the smallest lower bound over the open boxes is a certified bound. The replay uses a depth-first pruning variant that proves $\varphi\ge\text{target}$ directly.

Algorithm~\ref{alg:anchored} constructs a certificate, and Algorithm~\ref{alg:tm-block} encloses the image of one training block.

\begin{algorithm}[t]
\caption{Anchored subset-Bellman certification}
\label{alg:anchored}
\begin{algorithmic}[1]
\REQUIRE Enclosed initial state $x_0$; block maps $T_i$; loss $\ell$; fixed depth $k$ or tolerance $\tau$ (adaptive); sub-box rule; generator cap $g_{\max}$; replay margin $\epsilon$.
\ENSURE Verified $\underline L\le\min_\pi L(\pi)$ and a serialized certificate.
\STATE Root vertex $v_0 = (\varnothing,\varnothing)$ with a ball domain enclosing $x_0$; $t\leftarrow0$.
\WHILE{$t<n$}
  \FOR{each vertex $v$ at level $t$ and $i\notin S(v)$ whose domain changed}
    \STATE Split $D_v$ into dyadic sub-boxes; enclose $T_i$ on each by a Taylor model \COMMENT{Alg.~\ref{alg:tm-block}}
  \ENDFOR
  \STATE Group the images into level-$(t+1)$ vertices: fixed $\operatorname{suf}_k$, or the coarsest suffix passing the width test with tolerance $\tau_{t+1}$ (adaptive map above)
  \IF{some group fails, cannot be split, and has nearest merging ancestors}
    \STATE $u\leftarrow$ the deepest level of these ancestors; forbid their groupings at level $u$; $t\leftarrow u-1$; \textbf{continue} \COMMENT{backtrack}
  \ENDIF
  \STATE Keep and flag every failing group that can be neither split nor refined.
  \STATE Below level $n$, for each new vertex $w$: $D_w\leftarrow$ \textsc{Merge}(images of $w$), checked by~\eqref{eq:merge-cover}.
  \STATE $t\leftarrow t+1$
\ENDWHILE
\STATE Anchors, slopes $g_v$ and curvatures $\mu_v$ (pulled back from $\nabla\ell$ through the blocks, then fitted by the linear program of Appendix~\ref{app:potentials}); any values are sound.
\STATE For every edge and sub-box, bound $\min\varphi-\beta$, and for every terminal piece $\ell_{\mathrm{lo}}+\min\psi-\beta_T$, rigorously by Proposition~\ref{prop:edge-tm} and~\eqref{eq:poly-min}; call these bounds $\lambda$.
\STATE Backward in exact rationals: $c_w\leftarrow\min_{\text{pieces}}\lambda-\epsilon$ at complete orders; $c_v\leftarrow\min_i(c_{v\oplus i}+\lambda_{v,i})-\epsilon$, where $\lambda_{v,i}$ is the smallest $\lambda$ over the sub-boxes of edge $(v,i)$.
\STATE \textbf{return} $\underline L=c_{v_0}-\|g_{v_0}\|r_{v_0}-\frac{\mu_{v_0}}{2}r_{v_0}^2$ and the certificate (vertices, $\hat x_v,U_v,r_v,g_v,\mu_v,c_v$, sub-box grids).
\end{algorithmic}
\end{algorithm}

\begin{algorithm}[t]
\caption{Taylor-model enclosure of one training block}
\label{alg:tm-block}
\begin{algorithmic}[1]
\REQUIRE Domain $\{c+U\xi+\rho:\|\rho\|\le r\}$; block rows; number of steps $m$.
\ENSURE Taylor model $\{c'+U'\xi+Q'(\xi)+\rho':\|\rho'\|\le r'\}$ containing the block image.
\STATE $Q\leftarrow0$.
\FOR{$s=1,\ldots,m$}
  \STATE $u\leftarrow\sup\|U\xi\|$, $q\leftarrow\sum_{a,b}\|Q_{ab}\|$; bound $\|\mathrm DF(c)\|$ and $\kappa_2\ge\|\mathrm D^2F(c)\|$ at $c$, and $\kappa_3$ on $B(c,u+q+r)$ (Lemma~\ref{lem:mlp-derivs}).
  \STATE Enclose $F(c)$, $\mathrm DF(c)U$, and $\mathrm DF(c)Q_{ab}+\frac12\mathrm D^2F(c)[U_{:a},U_{:b}]$ with outward interval arithmetic (directed MPFR for $\tanh$).
  \STATE $r\leftarrow$ the radius of Lemma~\ref{lem:tm-step} plus the enclosure radii; $c,U,Q\leftarrow$ binary64 midpoints.
\ENDFOR
\STATE \textbf{return} $(c,U,Q,r)$.
\end{algorithmic}
\end{algorithm}

The checker takes the sealed program, the certificate objects and the stated $\underline L$, and reports validity or the failing inequalities. It verifies the program identity and array hashes and reconstructs the vertex map from the vertex list (Lemma~\ref{lem:vertex-reconstruct}), comparing it with the declared map for fixed depth; checks $\mu_v\ge0$, binary64 radii and $x_0\in D_{v_0}$; recomputes the block image of every edge and sub-box from the sealed program (Algorithm~\ref{alg:tm-block}) and verifies its containment in the child domain with an independent projection in~\eqref{eq:merge-cover}; proves every transition inequality $\varphi-\beta\ge c_v-c_w$ and every terminal inequality by pruning branch-and-bound with~\eqref{eq:poly-min}; and recomputes $\underline L$ in exact rationals. It shares its interval-arithmetic code with the constructor, so replay is independent in structure, not in implementation. For WDBC the checker recomputes the scalars of Proposition~\ref{prop:edge-ball} from the serialized balls and checks every edge and terminal inequality in exact rationals. The replay margins ($\epsilon=2\cdot10^{-7}$ per vertex for TrpB and $10^{-13}$ for WDBC) leave room for equally valid enclosures that differ in the last bits, e.g., through a different summation order; they account for the TrpB slack of about $0.0023\%$ at full history. For $n=5$ ($k=0$) and $n=6$ ($k=1$) on TrpB we use the union-last variant with a streaming constructor and checker that recompute the level-$(n-1)$ pieces from their parents' serialized domains.

Full-dimensional ball certificates need a bound on the block's second derivative. Floating-point probes, not certificates, on one block of the TrpB $n=5$ program (19 gradient steps) show why composing per-step bounds fails. The block's second derivative is $\|\mathrm D^2T\|\approx1.05$ (power iteration), but its second-order term along the directions in which orderings differ is only about $0.18$ at reachable states. A single step has $\|\mathrm D^2F_s\|\approx0.41$, which the verified structured bound of Lemma~\ref{lem:mlp-derivs} bounds by $0.95$. Composing the true per-step norms by the triangle inequality gives $7.9$ to $8.7$, and composing the verified per-step bounds at the anchor gives about $24$. With ball corrections at $\rho\approx0.05$ the composition diverges: the composed Lipschitz bound has no finite fixed point. Per-step contributions change sign and direction as residuals shrink and hidden units move through the curvature of $\tanh$, and composing their norms discards this cancellation. The small second-order effect along the directions in which orderings differ motivates low-dimensional zonotopes with small residual balls and Taylor models that propagate linear and quadratic coefficients with sign through whole blocks.

Tables~\ref{tab:anchored-cells} and~\ref{tab:anchored-adaptive} list every anchored certificate of Figure~\ref{fig:certificate-tightness} at $n\le6$; those at $n=7$ and $8$ are in Table~\ref{tab:scaling}. Figure~\ref{fig:anchored-ablation} ablates the two ingredients of the adaptive rule: the tolerance schedule $\tau/\max\{1,n-t\}$ against a flat tolerance $\tau$, and the terminal split. The terminal split helps at coarse tolerances, where it removes the terminal merge and, with the last block coarsened, even saves verified inequalities (TrpB $n=4$ at $\tau=0.2$: slack \AblTerminalFourWithout{}${}\to{}$\AblTerminalFourWith{}; $n=6$ at $\tau=0.2$: \AblTerminalSixWithout{}${}\to{}$\AblTerminalSixWith{} with \AblTerminalSixIneqWith{} instead of \AblTerminalSixIneqWithout{} inequalities). The schedule helps at intermediate tolerances, where it prevents wide early merges whose uncertainty passes through all remaining blocks (TrpB $n=6$ at $\tau=0.02$: \AblScheduleSixWithout{}${}\to{}$\AblScheduleSixWith{}, the replay margins, with a similar number of verified inequalities). Together they are best or close to best in most cells. On WDBC, where all merges are tight, the terminal split alone uses fewer inequalities, with the same slack except at the finest tolerances, where its slack is up to 1.3 times larger.

The tolerance affects only certificate tightness and size, never soundness: the checker verifies whatever state graph is produced, so $\tau$ may be chosen using the certified bound itself. We report sweeps over $\tau$ to show the tightness--size trade-off.

\FloatBarrier
\subsection{Fitted potentials and their ablation}
\label{app:potentials}

The potentials of an anchored certificate are chosen after its graph and domains are fixed. Each slope $g_v$ is restricted to nonnegative combinations of fixed directions: the pulled-back slope of Section~\ref{subsec:anchored} and, on TrpB (except the two union-last certificates), the gradients at the anchor of the final loss of the two continuations with the smallest loss. With $\|g_v\|$ in $\beta$ and $\beta_T$ bounded by the same combination of the directions' norms, the conditions of Proposition~\ref{prop:edge-tm} at a fixed $\xi$ are linear in the offsets, the combination coefficients and the curvatures. At a terminal vertex the slope is the pulled-back one scaled by a factor in $[0,1]$; there $\psi(\xi)-\beta_T$ is concave in the factor, so its chord between $0$ and $1$ is a linear lower bound. The fit solves one linear program over all vertices,
\begin{equation}
  \max_{c,\,g,\,\mu}\ c_{v_0}
  \quad\text{s.t.}\quad
  \begin{cases}
    c_v-c_w\le\varphi(\xi)-\beta & \text{every edge $(v,i)$, $w=v\oplus i$, sub-box and sample $\xi$},\\
    c_w\le\ell_{\mathrm{lo}}+\psi(\xi)-\beta_T & \text{every terminal vertex $w$, piece and sample $\xi$},
  \end{cases}
  \label{eq:fit-lp}
\end{equation}
with the linearized right-hand sides, coefficients at most $4$ and curvatures $0\le\mu_v\le10^4$ ($10^5$ on WDBC; solved by HiGHS; \citealp{huangfu2018parallelizing}). The samples of a sub-box or piece are the centre of its parameter cube, the points $\pm e_a$ on its coordinate axes, its vertices if it has at most eight dimensions, and 64 uniformly random points. The solution can violate a condition between the samples, so the minimizer over $\xi$ of every condition (random search refined by local search) is added to the samples and the program is solved again (cutting planes, at most three rounds). Only the slopes and curvatures are kept: the offsets are recomputed by the verified backward recursion of Section~\ref{subsec:anchored}, so the samples affect the tightness of a certificate, never its validity. On WDBC, whose domains are balls, each slope is a nonnegative multiple of the pulled-back one, the bounds of Proposition~\ref{prop:edge-ball} are concave in this multiple and the curvature, and their tangent planes at the current solution, with the minimizing distance $s$ of $q$ held fixed, replace the samples (at most twelve rounds, ending when the value of the program exceeds the verified bound of its solution by less than $10^{-10}$). The fitted, the pulled-back and the constant potentials ($g_v=0$, $\mu_v=0$), and those fitted with the bounding-box form of $b_w$, are then each evaluated by the verified backward recursion, and the candidate with the largest bound is kept and checked by the verifying program. The WDBC certificates at $n\le10$ were obtained this way.

With the potentials fixed, most sub-boxes of the recorded rule do not affect the bound. The last block, which holds most of them, is therefore split again from one box per edge (and further where a box is too wide for the verified enclosure of its image). Each round marks the edges that can limit the bound: starting from the root, it follows every edge whose value is within $10^{-5}$ of the smallest at its vertex. It halves, by the recorded rule, the sub-boxes of the marked last-block edges and of the last-block edges whose terminal piece is within $10^{-5}$ of the smallest at its vertex, and recomputes the offsets by the verified backward recursion. Rounds stop when none of these sub-boxes can be split within the grid of the recorded rule. By~\eqref{eq:subbox-cover} every grid is a cover, so the checker reads the grid of each edge from the certificate. On the \CoarsenedCertificates{} TrpB certificates other than the two union-last ones, this keeps every bound and removes \CoarsenedIneqSaved{} of the verified inequalities (\TrpBSixAdaptiveMidIneq{} instead of \TrpBSixAdaptiveMidFittedIneq{} at $n=6$ and $\tau=0.035$), up to \CoarsenedIneqSavedMax{} for a single certificate; at $n=7$ and $\tau=0.05$ it shrinks the certificate from \TrpBSevenLooseFittedShare{} to \TrpBSevenLooseShare{} of the verified inequalities of the full tree (before coarsening, its sub-boxes made it larger than the full tree) (Appendix~\ref{app:scaling}).

\begin{figure}[h]
\centering
\includegraphics[width=\linewidth]{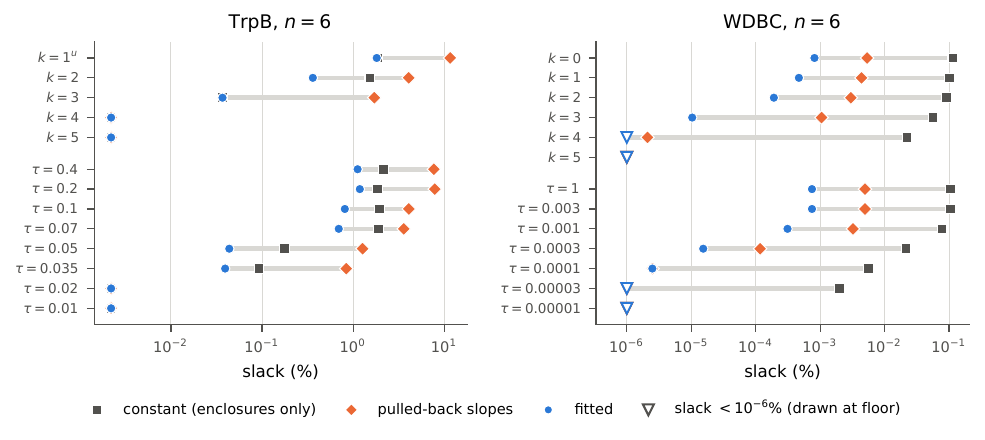}
\caption{Slack at $n=6$ on the same graphs and domains (those of Tables~\ref{tab:anchored-cells} and~\ref{tab:anchored-adaptive}; $\tau=0$ is the graph $k=5$) with constant potentials (verified enclosures only), the pulled-back slopes of Section~\ref{subsec:anchored}, and fitted potentials, one row per graph; where markers coincide the fitted one is on top. Over all 226 anchored certificates at $n\le6$, the fitted potentials are never looser than either, tighter than constant potentials on 120 and as tight as them on the others. TrpB $k=1$ is the union-last variant; $k=0$ is not certifiable.}
\label{fig:potentials-ablation}
\end{figure}

Constant potentials use the verified enclosures alone: the bound is the smallest verified lower bound of the loss over the terminal domains. Figure~\ref{fig:potentials-ablation} compares the three choices on the same graphs and domains. On WDBC, where many orders share a ball, the potentials tighten the bound by an order of magnitude. On TrpB the fitted potentials are constant at all but a few vertices; on the coarser graphs, slopes at those vertices separate the reachable states from the extra states that merging adds, while near full history the enclosures alone are as tight. Table~\ref{tab:affine-control} runs the same comparison for Prefix-BnB, with node potentials whose slopes are forced to zero: without slopes, the search enumerates every order of lentiMPRA.

\IfFileExists{tables/affine_control_table.tex}{%
  \begin{table}[h]
\centering
\scriptsize
\caption{Prefix-BnB with tuned node potentials and with constant ones (slopes forced to zero, tangent point tuned; search, closures and replay unchanged). Slack (\% of $L^\star$) of the best bound before any order is enumerated, and the share of the $n!$ orders enumerated when the search stops. Every certificate replays as valid. Tsuboyama $n=8$ stopped at its search deadline here; with the longer budget of Table~\ref{tab:scaling} it is exact.}
\label{tab:affine-control}
\setlength{\tabcolsep}{4pt}
\renewcommand{\arraystretch}{1.15}
\begin{tabular}{lrrrrr}
\hline
 & & \multicolumn{2}{c}{Before enumeration (\%)} & \multicolumn{2}{c}{Orders enumerated (\%)} \\
Program & $n$ & tuned & constant & tuned & constant \\
\hline
Tsuboyama & 4 & 0.0105 & 0.0224 & 50.0 & 50.0 \\
 & 5 & 0.0007 & 0.0223 & 10.0 & 40.0 \\
 & 6 & 0.0187 & 0.0315 & 20.0 & 33.3 \\
 & 7 & 0.0607 & 0.0757 & 14.3 & 14.3 \\
 & 8 & 0.0414 & 0.0596 & 0.0 & 0.0 \\
lentiMPRA & 4 & 2.97 & 12.99 & 75.0 & 100.0 \\
 & 5 & 4.10 & 15.23 & 60.0 & 100.0 \\
 & 6 & 3.49 & 15.14 & 57.5 & 100.0 \\
\hline
\end{tabular}
\end{table}
}{}

\FloatBarrier
\subsection{Scaling and resources}
\label{app:scaling}

WDBC and Tsuboyama are cut into $n=7$ to $10$ blocks, TrpB and lentiMPRA into $n=7$ and $8$, by the block rules of Appendix~\ref{app:programs}, and every order is evaluated to obtain the optimum (Table~\ref{tab:scaling}). At $n=8$ the worst order has regret \TsuboEightMaxRegretOfOptimum{} on Tsuboyama, \LentiEightMaxRegretOfOptimum{} on lentiMPRA and \TrpBEightMaxRegretOfOptimum{} on TrpB, of the optimal loss.

The WDBC subset graph certifies within \WDBCSevenSubsetSlack{} at $n=7$ and within \WDBCTenSubsetSlack{} at $n=10$, using \WDBCTenSubsetShare{} of the permutation tree, and the adaptive graphs close almost all of the remaining slack at $n=7$ and $8$; the fit lowers the slack by up to \WDBCFitGainMax{} percentage points at $n\le8$. TrpB at $n=7$ is certified to within \TrpBSevenFullSlack{} by the full permutation tree, within \TrpBSevenSlack{} with \TrpBSevenShare{} of its verified inequalities ($\tau=0.035$; its last block was split by the same criterion already during construction), or within \TrpBSevenLooseSlack{} with \TrpBSevenLooseShare{} ($\tau=0.05$; \TrpBSevenLooseFittedShare{} before the last block is coarsened). TrpB at $n=8$ is certified to within \TrpBEightFullSlack{} of the STOP loss (\TrpBEightFullSlackOfOptimum{} of the optimum) by the full permutation tree (\TrpBEightFullIneq{} verified inequalities; a random order has \TrpBEightMeanRegret{} regret on average), and to within \TrpBEightSlack{} at the coarsest tolerance, $\tau=0.4$, with the split of the last block continued until the split rule stopped. Prefix-BnB is exact on Tsuboyama at $n=7$, $8$ and $9$ after enumerating \TsuboSevenEnumerated{}, \TsuboEightEnumerated{} and \TsuboNineEnumerated{} of the orders and, with closures in the programs' integer arithmetic, exact up to outward rounding on lentiMPRA at $n=7$ and $8$ after enumerating \LentiSevenEnumerated{} and \LentiEightEnumerated{}. At its deadline it is within \TsuboTenSlack{} on Tsuboyama at $n=10$, where the mean regret of an order is about $1\%$. Replaying a Prefix-BnB certificate bit for bit requires the same thread settings of the linear-algebra library in the building and the verifying process.

Table~\ref{tab:scaling} also gives the certified regret of an order chosen without the target. At $n=10$ the WDBC subset certificate proves that the order of the receding commutator is within \WDBCTenSelectorRegret{} of the best of the $10!$ orders. On TrpB at $n=7$ the certificate places the canonical order $(1,\dots,n)$ within \TrpBSevenCanonicalRegret{} and the order of the receding commutator within \TrpBSevenSelectorRegret{}, each within the slack of its actual regret, and on Tsuboyama at $n=10$ it places the canonical order within \TsuboTenCanonicalRegret{}.

\IfFileExists{tables/scaling_table.tex}{%
  \begin{table}[h]
\centering
\scriptsize
\caption{Certificates at $n=7$ to $10$; every one replays as valid. Slack in \% of the optimum (TrpB: of the STOP loss, as in the main text), which is obtained by evaluating all $n!$ orders (floating point for WDBC and TrpB, interval arithmetic for Tsuboyama and lentiMPRA at $n=7$, exact rational arithmetic for lentiMPRA at $n=8$). Mean regret of an order: WDBC 0.051\%, TrpB 24.2--36.6\%, Tsuboyama 0.83--1.04\%, lentiMPRA 9.6--11.9\%. Ineq.: verified inequalities (WDBC, TrpB) or node-bound edges (Prefix-BnB), with their share of the full permutation-tree certificate. Vertices: graph vertices (WDBC, TrpB) or search nodes (Prefix-BnB); ``--'': not recorded or not applicable. TrpB: adaptive graphs ($\tau$), last block split only where the fitted bound is attained, except at $n=8$, where the last block is not coarsened; $k=n-1$: full history (the full permutation tree, no merged vertices). Prefix-BnB stopped at optimality for $n\le9$ and at its deadline for $n=10$; its lentiMPRA closures evaluate the program's integer arithmetic exactly. Regret: certified regret, against the row's bound and in \% of the order's loss (TrpB: of the STOP loss), of an order chosen without the target: the receding commutator's order, selected from the training loss and sealed before certification (WDBC, TrpB; none was sealed for TrpB at $n=8$), or the canonical order $(1,\dots,n)$ (Tsuboyama, lentiMPRA).}
\label{tab:scaling}
\setlength{\tabcolsep}{3pt}
\renewcommand{\arraystretch}{1.1}
\begin{tabular}{llrrrrrr}
\hline
Program & $n$ & Graph & Vertices & Ineq.\ (\% tree) & Slack (\%) & Regret (\%) & Enum.\ (\%) \\
\hline
WDBC & 7 & $k=0$ & 128 & 449 (2.4) & 0.0015 & 0.0052 & -- \\
 &  & $k=1$ & 449 & 1{,}358 (7.2) & 0.0005 & 0.0042 & -- \\
 &  & $\tau=0.001$ & 510 & 1{,}310 (7) & 0.0009 & 0.0046 & -- \\
 &  & $\tau=0.0003$ & 3{,}974 & 6{,}682 (36) & $<$0.0001 & 0.0038 & -- \\
 &  & $\tau=0.0001$ & 8{,}484 & 12{,}301 (66) & $<$0.0001 & 0.0037 & -- \\
 & 8 & $k=0$ & 256 & 1{,}025 (0.68) & 0.0017 & 0.0167 & -- \\
 &  & $k=1$ & 1{,}025 & 3{,}600 (2.4) & 0.0010 & 0.0160 & -- \\
 &  & $\tau=0.001$ & 2{,}766 & 7{,}207 (4.8) & 0.0009 & 0.0159 & -- \\
 &  & $\tau=0.0003$ & 24{,}922 & 43{,}450 (29) & $<$0.0001 & 0.0151 & -- \\
 &  & $\tau=0.0001$ & 59{,}921 & 87{,}406 (58) & $<$0.0001 & 0.0151 & -- \\
 & 9 & $k=0$ & 512 & 2{,}305 (0.17) & 0.0018 & 0.0168 & -- \\
 &  & $k=1$ & 2{,}305 & 9{,}234 (0.68) & 0.0010 & 0.0160 & -- \\
 &  & $\tau=0.001$ & 15{,}310 & 42{,}079 (3.1) & 0.0009 & 0.0160 & -- \\
 & 10 & $k=0$ & 1{,}024 & 5{,}121 (0.038) & 0.0021 & 0.0116 & -- \\
 &  & $k=1$ & 5{,}121 & 23{,}060 (0.17) & 0.0012 & 0.0107 & -- \\
TrpB & 7 & $\tau=0.1$ & 3{,}252 & 13{,}833 (74) & 1.3686 & 20.74 & -- \\
 &  & $\tau=0.05$ & 5{,}156 & 10{,}202 (54) & 0.2687 & 19.64 & -- \\
 &  & $\tau=0.035$ & 7{,}953 & 12{,}865 (69) & 0.0997 & 19.47 & -- \\
 &  & $k=6$ & 13{,}700 & 18{,}739 (100) & 0.0026 & 19.38 & -- \\
 & 8 & $\tau=0.4$ & 27{,}685 & 69{,}102 (46) & 1.4963 & -- & -- \\
 &  & $k=7$ & 109{,}601 & 149{,}920 (100) & 0.0029 & -- & -- \\
Tsuboyama & 7 & Prefix-BnB & 378 & 10{,}272 & 0.0000 & 0.0800 & 14 \\
 & 8 & Prefix-BnB & 2{,}271 & 63{,}552 & 0.0000 & 0.2928 & 11 \\
 & 9 & Prefix-BnB & 15{,}804 & 448{,}064 & 0.0000 & 0.3755 & 7.8 \\
 & 10 & Prefix-BnB & 26{,}462 & 1{,}707{,}840 & 0.0006 & 0.5919 & 0.18 \\
lentiMPRA & 7 & Prefix-BnB & 524 & -- & $<$0.0001 & 8.45 & 9 \\
 & 8 & Prefix-BnB & 2{,}861 & -- & $<$0.0001 & 5.71 & 1.8 \\
\hline
\end{tabular}
\end{table}
}{}

Prefix-BnB is anytime: every frontier it records is a certificate, and the replay checks each one. Table~\ref{tab:fixed-budget} gives the certified gap of the Prefix-BnB certificates of Table~\ref{tab:scaling} after fixed search times. On Tsuboyama at $n=8$ the gap is \TsuboEightGapOneMinute{} after one minute and \TsuboEightGapTenMinutes{} after ten minutes.

\IfFileExists{tables/fixed_budget_table.tex}{%
  \begin{table}[h]
\centering
\scriptsize
\caption{Certified gap (\% of the optimum) of Prefix-BnB after 15 minutes, 1 hour and 3 hours of search, read from the frontiers stored in the certificates of Table~\ref{tab:scaling} (8 worker processes, 4 for Tsuboyama $n=9$; shared machine; lentiMPRA with exact closures); every stored frontier replays as valid. $^\ast$: the search had already finished at optimality. Stop: how the search ended and its time.}
\label{tab:fixed-budget}
\begin{tabular}{lrrrrl}
\hline
Program & $n$ & 15 min & 1 h & 3 h & Stop \\
\hline
Tsuboyama & 7 & 0$^\ast$ & 0$^\ast$ & 0$^\ast$ & optimal, 0.04 h \\
 & 8 & 0.023 & 0$^\ast$ & 0$^\ast$ & optimal, 0.27 h \\
 & 9 & 0.0073 & 0.0066 & 0.0032 & optimal, 4.40 h \\
 & 10 & 0.0021 & 0.0016 & 0.00057 & deadline, 3.00 h \\
lentiMPRA & 7 & 12 & $<$0.0001$^\ast$ & $<$0.0001$^\ast$ & optimal, 0.72 h \\
 & 8 & 35 & 8.5 & $<$0.0001$^\ast$ & optimal, 1.45 h \\
\hline
\end{tabular}
\end{table}
}{}

Table~\ref{tab:resources} gives time and memory with our optimized code, whose certificates and check outputs are byte-identical to those of the original code wherever both were run (TrpB: valid, with the same inequalities). Time per verified inequality of the WDBC subset certificate falls from $0.026$ CPU seconds at $n=12$ to $0.017$ at $n=20$; per-edge interval Jacobians, about $260$ KiB per verified inequality, are recomputed instead of stored. Where all orders can be enumerated, checking a certificate is $6$ to $13$ times faster than enumerating them rigorously, and on Tsuboyama building it costs more (Table~\ref{tab:enumeration}). Beyond enumeration, building and checking the WDBC subset certificate takes $\WDBCTwelveCertCPUHours{}$ CPU-hours at $n=12$ and $\WDBCTwentyCertCPUHours{}$ at $n=20$, whereas evaluating every order rigorously would take an estimated $\WDBCTwelveEnumHours{}$ and $\WDBCTwentyEnumHours{}$ CPU-hours, from the measured time of one block execution and the number of block executions in the permutation tree.

\IfFileExists{tables/resources_table.tex}{%
  \begin{table}[h]
\centering
\scriptsize
\caption{Time and memory of certificates with our optimized code on one 56-core Xeon Gold 6348, 8 worker processes unless stated. Time: construction and replay check, wall clock (CPU). Memory: peak proportional set size of the whole process tree. Quality: slack in \% of the optimum (TrpB: of the STOP loss), or, where no optimum is computed, the certified gap of a concrete order to the best of all $n!$ orders ($^\ast$; WDBC: the selector's order, Tsuboyama: the best order found by local search). WDBC: subset graph with the terminal bound~\eqref{eq:terminal-ball-bound}; TrpB: full history.}
\label{tab:resources}
\setlength{\tabcolsep}{3pt}
\begin{tabular}{llrrlll}
\hline
Program & $n$ & Orders & Ineq. & Quality & Time & Memory \\
\hline
WDBC & 7 & $5.0\cdot10^{3}$ & 449 & 0.0015 & 5 s (28 CPU-s) & 0.1 GiB \\
 & 10 & $3.6\cdot10^{6}$ & 5{,}121 & 0.0022 & 25 s (174 CPU-s) & 0.1 GiB \\
 & 12 & $4.8\cdot10^{8}$ & 24{,}577 & 0.023$^\ast$ & 1.4 min (0.18 CPU-h) & 0.3 GiB \\
 & 14 & $8.7\cdot10^{10}$ & 114{,}689 & 0.023$^\ast$ & 5.1 min (0.65 CPU-h) & 0.4 GiB \\
 & 16 & $2.1\cdot10^{13}$ & 524{,}289 & 0.017$^\ast$ & 24 min (3.1 CPU-h) & 0.9 GiB \\
 & 18 & $6.4\cdot10^{15}$ & 2{,}359{,}297 & 0.027$^\ast$ & 1.5 h (12 CPU-h) & 2.1 GiB \\
 & 20 & $2.4\cdot10^{18}$ & 10{,}485{,}761 & 0.018$^\ast$ & 3.2 h, 16 workers (50 CPU-h) & 7.4 GiB \\
TrpB & 6 & 720 & 2{,}676 & 0.0023 & 2.4 min (986 CPU-s) & 3.0 GiB \\
 & 7 & $5.0\cdot10^{3}$ & 18{,}739 & 0.0026 & 14 min (1.6 CPU-h) & 4.1 GiB \\
 & 8 & $4.0\cdot10^{4}$ & 149{,}920 & 0.0029 & 1.5 h, 16 workers (12 CPU-h) & 22 GiB \\
Tsuboyama & 7 & $5.0\cdot10^{3}$ & 10{,}272 & 0 & 2.9 min (0.35 CPU-h) & 1.2 GiB \\
 & 8 & $4.0\cdot10^{4}$ & 63{,}552 & 0 & 18 min (2.2 CPU-h) & 1.2 GiB \\
 & 12 & $4.8\cdot10^{8}$ & 18{,}375{,}936 & 0.12$^\ast$ & 4.1 h (25 CPU-h) & 12 GiB \\
lentiMPRA & 8 & $4.0\cdot10^{4}$ & -- & $<$0.0001 & 1.5 h (11.6 CPU-h) & 1.7 GiB \\
\hline
\end{tabular}
\end{table}
}{}

\IfFileExists{tables/enumeration_table.tex}{%
  \begin{table}[h]
\centering
\scriptsize
\caption{CPU seconds of building and checking a certificate (as in Table~\ref{tab:resources}) against rigorously evaluating all $n!$ orders (enumeration) on the same machine. On TrpB the full-history certificate is itself the rigorous evaluation of all orders over their shared prefixes.}
\label{tab:enumeration}
\begin{tabular}{lrrrrr}
\hline
Program & $n$ & Build & Check & Enumeration & Memory \\
\hline
Tsuboyama & 6 & 333 & 2.1 & 17 & 1.2 GiB \\
 & 7 & 1{,}255 & 8.4 & 112 & 1.2 GiB \\
TrpB & 6 & 823 & 163 & 986 & 3.0 GiB \\
 & 7 & 4{,}709 & 901 & 5{,}609 & 4.1 GiB \\
\hline
\end{tabular}
\end{table}
}{}

\FloatBarrier
\section{Training Programs, Sequential Selectors, and Baselines}

\subsection{Training programs}
\label{app:programs}
\label{app:training-events}
\label{app:training-stop}
\label{app:training-controls}

Sealed inputs (checkpoints, data and blocks) are fixed and recorded by hash before any certificate is built. The WDBC programs train a network $h_\theta(\phi)=v^\top\tanh(W\phi+b)+c$ with four hidden units on 30 standardized features $\phi$ (129 parameters $\theta$) from a sealed checkpoint. Each of 24 elementary events is a gradient step of size $0.01$ on the mean logistic loss of four event rows (96 event rows in total); consecutive events form the $n$ blocks, of sizes as equal as possible with the larger blocks first, applied in increasing event order within a block. The terminal loss is the mean logistic loss on 29 held-out target rows. The TrpB programs train $h_\theta(\phi)=\sum_{j=1}^{32}v_j\tanh(w_j^\top(\phi,1))+c$ on one-hot sequence encodings $\phi$ with three active features out of 60 (1{,}985 parameters) from a sealed warm start. The 42 training rows are partitioned into $n$ blocks (seven consecutive rows per block at $n=6$; for the other $n$ the rows are ranked by a fixed hash of their site and active features and dealt to the blocks in turn), and each block applies full-batch gradient steps of size $0.05$ on its rows' half squared error, with 96 steps in total ($24$, $(20,19,19,19,19)$, $16$, $(14,14,14,14,14,13,13)$ and $12$ steps per block for $n=4,\ldots,8$). The terminal loss is the half squared error on twelve held-out target rows. The certified lower bounds of Table~\ref{tab:anchored-cells} show that every order ends above the STOP loss at $n=4$ and $5$, by at least $\TrpBStopAboveFour{}$ and $\TrpBStopAboveFive{}$ of it, and that no order improves on it by more than $\TrpBStopBelowSix{}$ at $n=6$. The WDBC and TrpB certificates hold for training in exact real arithmetic from the sealed binary64 inputs.

The lentiMPRA programs are fixed-point affine programs with K562 activity as the target and training blocks drawn from all three cell lines of \citet{Agarwal2025-xm} (ENCODE \texttt{ENCSR022GQD}, HepG2; \texttt{ENCSR382BVV}, K562; \texttt{ENCSR244FWB}, WTC11): 341 parameters, 24 fixed data shards grouped into $n$ blocks (shard $s$ in block $s \bmod n$), one fixed-point step per block (Appendix~\ref{app:prefix-algorithm}), and terminal half squared error on 2{,}120 held-out rows. The Tsuboyama program uses the natural domains of the mega-scale stability data with single substitutions and numeric $\Delta\Delta G$ \citep{tsuboyama2023megascale}: 181 domains and 177{,}315 variants, split by domain (seed 20260928) into source (10\%), adaptation (60\%) and target (30\%) domains. A linear model on eight target-blind features (hydropathy, charge and heavy-atom count of the wild-type and substituted residue, mean hydropathy of the sequence neighbours within three positions, and a bias) is fitted by ridge regression on the source domains. The adaptation domains, sorted by the mean hydropathy of their wild-type sequence, form $n$ blocks of consecutive domains with near-equal counts, the larger blocks first, and each block applies one full-batch L2-SP step $w\leftarrow w-\eta_b(\nabla f_b(w)+\lambda(w-w_0))$ with $\lambda=1$ and $\eta_b=1/(\lambda_{\max}(\nabla^2 f_b)+\lambda)$, which adds a common contraction to every block's linear part. The terminal loss is the half squared error on the target domains. The configuration of this program and the subset-Bellman node bound were chosen on synthetic labels with the real design matrices. Storing and tuning the slopes and tangent points, developed on these two programs, changes the share of orders enumerated at exactness at $n=4,5,6$ from \LentiClosedFourVTwo, \LentiClosedFiveVTwo{} and \LentiClosedSixVTwo{} to \LentiClosedFour, \LentiClosedFive{} and \LentiClosedSix{} on lentiMPRA, and from \TsuboClosedFourVTwo, \TsuboClosedFiveVTwo{} and \TsuboClosedSixVTwo{} to \TsuboClosedFour, \TsuboClosedFive{} and \TsuboClosedSix{} on Tsuboyama, where the slack before enumeration falls from at most \TsuboNoClosureSlackMaxVTwo{} to \TsuboNoClosureSlackMax; final slacks are unchanged.

\subsection{Target-free order selection}
\label{app:selector}

\begin{algorithm}[h]
\caption{Receding commutator order selection}
\label{alg:selector}
\begin{algorithmic}[1]
\REQUIRE Checkpoint $x_0$; block maps $T_1,\ldots,T_n$; training loss $\ell_{\mathrm{tr}}$ on the blocks' rows; optionally a validation loss $\ell_{\mathrm{val}}$, with $\hat\ell=\frac12(\ell_{\mathrm{tr}}+\ell_{\mathrm{val}})$.
\ENSURE Complete order $\widehat\pi$ (the target loss is never evaluated).
\STATE $p\leftarrow\varnothing$, $k_{\mathrm{run}}\leftarrow1$.
\WHILE{$|p|<n$}
  \STATE \textbf{if} one block remains, $|U(p)|=1$, \textbf{then} append it and stop.
  \STATE Execute $T_i$ and $T_j\circ T_i$ from $x_p$ for all $i\ne j\in U(p)$ (for $|p|\ge1$ the states $x_{p\cdot i}$ are reused from the previous prefix); set $W_p(i,j)\leftarrow\ell_{\mathrm{tr}}(x_{p\cdot(i,j)})-\ell_{\mathrm{tr}}(x_{p\cdot(j,i)})$.
  \STATE $\sigma\leftarrow\arg\min_{\sigma}\sum_{i\prec_\sigma j}W_p(i,j)$ over the orders of $U(p)$ (exact; ties lexicographic); $\sigma_r$ is the $r$-th block of $\sigma$.
  \STATE \textbf{if} there is no validation loss \textbf{then} $p\leftarrow p\cdot\sigma_1$ and continue.
  \STATE $\sigma'\leftarrow$ the same minimizer with $\hat\ell$ in place of $\ell_{\mathrm{tr}}$; for each $c\in\{\sigma_1,\ldots,\sigma_{\min(1+k_{\mathrm{run}},|U(p)|)}\}\cup\{\sigma'_1\}$, execute $p\cdot c$ followed by the other blocks of $U(p)$ in the order of $\sigma'$ (shared prefixes once).
  \STATE Accept $\sigma_r$, $r\ge2$, if its run ends with lower $\ell_{\mathrm{tr}}$ and lower $\ell_{\mathrm{val}}$ than the run of $\sigma_1$; accept $\sigma'_1$ if its run ends with lower $\hat\ell$ than the run of $\sigma_1$, also when $\sigma'_1$ is one of these $\sigma_r$.
  \STATE $c^\ast\leftarrow$ the accepted block whose run ends with the smallest $\hat\ell$ (on ties the first in the list of line~7), or $\sigma_1$ if none is accepted; $k_{\mathrm{run}}\leftarrow k_{\mathrm{run}}+1$ if $c^\ast\ne\sigma_1$, else $\max(1,k_{\mathrm{run}}-1)$; $p\leftarrow p\cdot c^\ast$.
\ENDWHILE
\STATE \textbf{return} $\widehat\pi=p$.
\end{algorithmic}
\end{algorithm}

Without a validation loss, Algorithm~\ref{alg:selector} executes $n^2$ blocks at the first prefix and $m(m-1)$ new ones at each later prefix with $m$ blocks left, $n^2+\sum_{m=2}^{n-1}m(m-1)$ in total; with one, the runs add their new blocks, $O(n^3)$ in total with shared prefixes counted once. Greedy selection appends the block whose execution gives the lowest guide loss and executes $n(n+1)/2$ blocks, and lookahead executes every prefix, $\sum_{t=1}^n n!/(n-t)!$ blocks.

\begin{proof}[Proof of Proposition~\ref{prop:selector}]
We first bound one prefix $p$. Write $\Phi_p(\sigma)=\frac12\sum_{i\prec_\sigma j}W_p(i,j)$ and $\Phi^\star(\sigma)=\frac12\sum_{i\prec_\sigma j}W^\star_p(i,j)$, and let $\widehat\sigma$ minimize $\Phi_p$ and $\sigma^\star$ minimize $L(p\cdot\sigma)$ over the orders $\sigma$ of the remaining blocks. Pairs ordered alike by $\widehat\sigma$ and $\sigma^\star$ contribute equally to $\Phi^\star(\widehat\sigma)-\Phi^\star(\sigma^\star)$ and to $\Phi_p(\widehat\sigma)-\Phi_p(\sigma^\star)$. A pair $\{i,j\}$ with $i\prec_{\widehat\sigma}j$ and $j\prec_{\sigma^\star}i$ contributes $\frac12[(W^\star_p-W_p)(i,j)-(W^\star_p-W_p)(j,i)]\le\delta_p$ to their difference. There are at most $\binom{m_p}2$ such pairs, so
\[
  L(p\cdot\widehat\sigma)-L(p\cdot\sigma^\star)\le \Phi^\star(\widehat\sigma)-\Phi^\star(\sigma^\star)+2\varepsilon_p\le \Phi_p(\widehat\sigma)-\Phi_p(\sigma^\star)+\tbinom{m_p}2\delta_p+2\varepsilon_p\le\tbinom{m_p}2\delta_p+2\varepsilon_p,
\]
since $\widehat\sigma$ minimizes $\Phi_p$. The same argument with the swap effects of $\hat\ell$ in place of $W_p$ gives the bound with $\hat\delta_p$ for their minimizer $\sigma'$.

Now let $L^\star(p)=\min_\sigma L(p\cdot\sigma)$ and let the receding commutator visit $p_0=\varnothing,p_1,\ldots,p_{n-1}$. Let $\widehat\sigma_k$ be the minimizer that Algorithm~\ref{alg:selector} computes at $p_k$: $\sigma$ of line~5 without a validation loss, and $\sigma'$ of line~7 with one. The one-prefix bound at $p_k$ gives $L(p_k\cdot\widehat\sigma_k)\le L^\star(p_k)+2\varepsilon_{p_k}+\binom{m_{p_k}}2\hat\delta_{p_k}$. Without a validation loss, $p_k\cdot\widehat\sigma_k$ is a completion of $p_{k+1}$. With one, $p_k\cdot\widehat\sigma_k$ is the run of $\sigma'_1$, and the selector commits the block $c^\ast$ of a run $\pi'$ whose guide loss does not exceed that of $p_k\cdot\widehat\sigma_k$: every accepted run ends with lower $\hat\ell$ than the run of $\sigma_1$, and the run of $\sigma'_1$ is either that run, or accepted, or not accepted and so ends no lower than it. Since $\pi'$ completes $p_{k+1}$, $L^\star(p_{k+1})\le L(\pi')\le L(p_k\cdot\widehat\sigma_k)+2\omega$. In both cases $L^\star(p_{k+1})\le L^\star(p_k)+2\varepsilon_{p_k}+\binom{m_{p_k}}2\hat\delta_{p_k}+2\omega$; summing over $k=0,\ldots,n-2$ and using $L^\star(p_{n-1})=L(\widehat\pi)$ and $L^\star(\varnothing)=L^\star$ gives the bound. With two blocks $i,j$ left, the target swap effect is $W^\star_p(i,j)=L(p\cdot(i,j))-L(p\cdot(j,i))$, so $C_p=\frac12[L(p\cdot(i,j))+L(p\cdot(j,i))]$ gives $\varepsilon_p=0$. If $L(\pi)=C'+\sum_{i\prec_\pi j}\beta_{ij}$ exactly, for coefficients $\beta_{ij}$ on ordered pairs, taking $W^\star_p(i,j):=\beta_{ij}-\beta_{ji}$ gives $\varepsilon_p=0$; the two-block swap effects at $x_0$ agree with this choice only to leading order in the step size.
\end{proof}

\begin{figure}[!ht]
  \centering
  \IfFileExists{figures/commutator_sweep_figure.pdf}{%
    \includegraphics[width=0.9\linewidth]{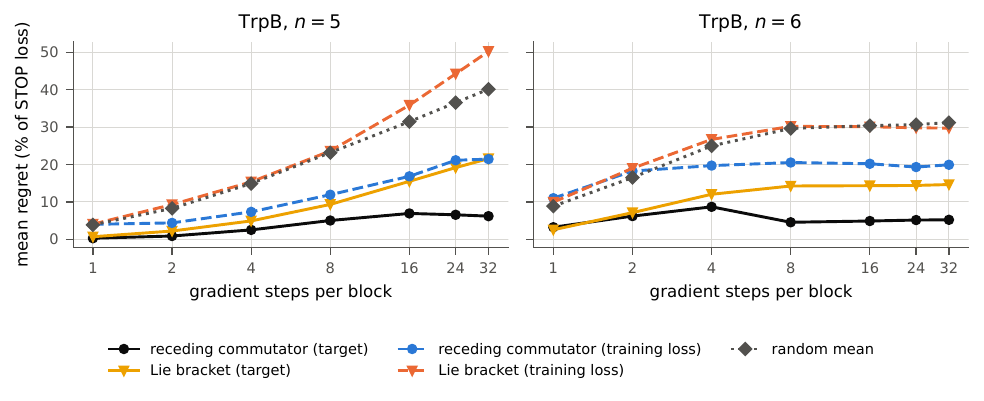}%
  }{}%
  \caption{Development episodes (TrpB, 12 warm starts): mean regret against the number of gradient steps per block, for the plain receding ranking (whole-block swap effects) and the per-step Lie bracket of \citet{sweeney2026geometry}. Solid: with the target loss (references, not selectors); dashed: with the training loss; dotted: mean over all orders.}
  \label{fig:commutator-sweep}
\end{figure}

The selector sees the program and the training loss, the mean loss over the blocks' own rows (the training rows for TrpB, the 96 event rows for WDBC), so that each block's loss is weighted by its number of rows. In the test it also sees a validation loss on rows disjoint from the target: the six TrpB validation mutants of the development split, or the WDBC bundle's ranking rows. A WDBC bundle is a fixed split of the WDBC rows into source rows (to fit the starting checkpoint), event rows (the training blocks), ranking rows (validation) and target rows. The plain receding ranking and its baselines were frozen (hashed) before any order was selected on the certified programs, and the validation-confirmed runs, the test episodes, and the endpoints before the test was run. Target losses score the selected orders afterwards. The oracle rows are Algorithm~\ref{alg:selector} run with the target loss in place of the training and the validation loss; they are not selectors, and their regret is positive because the receding commutator need not find the best order. The Lie-bracket baseline follows \citet{sweeney2026geometry}: $W^{\mathrm{Lie}}(i,j)=g(\bar x)^\top\bigl(\nabla^2f_j\,\nabla f_i-\nabla^2f_i\,\nabla f_j\bigr)$, with the gradients and Hessians of the block losses $f_i$ at $x_0$ and a loss gradient $g$ evaluated at the Trotter reference $\bar x=x_0-\eta(\nabla f_i+\nabla f_j)$ of that work, with the per-step learning rate $\eta$. We adapt the pairwise estimator to our target-free setting: $g=\nabla\hat\ell$ in the test and $g=\nabla\ell_{\mathrm{tr}}$ with the training loss in Figure~\ref{fig:commutator-sweep}. We use exact linear ordering of this pair-specific score matrix, which differs from the shared-reference tournament of \citet{sweeney2026geometry}.

Development used 12 TrpB warm starts and 24 WDBC source checkpoints. A TrpB episode is a warm start with the row partition of the certified programs, six held-out mutants as target, and $\lfloor96/n\rfloor$ updates per block at rate $0.05$, except at $n=5$, where the blocks have the $20,19,19,19,19$ updates of the certified program. This gives 96 updates in total, except 91 at $n=7$. A WDBC episode is a source initialization of one of eight bundles, fit on the source rows only, with events at rate $0.1$ (the certified WDBC programs use $0.01$) and the bundle's target rows. For each episode, regret is measured against the exact best of all $n!$ orders.

Without a validation loss the selector is the plain receding ranking. The validation-confirmed runs and their settings were developed on 1{,}280 earlier episodes that record a validation loss and frozen (hashed) before the test. The test episodes are built like the development episodes from new starting points: 48 TrpB warm-start seeds per $n$ that no earlier round had used, and 192 new WDBC source initializations per $n$ (8 bundles, 24 each; 96 at $n=8$), with the bundles' ranking rows as validation rows. Their targets are the target rows of the development episodes, so the test confirms the selector on new checkpoints and not on new targets; the evaluation on disjoint rows below addresses this. Random search draws distinct orders uniformly, executes them with shared prefixes once, and keeps the one with the smallest guide loss; it draws the largest number of orders whose expected number of distinct block executions does not exceed the selector's on the same episode (on average about 8, 12 to 13, 18, 23 to 24 and 30 orders at $n=4,\ldots,8$), and its regret is the exact expectation over the draws. Table~\ref{tab:selector-search} gives all rules on the test episodes. With 95\% bootstrap intervals (TrpB: episodes resampled; WDBC: the 8 bundles resampled as clusters), the receding commutator is significantly better than random search on WDBC at every $n$ and on TrpB at $n=4$, and significantly worse on TrpB at $n=6$ and $8$; the differences at TrpB $n=5$ and $7$ are not significant.

\IfFileExists{tables/selector_search_table.tex}{%
  \begin{table}[!ht]
\centering
\scriptsize
\caption{Test episodes (new checkpoints; 48 per row for TrpB, 192 for WDBC (96 at $n=8$)): mean regret in \% of the target STOP loss, every rule with the guide $\hat\ell$, and block executions of the receding commutator and of lookahead. The oracle is the receding commutator run with the target loss in place of the training and validation losses; it is not a selector.}
\label{tab:selector-search}
\setlength{\tabcolsep}{3pt}
\renewcommand{\arraystretch}{1.15}
\begin{tabular}{llrrrrrrrr}
\hline
Data & $n$ & receding & random search & Lie bracket & greedy & lookahead & random & oracle & executions \\
\hline
TrpB & 4 & 17.52 & 22.43 & 36.12 & 42.69 & 21.01 & 32.03 & 1.17 & 28 / 64 \\
 & 5 & 20.16 & 21.85 & 62.50 & 48.84 & 18.76 & 35.88 & 1.16 & 54 / 325 \\
 & 6 & 34.01 & 31.04 & 50.60 & 35.52 & 27.85 & 36.95 & 3.75 & 91 / 1{,}956 \\
 & 7 & 32.40 & 31.84 & 54.10 & 40.35 & 29.60 & 40.70 & 2.34 & 146 / 13{,}699 \\
 & 8 & 34.58 & 31.51 & 58.97 & 72.73 & 27.39 & 50.26 & 4.83 & 214 / 109{,}600 \\
WDBC & 4 & 0.542 & 0.704 & 0.585 & 1.859 & 0.653 & 1.244 & 0.009 & 28 / 64 \\
 & 5 & 0.607 & 0.743 & 0.614 & 2.724 & 0.537 & 1.702 & 0.022 & 53 / 325 \\
 & 6 & 0.715 & 1.231 & 0.758 & 2.716 & 1.132 & 1.785 & 0.016 & 90 / 1{,}956 \\
 & 7 & 0.728 & 1.212 & 0.868 & 3.705 & 1.006 & 2.167 & 0.062 & 142 / 13{,}699 \\
 & 8 & 0.860 & 1.372 & 1.142 & 3.971 & 1.153 & 2.458 & 0.053 & 211 / 109{,}600 \\
\hline
\end{tabular}
\end{table}
}{}

\IfFileExists{tables/selector_ablation_table.tex}{%
  \begin{table}[!ht]
\centering
\scriptsize
\caption{Components of the selector and gradient balancing on the test episodes of Table~\ref{tab:selector-search}: mean regret in \% of the STOP loss. Mean block executions to select an order: $n^2$ for the static commutator (16 to 64), 24 to 176 for plain receding and 28 to 214 for the receding commutator. Static commutator: one exact linear ordering from the swap effects at the checkpoint. Plain receding: Algorithm~\ref{alg:selector} without the validation-confirmed runs, with the guide loss. Gradient balancing: the balance-and-reorder rule of \citet{lu2022grab} on the centred block displacements at the checkpoint, ten passes from the canonical order ($n$ block executions).}
\label{tab:selector-ablation}
\begin{tabular}{llrrrrrr}
\hline
 & $n$ & Random order & Lie bracket & Grad.\ balancing & Static commutator & Plain receding & Receding commutator \\
\hline
TrpB & 4 & 32.0 & 36.1 & 16.8 & 19.1 & 17.5 & 17.5 \\
 & 5 & 35.9 & 62.5 & 44.4 & 24.2 & 20.3 & 20.2 \\
 & 6 & 37.0 & 50.6 & 41.9 & 37.1 & 36.7 & 34.0 \\
 & 7 & 40.7 & 54.1 & 37.6 & 43.6 & 37.8 & 32.4 \\
 & 8 & 50.3 & 59.0 & 45.6 & 37.5 & 38.5 & 34.6 \\
WDBC & 4 & 1.244 & 0.585 & 1.188 & 0.559 & 0.563 & 0.542 \\
 & 5 & 1.702 & 0.614 & 1.981 & 0.613 & 0.579 & 0.607 \\
 & 6 & 1.785 & 0.758 & 1.783 & 0.688 & 0.690 & 0.715 \\
 & 7 & 2.167 & 0.868 & 2.224 & 0.700 & 0.751 & 0.728 \\
 & 8 & 2.458 & 1.142 & 2.444 & 0.850 & 0.878 & 0.860 \\
\hline
\end{tabular}
\end{table}
}{}

Table~\ref{tab:selector-ablation} separates the components of the selector on the same test episodes. With 95\% bootstrap intervals, the static commutator has lower mean regret than the Lie bracket in all ten cells (significantly in six), replanning after each block lowers the mean regret further in five cells (significantly in three), and the validation-confirmed runs lower it in eight (two); no step is significantly worse in any cell, and on WDBC at $n=6$ to $8$ the static commutator alone has the lowest mean. The receding commutator is below gradient balancing in nine cells, significantly in eight and never significantly above; the exception is TrpB at $n=4$. Gradient balancing is no better than a random order on WDBC, and a variant that balances block gradients instead of displacements is significantly better than the receding commutator at TrpB $n=6$ and significantly worse in six cells.

The targets of the test episodes are those of the development episodes, so we also evaluated every order on rows disjoint from the target (Table~\ref{tab:transfer}). On $7{,}706$ held-out TrpB variants, disjoint from all training, fitting and target rows, the receding commutator's orders on the test warm starts have regret 7 to 10 points of the STOP loss below a random order's at every $n$ (better in 43 to 47 of 48 episodes), on par with random search and the Lie bracket, and its losses to random search on the target at $n=6$ and $8$ are within noise on these variants. The order that is best for the twelve target rows of a certified TrpB program does not transfer to these variants (rank correlation between $-0.54$ and $0.57$ over $n=4$ to $7$). On the affine programs, the losses of all orders on two disjoint halves of the target rows have rank correlation $0.84$ to $0.97$ ($0.65$ for lentiMPRA at $n=7$), and on the certified WDBC programs the losses on the target and on 58 other rows have $0.63$ to $0.79$, except $-0.81$ at $n=6$. On new WDBC data splits whose target rows played no part in development, the receding commutator is below a random order and greedy selection at every $n$ on each split's 144 disjoint rows, and on the 29 target rows only at $n=5$ and $6$ on average.

\IfFileExists{tables/transfer_table.tex}{%
  \begin{table}[!ht]
\centering
\scriptsize
\caption{Rows disjoint from the target. Top: rank correlation (Spearman) between the losses of all $n!$ orders of a certified program on its target rows and on disjoint rows (Tsuboyama, lentiMPRA: two halves of the target; WDBC: 58 other rows; TrpB: 7{,}706 held-out variants). Bottom: mean regret (\% of the STOP loss on the scored rows) of the rules of Table~\ref{tab:selector-search}, selected as there, on the held-out TrpB variants for the test episodes and on eight new WDBC data splits (24 initializations each).}
\label{tab:transfer}
\begin{tabular}{lrrrrr}
\hline
 & $n=4$ & 5 & 6 & 7 & 8 \\
\hline
Tsuboyama & 0.97 & 0.93 & 0.96 & 0.93 & 0.90 \\
lentiMPRA & 0.90 & 0.87 & 0.84 & 0.65 & -- \\
WDBC & 0.79 & 0.63 & $-0.81$ & 0.79 & 0.77 \\
TrpB & 0.57 & $-0.20$ & $-0.54$ & 0.17 & -- \\
\hline
\end{tabular}

\medskip
\setlength{\tabcolsep}{3pt}
\begin{tabular}{llrrrrrr}
\hline
Rows scored & $n$ & Receding comm. & Random search & Lie bracket & Greedy & Lookahead & Random order \\
\hline
TrpB, 7{,}706 held-out variants & 4 & 7.1 & 6.5 & 5.5 & 29.1 & 5.7 & 16.1 \\
 & 5 & 14.6 & 14.2 & 15.3 & 26.9 & 12.9 & 21.7 \\
 & 6 & 10.5 & 10.5 & 9.1 & 29.1 & 9.9 & 18.2 \\
 & 7 & 8.8 & 9.5 & 11.8 & 35.5 & 8.7 & 18.3 \\
 & 8 & 15.1 & 14.7 & 13.8 & 55.7 & 13.9 & 25.4 \\
New WDBC splits, 144 disjoint rows & 4 & 1.06 & 1.47 & 1.07 & 2.95 & 1.46 & 2.24 \\
 & 5 & 0.74 & 1.07 & 1.02 & 2.67 & 0.83 & 1.98 \\
 & 6 & 1.80 & 2.10 & 1.59 & 4.02 & 1.84 & 3.00 \\
 & 7 & 1.97 & 2.47 & 1.85 & 4.49 & 2.31 & 3.36 \\
New WDBC splits, 29 target rows & 4 & 3.04 & 2.85 & 2.95 & 3.72 & 3.28 & 2.91 \\
 & 5 & 1.27 & 1.56 & 2.17 & 5.17 & 1.27 & 3.24 \\
 & 6 & 3.64 & 4.00 & 3.44 & 5.32 & 4.19 & 3.78 \\
 & 7 & 4.90 & 4.73 & 4.51 & 5.72 & 5.19 & 4.38 \\
\hline
\end{tabular}
\end{table}
}{}

Figure~\ref{fig:commutator-sweep} varies the number of gradient steps per block on TrpB. With one step, per-step brackets and block commutators perform similarly; with longer blocks the per-step bracket degrades, and with the training loss it is no better than random (worse at $n=5$), while the receding commutator stays well below random. The certified programs were sealed with their training blocks and target rows only (on WDBC the bundle's ranking rows are not part of them; on TrpB the six validation mutants of the test are part of their target), so on them the selector uses the training loss and is the plain receding ranking. Scores built from all three-block states rank TrpB orders better than pairwise scores at $n\le6$ but not at $n=7$ (rank correlation with the target about $-0.1$ for both), consistent with Proposition~\ref{prop:nonlinear-pairwise-obstruction}.

\FloatBarrier
The orders were sealed by hash before their certified regret was computed against the tightest replay-valid lower bound of each program (Table~\ref{tab:anchored-regret}).

\IfFileExists{tables/anchored_regret_table.tex}{%
  \begin{table}[!ht]
\centering
\small
\caption{Certified regret (\%) on the certified programs of orders selected from the training loss and sealed before certification, against the tightest anchored bound. TrpB: \% of the STOP loss; WDBC: \% of the order's loss. $^\dagger$Exact mean over all $n!$ orders (not certified).}
\label{tab:anchored-regret}
\setlength{\tabcolsep}{2.4pt}
\renewcommand{\arraystretch}{1.15}
\scriptsize
\begin{tabular}{lcccccccc}
\hline
 & \multicolumn{4}{c}{TrpB, $n=$} & \multicolumn{4}{c}{WDBC, $n=$} \\
Policy & 4 & 5 & 6 & 7 & 4 & 5 & 6 & 7 \\
\hline
Receding comm. & 7.70 & 8.40 & 8.81 & 19.38 & 0.015 & $<$0.001 & 0.039 & 0.004 \\
Lookahead & 13.54 & 13.86 & 23.67 & 17.38 & 0.015 & $<$0.001 & 0.039 & 0.027 \\
Lie bracket & 15.68 & 9.38 & 36.52 & 25.89 & 0.015 & $<$0.001 & 0.039 & 0.015 \\
Greedy & 1.61 & 59.27 & 70.85 & 5.57 & 0.043 & 0.067 & 0.028 & 0.075 \\
Canonical & 7.57 & 9.89 & 24.61 & 2.56 & 0.050 & 0.047 & 0.028 & 0.066 \\
Random$^\dagger$ & 19.16 & 20.34 & 26.07 & 24.15 & 0.040 & 0.033 & 0.022 & 0.051 \\
\hline
\end{tabular}
\end{table}
}{}

\FloatBarrier
\section{Hardness, Order Spread, and Class-Level Guarantees}
\label{app:scope}

\subsection{Hardness of certification}
\label{app:hardness}

A certificate on the depth-$k$ graph replaces the $n!$ orders by $\mathcal O(n^{k+1}2^n)$ verified inequalities. Unless $\mathrm{NP}=\mathrm{coNP}$, its size cannot be polynomial for every program, even for the simplest gradient updates. A gradient step of size $\eta$ on a convex quadratic $f_i(x)=\frac12x^\top H_ix-\eta^{-1}b_i^\top x$ is the affine update $T_i(x)=A_ix+b_i$ with $A_i=I-\eta H_i$; for diagonal $H_i\succeq0$ the linear parts of such updates commute.

\begin{proposition}
\label{prop:hardness}
If every block is a gradient step on a convex quadratic with diagonal Hessian, $x_0=0$, the terminal loss is $\ell(x)=\frac12\|x\|_2^2$ and all data are rational, then deciding whether $\min_{\pi\in\mathfrak S_n}L(\pi)\le\theta$ for a given threshold $\theta$ is NP-complete.
\end{proposition}

Deciding whether a given number is a lower bound on $L^\star$, or whether a given order has regret at most a given value, is therefore coNP-complete, and certificates that have polynomial size and are checked in polynomial time for every program exist only if $\mathrm{NP}=\mathrm{coNP}$. Since the linear parts commute, the hardness comes from the order of the translations alone, as in the tie witness of Proposition~\ref{prop:additive-first-order-gap}.

\begin{proof}
The problem is in NP: for diagonal $A_i$, each coordinate of $x_n^\pi$ is a sum of $n$ products of at most $n$ entries of the $A_i$ and $b_i$, which are rational and computed from the input in polynomial time, so the loss of a given order is computed exactly in time polynomial in the input size. For hardness we reduce from the feedback arc set problem, which is NP-complete \citep{karp1972reducibility}: given a directed graph without self-loops on the vertices $[n]$ with arc set $F$ and an integer $q$, decide whether some linear order of the vertices has at most $q$ arcs $(i\to j)$ in which $j$ comes before $i$. Take one coordinate per arc, so that $d=|F|$. For block $i$, let $A_i$ be diagonal with the entry $0$ on the arcs entering $i$ and $1$ elsewhere, and let $b_i$ have the entry $1$ on the arcs leaving $i$ and $0$ elsewhere; then $H_i=(I-A_i)/\eta$ is diagonal and positive semidefinite. The update $T_i$ sets the coordinates of the arcs entering $i$ to $0$, adds $1$ to those of the arcs leaving $i$, and leaves the others unchanged. The coordinate of an arc $(i\to j)$ therefore changes only at the blocks $i$ and $j$: if $i$ comes first it becomes $1$ and then $0$, and if $j$ comes first it stays $0$ and then becomes $1$. Hence $L(\pi)=\frac12\,|\{(i\to j)\in F:\ j\prec_\pi i\}|$, and $\min_\pi L(\pi)\le q/2$ exactly when the graph has a feedback arc set with at most $q$ arcs.
\end{proof}

\subsection{Order spread and the slack of ball certificates}
\label{app:order-spread}

How compact a certificate can be depends on how far the blocks are from commuting. For the ball certificates of Proposition~\ref{prop:edge-ball} this dependence is explicit. A vertex that merges several orders needs a ball containing every state those orders reach, so its radius is the spread between them. The smallest radii that the containment condition $E_e+L_er_v\le r_w$ allows, for the edges $e=(v,i)$ into $w=v\oplus i$, are $r_w=\max_e(E_e+L_er_v)$, so with $r_{v_0}=0$ a vertex at level $t$ has $r_w\le\sum_{s\le t}L_{\max}^{\,t-s}\sigma_s$, where $\sigma_s$ is the largest $E_e$ over the edges into level $s$ and $L_{\max}=\max_eL_e$. These radii are zero when the blocks commute, because all merged images then coincide, and for full history, where every vertex has a single incoming edge.

The slack of such a certificate is governed by the same radii. The bound $B_e$ of Proposition~\ref{prop:edge-ball} measures how much the pulled-back slope $\mathrm DT_i^\top g_w$ differs from $g_v$ over $D_v$. With $\mu_v=0$, the largest offsets that Proposition~\ref{prop:edge-ball} allows are $c_w=\ell(\hat x_w)-b_wr_w$ at vertices of complete orders and $c_v=\min_i\bigl[c_{v\oplus i}+g_{v\oplus i}^\top(T_i(\hat x_v)-\hat x_{v\oplus i})-B_{(v,i)}r_v\bigr]$ elsewhere.

\begin{proposition}
\label{prop:order-spread}
For every ball certificate with $\mu_v=0$, $\hat x_{v_0}=x_0$, $r_{v_0}=0$ and the largest offsets that Proposition~\ref{prop:edge-ball} allows,
\[
  L^\star-\underline L_{v_0}(x_0)\;\le\;2\max_{\pi\in\mathfrak S_n}\Bigl(\sum_{t=1}^{n}B_{e_t}\,r_{v_{t-1}}+b_{v_n}r_{v_n}\Bigr),
\]
where $v_0,\ldots,v_n$ and $e_1,\ldots,e_n$ are the vertices and edges on the path of $\pi$.
\end{proposition}

\begin{proof}
Along the path of each order we compare the trajectory with the anchors: the mean-value inequality on each domain bounds the loss of the order from above, and the largest offsets bound $c_{v_0}$ from below by the same terms with the opposite sign. Fix an order $\pi$ with states $x_t=x_t^\pi$ and let $\delta_t=x_t-\hat x_{v_t}$, so that $\|\delta_t\|\le r_{v_t}$ by containment and $\delta_0=0$. By the mean-value inequality on $D_{v_n}$, $\ell(x_n)\le\ell(\hat x_{v_n})+g_{v_n}^\top\delta_n+b_{v_n}r_{v_n}$. For the edge $e_{t+1}=(v_t,i)$, let $G_t=g_{v_{t+1}}^\top(T_i(\hat x_{v_t})-\hat x_{v_{t+1}})$. The map $x\mapsto g_{v_{t+1}}^\top T_i(x)-g_{v_t}^\top x$ has gradient $\mathrm DT_i^\top g_{v_{t+1}}-g_{v_t}$, of norm at most $B_{e_{t+1}}$ on $D_{v_t}$, so
\[
  g_{v_{t+1}}^\top\delta_{t+1}=G_t+g_{v_{t+1}}^\top\bigl(T_i(x_t)-T_i(\hat x_{v_t})\bigr)\le G_t+g_{v_t}^\top\delta_t+B_{e_{t+1}}r_{v_t}.
\]
Summing over $t=0,\ldots,n-1$ gives $L(\pi)\le\ell(\hat x_{v_n})+\sum_tG_t+\Delta(\pi)$, where $\Delta(\pi)$ is the bracket in the statement. Unrolling the offsets gives $\underline L_{v_0}(x_0)=c_{v_0}=\min_\pi\bigl[\ell(\hat x_{v_n})+\sum_tG_t-\Delta(\pi)\bigr]$, each term of which is at least $L(\pi)-2\Delta(\pi)\ge L^\star-2\max_\pi \Delta(\pi)$.
\end{proof}

Both factors of every term measure order dependence: the radius is the spread of the states of the merged orders, and the slope mismatch is the spread of their pulled-back slopes plus the variation of $\mathrm DT_i$ and $\nabla\ell$ over the domain. For gradient steps $T_i(x)=x-\eta\nabla f_i(x)$ with three times continuously differentiable $f_i$, twice continuously differentiable $\ell$, fixed $n$ and a fixed graph, the state after the blocks of a subset is $x_0-\eta\sum_i\nabla f_i(x_0)+\mathcal O(\eta^2)$ in every order. Merged images thus differ by $\mathcal O(\eta^2)$; at level two of the subset graph, $\sigma_2$ is half the largest commutator over pairs $i\ne j$, $\|T_iT_jx_0-T_jT_ix_0\|=\eta^2\|\nabla^2f_i\nabla f_j-\nabla^2f_j\nabla f_i\|(x_0)+\mathcal O(\eta^3)$, the Lie bracket behind the pairwise terms of~\eqref{eq:pairwise-order-functional}. Hence $r_v=\mathcal O(\eta^2)$, and with terminal slopes $g_w=\nabla\ell(\hat x_w)$ and pulled-back slopes also $b_w=\mathcal O(\eta^2)$ and $B_e=\mathcal O(\eta^2)$. The slack is then $\mathcal O(\eta^4)$, whereas the regret of an order is $\mathcal O(\eta^2)$ by Theorem~\ref{thm:nonlinear-hierarchy}: a compact certificate is tight relative to the order effects when the blocks nearly commute, and loosens as they grow, unless more history shrinks the domains.

On WDBC certificates with the bounding-box form of $b_w$ (below), the bound is tight up to its factor $2$. Evaluated with the scalars stored in each certificate, the measured slack is between $0.49$ and $0.50$ of the right-hand side on the subset graph at $n=6,7,8$, also when the step size of the program is varied; at $n=8$ the bound is $0.040\%$ of the optimum and the measured slack $0.020\%$. Doubling the step size from $0.01$ multiplies the first merged radius and the mean regret of an order by $2^{2.0}$ and the slack by $2^{4.4}$, as the orders $\eta^2$ and $\eta^4$ predict for small steps.

The bound also shows where the slack comes from. On these certificates the terminal term $b_{v_n}r_{v_n}$ is $93$ to $97\%$ of the maximum, and $b_w$ evaluated with an interval gradient over the bounding box of the terminal ball is $b_w\approx10.5\,r_w$, although $\|\nabla^2\ell\|\approx0.45$ there. For $x$ in the ball, $\nabla\ell(x)-\nabla\ell(\hat x_w)$ is the integral of $\nabla^2\ell$ along a segment inside the ball, so
\begin{equation}
  b_w\;=\;\|\nabla\ell(\hat x_w)-g_w\|+r_w\,\sup_{\widetilde D_w}\|\nabla^2\ell\|
  \label{eq:terminal-ball-bound}
\end{equation}
is valid as well, with the supremum over the bounding box $\widetilde D_w$ enclosed by the verified spectral norm of the midpoint of an interval Hessian plus the Frobenius norm of its radius. Unless stated otherwise, the WDBC certificates of this paper use the smaller of the two bounds, in constructor and checker. With the graph and domains unchanged, this lowers the slack of the subset graph about elevenfold at $n\le10$ (Table~\ref{tab:terminal-bound}), and certificates with the bounding-box bound remain valid under this checker.

\IfFileExists{tables/terminal_bound_table.tex}{%
  \begin{table}[h]
\centering
\scriptsize
\caption{WDBC on the subset graph with the terminal bound~\eqref{eq:terminal-ball-bound}, all replay-valid. For $n\le10$: slack in \% of the optimum. For $n\ge12$, where no optimum is computed: certified regret of the selector's order and mean certified regret of 20 random orders, in \% of the order's loss. Previous: with the bounding-box bound alone. Same graph and domains; for $n\le10$ the potentials are fitted under each bound (New: Table~\ref{tab:scaling}), for $n\ge12$ they are the constructor's.}
\label{tab:terminal-bound}
\begin{tabular}{rrrrrr}
\hline
 & & \multicolumn{2}{c}{Slack or selector} & \multicolumn{2}{c}{Random order} \\
$n$ & Ineq. & Previous & New & Previous & New \\
\hline
7 & 449 & 0.0166 & 0.0015 &  &  \\
8 & 1{,}025 & 0.0191 & 0.0017 &  &  \\
9 & 2{,}305 & 0.0200 & 0.0018 &  &  \\
10 & 5{,}121 & 0.0236 & 0.0021 &  &  \\
12 & 24{,}577 & 0.051 & 0.023 & 0.092 & 0.064 \\
14 & 114{,}689 & 0.051 & 0.023 & 0.092 & 0.063 \\
16 & 524{,}289 & 0.049 & 0.017 & 0.094 & 0.063 \\
18 & 2{,}359{,}297 & 0.060 & 0.027 & 0.111 & 0.078 \\
20 & 10{,}485{,}761 & 0.054 & 0.018 & 0.113 & 0.077 \\
\hline
\end{tabular}
\end{table}
}{}

\subsection{From certified instances to classes of programs}
\label{app:class-level}

Each certificate concerns one program, and two standard arguments extend certified regret to classes (Corollaries~\ref{cor:class-level} and~\ref{cor:population}). In the first, programs are drawn independently from a distribution, for example over data splits, checkpoints or block splits, and a fixed selection rule returns an order with certified regret $\overline R_k$ on the $k$-th of $K$ draws; $R$ denotes its regret on a further, independent draw. In the second, the $m$ target rows of one program are drawn independently from a distribution, independently of its training blocks, with a loss per row in $[0,C]$, $L(\pi)$ is the mean loss over these rows, and $L_{\mathrm{pop}}(\pi)$ denotes the expected loss of the final model of order $\pi$ on a new row. Let $\delta\in(0,1)$.

\begin{corollary}
\label{cor:class-level}
With probability at least $1-\delta$ over the $K$ draws, $\Pr\bigl(R>\max_k\overline R_k\bigr)\le\ln(1/\delta)/K$.
\end{corollary}

\begin{proof}
We show that $\max_k\overline R_k$ is, with probability at least $1-\delta$, at least the $(1-\varepsilon)$-quantile of the certified regret, where $\varepsilon=\ln(1/\delta)/K$. Let $\Gamma(x)$ be the probability that the certified regret $\overline R$ of the rule on a random program exceeds $x$, and $x^\star=\sup\{x:\Gamma(x)>\varepsilon\}$. Since $\Gamma$ is nonincreasing and right-continuous, $\Gamma(x)>\varepsilon$ exactly for $x<x^\star$, so a draw is below $x^\star$ with probability at most $1-\varepsilon$. The event $\Gamma(\max_k\overline R_k)>\varepsilon$ requires all $K$ draws to be below $x^\star$, and since the draws are independent it has probability at most $(1-\varepsilon)^K\le e^{-\varepsilon K}=\delta$. Outside this event, a further draw, independent of the $K$ draws, has $\Pr(R>\max_k\overline R_k)\le\Pr(\overline R>\max_k\overline R_k)=\Gamma(\max_k\overline R_k)\le\varepsilon$, because its regret is at most its certified regret.
\end{proof}

\begin{corollary}
\label{cor:population}
With probability at least $1-\delta$ over the target rows, every order $\widehat\pi$ satisfies $L_{\mathrm{pop}}(\widehat\pi)-\min_\pi L_{\mathrm{pop}}(\pi)\le\overline R(\widehat\pi)+C\sqrt{2\,(\ln(2\,n!)+\ln(1/\delta))/m}$.
\end{corollary}

\begin{proof}
The final model of each order does not depend on the target rows, so by Hoeffding's inequality and a union bound over the $n!$ orders, $|L(\pi)-L_{\mathrm{pop}}(\pi)|\le C\sqrt{(\ln(2\,n!)+\ln(1/\delta))/(2m)}$ for all orders at once with probability at least $1-\delta$; the claim follows from $L(\widehat\pi)-\min_\pi L(\pi)\le\overline R(\widehat\pi)$.
\end{proof}

On WDBC, $K=200$ programs drawn by the rule that built the paper's programs (new data splits and source fits, the same $29$ target rows) give, for the selector's order on the subset graph, $\max_k\overline R_k=\ClassLevelMaxTwelve{}$ at $n=12$ and $\ClassLevelMaxSeven{}$ at $n=7$, with all $\ClassLevelCertificates{}$ certificates valid; by Corollary~\ref{cor:class-level}, with probability at least $\ClassLevelConfidence{}$ a further draw exceeds these values with probability at most $\ClassLevelExceedance{}$. The mean certified regret of the selector's order is $\ClassLevelMeanTwelve{}$ at $n=12$, against $\ClassLevelRandomTwelve{}$ for a random order.
The bound of Corollary~\ref{cor:population} is informative only for large targets: with $m=7{,}706$ rows (the size of the held-out TrpB set of Appendix~\ref{app:selector}), $n=7$ and $\delta=0.05$, its last term is about $0.06\,C$. A certificate also extends to a set of starting models directly, since its root domain may be a ball around the checkpoint (Proposition~\ref{prop:edge-ball} with $r_{v_0}>0$). On WDBC at $n=6$, one subset-graph certificate with the bounding-box form of $b_w$ and a root ball of radius $10^{-3}$, about a tenth of one block's update, is valid, and its bound lies within $\StartBallSixSlack{}$ of the best order's loss from one start in the ball, hence within $\StartBallSixSlack{}$ of the best loss over the ball. At $n=12$, certificates with root balls of radius $10^{-4}$ and $10^{-3}$ are valid: no start in the ball, under any of the $12!$ orders, ends more than $\StartBallTwelveSmallGap{}$ and $\StartBallTwelveLargeGap{}$, respectively, below the selector's order from the checkpoint.

\end{document}